%% file: main.tex
\documentclass[10pt]{article}
\usepackage[margin=1in]{geometry}
\usepackage[T1]{fontenc}
\usepackage{lmodern}
\usepackage{amsmath,amssymb,amsthm}
\usepackage{graphicx}
\usepackage{booktabs}
\usepackage{xcolor}
\usepackage[colorlinks=true,linkcolor=blue!50!black,citecolor=blue!50!black,urlcolor=blue!50!black]{hyperref}
\usepackage[numbers,sort&compress]{natbib}
\usepackage{microtype}
\usepackage{enumitem}
\setlist{itemsep=1pt,topsep=2pt}

\newtheorem{theorem}{Theorem}
\newtheorem{proposition}[theorem]{Proposition}
\newtheorem{lemma}[theorem]{Lemma}
\newtheorem{corollary}[theorem]{Corollary}
\newcounter{algo}
\renewcommand{\thealgo}{\arabic{algo}}
\theoremstyle{remark}

\input{numbers.tex}
\input{authorinfo.tex}

\title{Hard Resets Compose: Exact Time-Parallel Spiking Neurons\\ via Piecewise-Affine Map Scans}
\author{\AUTHORNAME\\ \small \AFFILIATION\\ \small\texttt{\AUTHOREMAIL}}
\date{}

\begin{document}
\maketitle

\begin{abstract}
How does the reset rule determine whether a spiking neuron can be parallelized efficiently across time?
The hard reset of a leaky integrate-and-fire (LIF) neuron is widely seen as what prevents time-parallelism, and existing parallel methods remove it, soften it, relax it and iterate, or commit one spike per chunk.
We show that this is unnecessary in discrete time.
The $L$-step state map of a hard-reset LIF neuron is affine below a threshold and piecewise constant above it, with at most $L+1$ pieces, and closed under composition, so the recurrence is an associative scan over piecewise-affine maps.
We give a closed form for these maps, prove the bound tight, and show that two maps compose in optimal $O(n_F+n_g)$ linear time (yielding an $O(T\log T)$-work, $O(\log^2 T)$-depth exact tree scan); by contrast, subtractive soft reset has a tight quadratic bound $1+L(L+1)/2$, and order-reversing or expanding resets can reach exponential size.
For i.i.d.\ inputs, the unmerged first-spike-time intervals follow from random-walk fluctuation theory: a perfect integrator has $1+2\sqrt{L/\pi}$ expected intervals for every symmetric input law, and restricted to reachable states the expected count is bounded independently of $L$ (2--5 pieces measured), bounding the merged map size as well.
The resulting forward pass is exact in exact arithmetic, non-iterative, and independent of the number of spikes.
On equal-workload single-neuron fitting of \RealAuditCells\ firing mouse visual cortex recordings from the Allen Cell Types Database ($T\approx 1.4\times 10^5$, $N=2$--$6$ sweeps), the zero-repair scan matches serial spike trains bit-for-bit (\RealAuditRZeroSpkEq/\RealAuditCells\ cells, $0$ flips; median $\max|\Delta u|=\RealAuditRZeroMedU$, gradient error $\RealAuditRZeroMedGrad$) while cutting full end-to-end training iteration time (including van Rossum loss, backward, and Adam) by a paired median $\RealAuditQuietRZeroX\times$ on a dedicated host (95\% bootstrap CI $[\RealAuditQuietRZeroXLo,\RealAuditQuietRZeroXHi]$; $\RealAuditRZeroIterX\times$, CI $[\RealAuditRZeroIterXLo,\RealAuditRZeroIterXHi]$ on a shared multi-tenant host where Python/cuFFT dispatch adds overhead).
A paired same-cell control shows that enforcing literal float32 bit-identity of subthreshold membrane potentials requires only \WinCtrlLateActRepMed\ repair round on active stimulus windows, but \WinCtrlLateSilRepMed--\RealAuditExactItersMed\ rounds across multi-second constant zero-current pauses due to a float32 fixed-point dead-zone (making full-trace bit-exact repair slower than serial, $\RealAuditExactIterX\times$).
At the single-stream upper limit ($N=1$, $T=2^{26}$ synthetic Gaussian current), one forward+backward pass drops from $\LongSingleSixSevenGpuFb$\,s (tuned GPU serial) or $\LongSingleSixSevenCpuFb$\,s (\texttt{-O3} C on CPU) to $\LongSingleSixSevenScanFb$\,ms ($\LongSingleSixSevenGpuFbX\times$ vs.\ GPU, $\LongSingleSixSevenCpuFbX\times$ vs.\ CPU); at large batch$\times$width ($N\ge 8$k), tuned serial evaluation wins and an automatic dispatcher selects it.
Relaxed fixed-point training (FPT) gets \FptErrNine\% of spikes wrong at leak 0.9, and exact spike-by-spike restarts slow down with firing rate, unlike the scan.
Separately from scan latency, exact end-to-end gradient fitting (scan or serial) of an adaptive-threshold (ALIF) neuron on $\GlifCellsSpk$ Allen cells outperforms published GLIF~5 models on $\pm 4$\,ms spike timing (paired median $\CmpAlifGFiveFMed$, 95\% CI $[\CmpAlifGFiveFLo,\CmpAlifGFiveFHi]$, $n=\CmpAlifGFiveFN$) with no detectable difference in explained variance ($\CmpAlifGFiveEvMed$, 95\% CI $[\CmpAlifGFiveEvLo,\CmpAlifGFiveEvHi]$, $n=\CmpAlifGFiveEvN$).
\end{abstract}

% ---------------------------------------------------------------------------
\section{Introduction}

Spiking neural networks (SNNs) are recurrent in time even when they are feed-forward in space: every neuron carries a membrane potential that integrates its input, fires when a threshold is crossed, and is then reset.
Training by back-propagation through time (BPTT) with surrogate gradients~\citep{neftci2019surrogate} therefore unrolls $T$ sequential steps, which makes long sequences slow on parallel hardware.
Linear recurrences --- linear RNNs and state-space models --- avoid this with parallel associative scans~\citep{blelloch1990prefix,martin2018parallelizing,smith2023s5}, and the sub-threshold dynamics of an LIF neuron are linear.
The reset is not.

A sequence of works has looked for ways around the reset.
Parallel spiking neurons~\citep{fang2023psn} remove it; the parallel spiking unit~\citep{li2024psu} and spiking SSMs~\citep{zhong2024spikessm} use soft or estimated resets; fixed-point parallel training~\citep{feng2025fpt} and FidLIF~\citep{he2026fidlif} solve for the trajectory iteratively after relaxing the Heaviside into a sigmoid; Bullet Trains~\citep{morrill2026bullet} keeps the exact hard reset in continuous time by scanning the linear inter-spike dynamics over chunks of input events and committing one output spike per chunk; and a technical report published on the web~\citep{tachyon2026} parallelizes the backward adjoint but states that ``hard resets destroy forward associativity'' and resorts to speculative draft-and-verify forward passes.
All of these approaches treat the reset as a non-associative event to be removed, approximated or worked around.

\begin{figure}[t]
\centering
\includegraphics[width=0.92\linewidth]{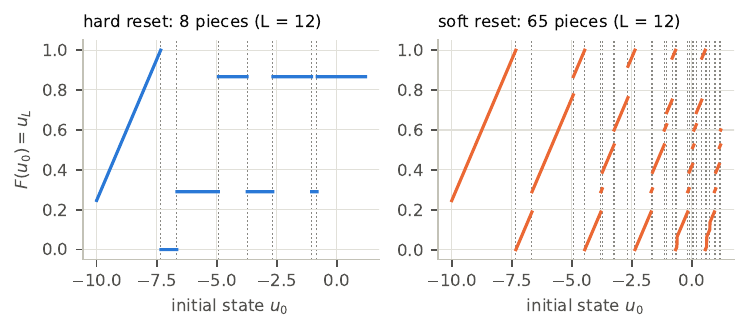}
\caption{Exact segment maps $u_0\mapsto u_L$ for one random input segment ($L=12$, $\beta=0.9$, $\theta=1$). Left: hard reset --- affine below the leftmost breakpoint, piecewise constant above it (8 pieces; the bound is 13). Right: soft reset on the same input --- every piece is affine and the count is 65 (the bound is 79). Dotted lines: breakpoints.}
\label{fig:segmap}
\end{figure}

\paragraph{This paper.}
We observe that the reset is non-associative only in \emph{state space}.
In \emph{map space} --- composing the one-step maps $f_t:u_{t-1}\mapsto u_t$ instead of applying them --- associativity is automatic, and the only question is whether composed maps admit a compact representation.
For the hard reset the answer is yes, and the structure is simple: a segment map is affine for incoming potentials that do not cause a spike in the segment and constant on each interval of potentials that first spike at the same step, because the reset erases all memory of the incoming potential (Fig.~\ref{fig:segmap}).
Our contributions:
\begin{enumerate}[leftmargin=*]
\item \textbf{Structure (Sec.~\ref{sec:structure}).} A closed form for the $L$-step hard-reset segment map: its breakpoints are the strict running minima of $a_k=(\theta-b_k)/\beta^k$, where $b_k$ is the zero-start free trajectory; hence at most $L+1$ pieces, a bound that is attained. The family is closed under composition, and maintaining each map's distinct output constants in sorted order yields an optimal $O(n_F+n_g)$ linear-time composition operator and an $O(T\log T)$-work exact tree scan (Theorem~\ref{thm:linearcompose}). The structure holds verbatim for time-varying leaks, thresholds and reset values.
\item \textbf{Hard vs.\ soft (Sec.~\ref{sec:soft}).} For subtractive reset we prove a tight quadratic bound, $1+L(L+1)/2$. The upper bound follows from a lexicographic monotonicity lemma for (spike count, membrane potential); the matching construction uses a constant input and a leak close to 1. Empirically, soft-reset segment maps have up to $30\times$ more pieces than hard-reset ones. In map space, the hard reset is the easier nonlinearity. More generally (Sec.~\ref{sec:classes}), resets that forget the incoming state give linear maps and order-preserving resets without expansion give quadratic maps, both bounds attained; explicit constructions show that dropping either hypothesis allows exponentially many pieces.
\item \textbf{Typical size (Sec.~\ref{sec:domain}).} For i.i.d.\ inputs, the record breakpoints are ladder epochs of a (discounted) random walk, so the number of unmerged first-spike-time intervals (an upper bound on merged pieces) reduces to classical fluctuation theory. A perfect integrator with any symmetric input law has $1+(2L-1)\binom{2L-2}{L-1}4^{-(L-1)}\approx1+2\sqrt{L/\pi}$ expected intervals (Sparre Andersen); leaky neurons whose input can exceed $(1-\beta)\theta$ have linearly growing maps. What the algorithm stores, however, is the map restricted to reachable states, whose lower end is itself given by a scan over a three-parameter monoid. We show that the expected in-domain count is bounded, for every $L$, by a renewal function of the walk's ladder heights, with equality in the limit for $\beta=1$. The bound matches the measured sizes (2--5 pieces for $\beta$ from 0.9 to 1 under positive drift) and explains the one regime in which they grow.
\item \textbf{Algorithm and exactness (Sec.~\ref{sec:algo}).} A two-level GPU scan (fold chunks into capacity-$K$ maps, carry scalars across chunks, replay chunks in parallel) whose overflow-free depth $O(C+T/C)$ is independent of the spike count, with an exact serial fallback on capacity overflow (raising depth to $O((1+F)C+T/C)$ when $F$ chunks overflow on a recurrence, while the full tree scan remains $O(\log^2 T)$ worst case), and a repair iteration that makes the floating-point output bit-identical to the serial kernel. Combined with the (known) affine-scan backward pass, training is BPTT-equivalent, and an automatic dispatcher picks the faster of serial and scan evaluation for each pass. The same machinery covers affine resets and, with a predicted range for the adaptation variable, adaptive-threshold (ALIF) neurons.
\item \textbf{Application (Sec.~\ref{sec:fit}).} Single-neuron model fitting --- few recurrences, very long recordings --- is the practical regime where the scan pays off most clearly: on \RealAuditCells\ firing Allen Cell Types recordings, equal-workload zero-repair end-to-end iterations are a paired median $\RealAuditQuietRZeroX\times$ faster on a dedicated host (95\% CI $[\RealAuditQuietRZeroXLo,\RealAuditQuietRZeroXHi]$; $\RealAuditRZeroIterX\times$, CI $[\RealAuditRZeroIterXLo,\RealAuditRZeroIterXHi]$ on a shared host) than tuned serial kernels. Separately from scan latency, exact end-to-end discrete dynamics (whether computed by scan or serial BPTT) avoid the parameter bias of reset-free or relaxed parallel formulations. Across $\GlifCellsSpk$ firing mouse cells of the Allen database, soft reset predicts spikes better than hard reset in every cell class, and an exactly fitted ALIF model improves spike timing over published GLIF~5 models ($n=\CmpAlifGFiveFN$ paired cells, median $\CmpAlifGFiveFMed$, 95\% CI $[\CmpAlifGFiveFLo,\CmpAlifGFiveFHi]$) with no detectable difference on explained variance ($n=\CmpAlifGFiveEvN$ paired cells, median $\CmpAlifGFiveEvMed$, 95\% CI $[\CmpAlifGFiveEvLo,\CmpAlifGFiveEvHi]$); scan and serial fits have closely aligned average performance (mean difference $\EqMeanDiff$, 95\% CI $[\EqMeanCiLo,\EqMeanCiHi]$ over \EqCells\ cells, though individual fits can diverge under multi-start selection), so the scan's own contribution is single-cell fitting latency while offline whole-database throughput favors wide batched serial evaluation.
\item \textbf{Measurements (Sec.~\ref{sec:exp}).} Exhaustive exact-arithmetic tests, floating-point stress tests, a best-vs-best GPU benchmark against tuned fused serial kernels and SpikingJelly up to $T=262{,}144$, head-to-head comparisons with exact fixed-point iteration, relaxed fixed-point training (FPT), PSN and spike-by-spike chunk restarts, ALIF benchmarks, training on SHD and SSC, and fitting neuron models to synthetic and real (Allen Cell Types) recordings (Sec.~\ref{sec:fit}).
\end{enumerate}
We are explicit about the limits: time-parallelism helps only when the serial kernel cannot fill the GPU (small batch$\times$width, long $T$), the method requires the input currents of a layer to be known in advance (feed-forward connectivity within the layer), and the per-step work of the forward scan grows with the map capacity $K$.

% ---------------------------------------------------------------------------
\section{Related work}
\label{sec:related}

\paragraph{Time-parallel SNN training.}
PSN~\citep{fang2023psn} drops the reset and computes the membrane potential as a learnable linear filter; follow-ups add estimated or decoupled resets~\citep{li2024psu,zhong2024spikessm,huang2026paralleltraining}. FPT~\citep{feng2025fpt} iterates a fixed-point map for $K\approx 3$ rounds on a sigmoid-relaxed spike function. FidLIF~\citep{he2026fidlif} applies Newton iterations to the relaxed trajectory equation, each iteration being an associative scan, and reports errors relative to the matched \emph{relaxed} serial dynamics. Bullet Trains~\citep{morrill2026bullet} targets continuous-time event-based LIF neurons; it scans the affine inter-spike dynamics within a chunk of input events, locates the first output spike analytically and with Newton--Raphson, commits it, and restarts the next chunk after it --- so the number of sequential chunk iterations grows with the number of output spikes. Tachyon~\citep{tachyon2026}, known to us only from a web report without code, parallelizes the surrogate-gradient adjoint as an affine scan (as do FidLIF and our backward pass) and uses speculative draft-verify-commit for exact forwards. Our forward pass differs from all of these: it is discrete-time, non-iterative, involves no relaxation, and its depth does not depend on the number of spikes (Table~\ref{tab:methods}).

\begin{table}[t]
\centering\footnotesize
\setlength{\tabcolsep}{4pt}
\begin{tabular}{lcccc}
\toprule
Method & reset & exact & iterative & spike-dependent depth\\
\midrule
PSN~\citep{fang2023psn} & removed & -- & no & no\\
PSU, SPikE-SSM~\citep{li2024psu,zhong2024spikessm} & soft / estimated & no & no & no\\
FPT~\citep{feng2025fpt} & subtractive, relaxed & no & yes & no\\
FidLIF~\citep{he2026fidlif} & hard, relaxed in solve & no & yes (Newton) & no\\
Bullet Trains~\citep{morrill2026bullet} & hard, continuous time & yes & chunk restarts & yes\\
Tachyon~\citep{tachyon2026} & hard & yes & speculative rounds & yes\\
\textbf{This work} & hard, discrete time & yes & no & no\\
\textbf{This work}, ALIF & hard, adaptive threshold & yes & no & mispredicted chunks\\
\bottomrule
\end{tabular}
\caption{Time-parallel forward passes for LIF neurons, as described by their authors. ``Exact'': the forward pass agrees with the serial hard-reset recurrence in exact arithmetic. ``Spike-dependent depth'': the number of sequential rounds grows with the number of output spikes.}
\label{tab:methods}
\end{table}

\paragraph{Scans over function compositions.}
Parallel prefix computation applies to any associative operator~\citep{ladner1980,blelloch1990prefix}, including composition of functions from a family with a closed, bounded representation: affine maps (linear recurrences~\citep{kogge1973parallel,martin2018parallelizing}), finite-state transition tables~\citep{ladner1980}, and continuous monotone min/max-affine (tropical) maps such as the Lindley recursion of single-server queues~\citep{lindley1952,greenberg1991,baccelli1992}. Our envelope bounds (Lemma~\ref{lem:env} and Theorem~\ref{thm:alifenv}) belong to this classical min-affine monoid, whereas a hard-reset LIF step is \emph{discontinuous and non-monotone} and therefore lies outside max-plus linear systems. Generic nonlinear RNNs lack a compact composition monoid, which motivates Newton-type parallelization (DEER/ELK~\citep{lim2024deer,gonzalez2024elk}). Our contribution is to identify that the hard-reset LIF family forms a compact closed monoid with linear-time composition, to classify which reset nonlinearities stay polynomial, and to make the resulting scans practical.

% ---------------------------------------------------------------------------
\section{Setup}

We use the discrete LIF neuron with charge--fire--reset ordering:
\begin{equation}
v_t=\beta u_{t-1}+I_t,\qquad s_t=\mathbb 1[v_t\ge\theta],\qquad u_t=\begin{cases}u_r & s_t=1\ \text{(hard reset)}\\ v_t& s_t=0,\end{cases}
\label{eq:lif}
\end{equation}
with leak $\beta>0$ (typically $\beta\in(0,1]$), threshold $\theta$, reset value $u_r$ and real inputs $I_t$ (of either sign). In a layer, $I_t=Wx_t+b$ is computed for all $t$ at once from the previous layer's spikes, and \eqref{eq:lif} runs independently per neuron and batch element; we denote the number of independent recurrences by $N$ (batch$\times$width). As a function of $u=u_{t-1}$, one step is
\[
f_t(u)=\begin{cases}\beta u+I_t,&u<c_t:=(\theta-I_t)/\beta,\\ u_r,&u\ge c_t.\end{cases}
\]
For a segment $1..L$ write the free (no-spike) trajectory as $\beta^k u_0+b_k$ with $b_k=\sum_{j\le k}\beta^{k-j}I_j$, and define
\[
a_k=\frac{\theta-b_k}{\beta^k},\qquad\text{so that}\qquad u_0\ge a_k\iff \beta^ku_0+b_k\ge\theta .
\]
Let $G_k$ denote the state at the end of the segment when the neuron is reset at step $k$ (obtained by running \eqref{eq:lif} from $u_r$ on $I_{k+1..L}$; $G_L=u_r$). The segment map is $F=f_L\circ\cdots\circ f_1$.

% ---------------------------------------------------------------------------
\section{The structure of hard-reset segment maps}
\label{sec:structure}

\begin{theorem}[closed form]
\label{thm:structure}
Let $m_k=\min_{j\le k}a_j$ ($m_0=+\infty$) and call $k$ a \emph{record} if $a_k<m_{k-1}$. Then $F(u_0)=\beta^Lu_0+b_L$ for $u_0<m_L$, and for consecutive records $k'<k$, $F\equiv G_k$ on $[a_k,a_{k'})$ (and on $[a_{k_1},\infty)$ for the first record $k_1$). In particular, partitioning $\mathbb R$ by first-spike time yields exactly $1+\#\{\text{records}\}\le L+1$ (unmerged) pieces, and after merging adjacent constant pieces with equal values $G_k=G_{k'}$ the map $F$ has at most $1+\#\{\text{records}\}\le L+1$ pieces.
\end{theorem}
\begin{proof}
Let $k^*(u_0)$ be the first spike time in the segment ($\infty$ if none). Before $k^*$ the trajectory is free, so $k^*(u_0)\le k\iff\exists j\le k: u_0\ge a_j\iff u_0\ge m_k$. Hence $\{k^*=k\}=[m_k,m_{k-1})$, which is non-empty exactly when $k$ is a record. On it, $u_k=u_r$ regardless of $u_0$, so $F\equiv G_k$; on $\{k^*=\infty\}=(-\infty,m_L)$, $F$ is the free map.
\end{proof}

Note that distinct first-spike-time intervals can share the same final potential $G_k$ and merge into fewer pieces: for instance, $\beta=\theta=1$, $u_r=0$, and $I=(2,2)$ give $a_1=-1$, $a_2=-3$, hence three first-spike intervals $(-\infty,-3)$, $[-3,-1)$, $[-1,\infty)$, but a reset at step~1 fires again at step~2 ($0+2\ge 1$), so $G_1=G_2=0$ and the merged map has only two pieces. Two further facts follow directly: the first spike time is non-increasing in $u_0$ (the level sets above are ordered), and the proof uses only $\beta>0$, so it covers negative inputs, any $u_r$, $\beta=1$ (IF neurons) and even $\beta>1$. A one-line consequence of the definition is
\begin{equation}
a_{k+1}-a_k=\frac{(1-\beta)\theta-I_{k+1}}{\beta^{k+1}},
\label{eq:arec}
\end{equation}
so $a$ decreases exactly at steps with suprathreshold drive $I_{k+1}>(1-\beta)\theta$.

\begin{proposition}[tightness]
\label{prop:tight}
For $0<\beta<1$, $\theta>0$, $u_r=0$ and constant input $I\in\big((1-\beta)\theta,\,(1-\beta)\theta/(1-\beta^L)\big)$, $F$ has exactly $L+1$ pieces.
\end{proposition}
\begin{proof}
By \eqref{eq:arec}, $a_k$ is strictly decreasing, so every $k$ is a record. From $u_r=0$ the neuron reaches $I(1-\beta^m)/(1-\beta)<\theta$ after $m\le L$ steps, so it does not fire again after a reset and $G_k=I(1-\beta^{L-k})/(1-\beta)$ are pairwise distinct; no two pieces merge.
\end{proof}

\begin{corollary}[time-varying parameters]
\label{cor:tv}
Let step $t$ be $f_t(u)=\alpha_tu+I_t$ if $\alpha_tu+I_t<\theta_t$ and $f_t(u)=r_t$ otherwise, with $\alpha_t>0$ and arbitrary real $I_t,\theta_t,r_t$. Then Theorem~\ref{thm:structure} holds with $\beta^k$ replaced by $A_k=\prod_{j\le k}\alpha_j$, $b_k$ by the corresponding free response, and $a_k=(\theta_k-b_k)/A_k$.
\end{corollary}
The proof of Theorem~\ref{thm:structure} only uses that the free trajectory is increasing in $u_0$ and that a spike erases $u_0$, so it carries over unchanged. This covers input-dependent leaks (e.g.\ conductance-based input $u\mapsto(\beta-g_t)u+g_tE$ while $\beta-g_t>0$), learned per-step time constants, and thresholds that vary in time but do not depend on the neuron's own spikes. The composition operator is unchanged, since it only manipulates $(A,B)$ pairs. In exact arithmetic, composed maps for random time-varying parameters ($\alpha_t$ also above 1) matched the serial recurrence in all 2000 test cases. Refractory periods also preserve forgetting. After a spike the trajectory no longer depends on $u_0$, so segment maps keep the same form; they must be indexed by the refractory counter at the segment start (we have not implemented this).

\paragraph{Closure and composition.}
Let $\mathcal H$ be the set of maps that are affine with positive slope on $(-\infty,x_0)$ and piecewise constant with finitely many left-closed pieces on $[x_0,\infty)$ (possibly $x_0=+\infty$). The composition of the segment maps of two adjacent segments is the segment map of their concatenation, so by Theorem~\ref{thm:structure}:

\begin{corollary}[monoid]
Segment maps form a monoid under composition, and the composition of maps covering $L_1$ and $L_2$ steps has at most $L_1+L_2+1$ pieces.
\end{corollary}

Concretely, for $F=(A,B;\,x_0<\dots<x_{n-1};\,c_0,\dots,c_{n-1})$ followed by $g=(A',B';\,y_0<\dots;\,d_\cdot)$, the composite $g\circ F$ is
\begin{itemize}
\item affine, $A'A u+A'B+B'$, for $u<\min\big(x_0,(y_0-B)/A\big)$;
\item equal to $d_j$ on the pull-backs $[(y_j-B)/A,(y_{j+1}-B)/A)$ of $g$'s pieces, restricted to $u<x_0$;
\item equal to $g(c_i)$ on $[x_i,x_{i+1})$.
\end{itemize}
Because every pulled-back breakpoint lies below $x_0\le x_i$, the two breakpoint lists are \emph{concatenated, not merged}. A naive representation that stores the constants $c_i$ only in breakpoint order needs $n_F$ binary searches for $g(c_i)$, taking $O(n_g+n_F\log n_g)$ work, because the $c_i$ are not monotone in $i$. Maintaining a sorted table of distinct constants removes this logarithmic factor:

\begin{theorem}[linear-time composition]
\label{thm:linearcompose}
Represent each map $F\in\mathcal H$ by $(A,B)$, its sorted breakpoints $x_0<\dots<x_{p-1}$, its sorted table of distinct referenced constants $u_0<\dots<u_{q-1}$ ($q\le p$), and per-piece value indices $\mathrm{cid}_F[i]\in\{0,\dots,q-1\}$ with $c_i=u_{\mathrm{cid}_F[i]}$. Then the composite $H=g\circ F$ in the same representation can be computed in $O(n_F+n_g)$ worst-case work (matching the $\Omega(n_F+n_g)$ output size) and $O(\log(n_F+n_g))$ parallel depth.
\end{theorem}
\begin{proof}
Let $g$ have slope $A'>0$, intercept $B'$, sorted breakpoints $y_0<\dots<y_{r-1}$ and sorted constants $w_0<\dots<w_{s-1}$ ($s\le r$).
(1)~Evaluate $g$ on all $u_t$ by a single two-pointer linear pass of the sorted list $u_0<\dots<u_{q-1}$ against $y_0<\dots<y_{r-1}$, in $O(q+r)$ time. Let $k$ be the number of $u_t<y_0$; their images $a_t=A'u_t+B'$ ($t<k$) remain strictly increasing because $A'>0$, while every $u_t\ge y_0$ maps to one of $g$'s own constants $w_{\mathrm{cid}_g[j(t)]}$.
(2)~Concatenate $g$'s pulled-back breakpoints $(y_j-B)/A<x_0$ with $F$'s breakpoints $x_i$ in $O(p+r)$ time, recording for each piece whether its output comes from $\{a_t\}_{t<k}$ or $\{w_b\}_{b<s}$ and marking which entries of each list are referenced.
(3)~Merge the two strictly increasing referenced lists into the sorted constant table of $H$ (deduplicating equal values) in $O(k+s)$ time, obtaining the rank maps from $\{a_t\}$ and $\{w_b\}$ to the merged table.
(4)~Remap every piece's index in $O(1)$, drop adjacent pieces with equal indices, and compact any newly unreferenced table entries in $O(p+r+q+s)$ time.
Since $q\le p\le n_F$ and $s\le r\le n_g$, total work is $O(n_F+n_g)$. Each step reduces to prefix sums and merging two sorted arrays, giving $O(\log(n_F+n_g))$ parallel depth.
\end{proof}

In exact rational arithmetic (E34), the linear-time composition matched the binary-search operator and the serial recurrence on all \LinCompTrials\ randomized instances (including $\beta\ge 1$, $u_r\neq 0$, negative inputs and exact breakpoint ties). On realizable worst-case segment pairs of length $n$ whose constants fall inside $g$'s breakpoints, its operation count stays constant at $\LinCompOpsPerN\,n$ from $n=128$ to $n=32{,}768$ while binary-search composition grows from $\LinCompOldSmall\,n$ to $\LinCompOldBig\,n$ ($\LinCompOpRatio\times$ fewer operations at $n=32{,}768$).

\begin{figure}[t]
\centering
\includegraphics[width=0.95\linewidth]{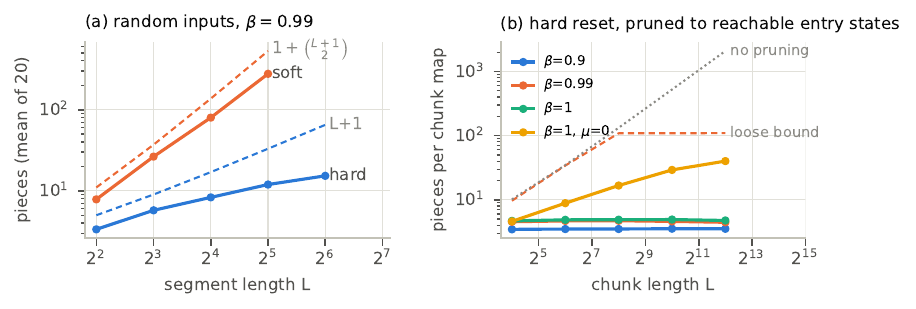}
\caption{(a) Mean number of pieces of exact segment maps for random inputs ($I_t\sim\mathcal N(0.15,0.3^2)$, 20 draws per point, exact rational arithmetic). Dashed lines: the worst-case bounds $L+1$ (hard) and $1+L(L+1)/2$ (soft); soft reset was evaluated up to $L=32$. (b) Hard reset, float64, $T=16{,}384$, 64 neurons: mean pieces per chunk map when pruning to the reachable entry interval given by the lower envelope (Lemma~\ref{lem:env}), for inputs $\mathcal N(\mu,0.3^2)$ with $\mu=0.15$ unless noted. Dashed: the same quantity with the loose global bound ($\beta=0.99$). Dotted: no pruning.}
\label{fig:pieces}
\end{figure}

% ---------------------------------------------------------------------------
\section{Soft reset: a tight quadratic bound}
\label{sec:soft}

With subtractive reset, $u_t=v_t-\theta s_t$; every piece of the segment map is affine with slope $\beta^L$, but the map jumps down at each breakpoint and is not monotone.

\begin{theorem}
\label{thm:soft}
Let $0<\beta\le1$ and $\theta>0$. The $L$-step soft-reset segment map has at most $1+L(L+1)/2$ pieces.
\end{theorem}
\begin{proof}[Proof sketch (full proof in App.~\ref{app:soft})]
Let $N_t$ be the spike count up to $t$. For $u_0<u_0'$ define $d_t=N'_t-N_t$ and $\Phi_t=(u'_t+\theta N'_t)-(u_t+\theta N_t)$. Since $u_t+\theta N_t=\beta u_{t-1}+I_t+\theta N_{t-1}$,
\[
\Phi_t=\beta\,\Phi_{t-1}+(1-\beta)\,\theta\,d_{t-1},
\]
and an induction gives $d_t\ge0$ and $\Phi_t>0$ for all $t$: the spike count is non-decreasing in $u_0$, and on each level set $\{N_t=n\}$ (an interval) the potential is strictly increasing. A new breakpoint at step $t$ is a continuous crossing $u_{t-1}(u_0)=c_t$, of which there is at most one per level set of $N_{t-1}$, i.e.\ at most $t$. Summing over $t$ gives $L(L+1)/2$ breakpoints.
\end{proof}

The bound is tight:

\begin{theorem}[tightness]
\label{thm:softtight}
Let $L\ge1$, $\theta>0$, and let the input be constant, $I_t\equiv I\in(0,\theta)$, with $I/\theta$ not a rational number of denominator less than $L$. There is $\delta>0$ such that, for all but finitely many $\beta\in(1-\delta,1)$, the soft-reset segment map has exactly $1+L(L+1)/2$ pieces.
\end{theorem}

The proof (App.~\ref{app:softtight}) shows that at $\beta=1$ the spike pattern switches at the $L(L+1)/2$ distinct points $k\theta-tI$, $1\le k\le t\le L$. All these patterns survive a small decrease of $\beta$, and for generic $\beta$ their intercepts are distinct. In exact arithmetic, the construction gives exactly $1+L(L+1)/2$ pieces for every $L\le16$ we tried at $\beta\in\{0.99,0.999,0.9999\}$; at $\beta=0.9$ it does so up to $L=7$, and at $\beta=1$ it collapses to $L+1$. The lexicographic lemma held in all $2.66\times10^6$ exact comparisons we made. Fig.~\ref{fig:pieces}a shows the typical gap: on random inputs soft-reset maps have 2--30$\times$ more pieces than hard-reset maps (the ratio grows with $L$ and $\beta$) and approach the quadratic envelope.
The contrast with iterative methods is worth noting: fixed-point formulations are most natural for soft reset~\citep{feng2025fpt}, whereas in map space hard reset is easier, because forgetting collapses all trajectories that fire at the same step into one constant.

% ---------------------------------------------------------------------------
\section{Which resets compose cheaply?}
\label{sec:classes}

Hard and soft reset are two points in a larger space. Consider a one-dimensional neuron whose step is $u\mapsto f_t(u)$ below the threshold and $u\mapsto r(f_t(u))$ at or above it, where $f_t(u)=\beta_tu+I_t$ with $\beta_t>0$ and $r$ is a reset map. Count the pieces of the $L$-step map, i.e.\ the maximal intervals of initial states with a constant spike pattern.

\begin{theorem}[reset classes]
\label{thm:classes}
\begin{enumerate}[label=(\alph*),leftmargin=*]
\item If $r$ is constant (the reset forgets $v$), there are at most $L+1$ pieces, and this is tight.
\item If $r$ and all $f_t$ are continuous, strictly increasing and non-expanding ($1$-Lipschitz), and $r(\theta)<\theta$, there are at most $1+L(L+1)/2$ pieces, and this is tight.
\item Neither hypothesis of (b) can be dropped ($\theta>0$). (i) \emph{Order:} for every strictly decreasing affine reset $r(v)=\theta-\delta-\gamma(v-\theta)$ with $\gamma>0$, every $\beta>0$ and every $L$, there are inputs for which the $L$-step map has $2^L$ pieces. (ii) \emph{Non-expanding leak:} for soft reset, zero input and $1<\beta\le2$ there are at least $\beta^L$ pieces. (iii) \emph{Non-expanding reset:} for $\beta=1$, $r(v)=\gamma(v-\theta)$ with $\gamma>1$ and constant input $\theta/\gamma$ there are at least $\gamma^{\lfloor L/\lceil\gamma\rceil\rfloor}$ pieces. For every affine reset, $2^L$ is an upper bound.
\end{enumerate}
\end{theorem}

Part (a) is Theorem~\ref{thm:structure} together with Corollary~\ref{cor:tv}. Part (b) generalizes Theorem~\ref{thm:soft}. Its proof (App.~\ref{app:classes}) replaces the potential $\Phi_t$ by the invariant ``$u'_t-u_t>-d_t\Delta$'', where $d_t\ge0$ is the spike-count difference of two trajectories and $\Delta=\theta-r(\theta)$ is the drop caused by a reset at threshold. For leaky dynamics ($\beta_t\le1$) with any inputs, (b) covers soft reset, proportional reset $r(v)=\gamma v$ ($0<\gamma\le1$, $\theta>0$), and every affine reset $r(v)=\gamma v+\delta$ with $0<\gamma\le1$ and $r(\theta)<\theta$. Tightness follows from Theorem~\ref{thm:softtight}. The monotonicity lemma behind (b) held in all $8.9\times10^6$ exact comparisons we made with $\beta\le1$ and $\gamma\le1$.

Part (c) (App.~\ref{app:lower}) shows that the two hypotheses of (b) are exactly what keeps the maps small. In (i), a decreasing reset turns every cut into a fold: the two halves of a cut piece land on overlapping intervals, so a single threshold cuts all pieces again at the next step, and the number of pieces doubles every step. If the reset is continuous at the threshold ($\delta=0$) and $\beta,\gamma\le1$, the construction needs only bounded states and inputs. With a drop ($\delta\neq0$) its inputs grow geometrically with $L$; whether bounded inputs suffice in that case is open, and hill-climbing over bounded inputs stayed below the quadratic bound for $r(v)=-v/2$ (Table~\ref{tab:resets}). Parts (ii) and (iii) follow from a counting lemma: an $L$-step map that sends a bounded interval into itself with slopes of modulus at least $\Lambda$ has at least $\Lambda$ pieces. For $\beta=2$, (ii) is the doubling map. In exact arithmetic, checked against the serial recurrence on every piece, the construction of (i) gave exactly $2^L$ pieces for all $L\le\RevLmax$ in each of \RevConfigs\ parameter sets, including $r(v)=-v/2$; (ii) exceeds the quadratic bound from $L=\ExpTwoFirst$ for $\beta=2$ and from $L=\ExpThreeHalvesFirst$ for $\beta=3/2$ ($\ExpThreeHalvesPieces$ pieces against $\ExpThreeHalvesQuad$ at $L=\ExpThreeHalvesL$); (iii) exceeds it from $L=\GamTwoFirst$ for $\gamma=2$. An expanding reset breaks the quadratic bound even when the leak contracts: $\beta=0.9$, $r(v)=\tfrac32(v-1)$ and constant input $\tfrac12$ give $\GamLeakyPieces$ pieces at $L=\GamLeakyFirst$.

The theorem gives sufficient conditions, each shown necessary by a counterexample, rather than a classification of every reset. Resets that \emph{forget} give linear maps. Resets that \emph{preserve order}, in dynamics that do not expand, give quadratic maps. Dropping order preservation or non-expansion allows exponentially many pieces, as many as an affine reset can produce. Where exactly the boundary lies inside the excluded classes (for instance, for order-reversing resets with a drop and bounded inputs) is open. For the first two classes an exact scan has polylogarithmic depth and polynomial work; for the excluded ones, any representation of segment maps by their pieces is exponential in the worst case. The hard reset sits in the cheapest class because a spike erases the incoming state.

\begin{table}[t]
\centering\small
\input{tab_resets.tex}
\caption{Number of pieces of $L$-step maps for different reset rules (exact arithmetic). Rows 1--6: largest number found by hill-climbing over inputs in $[-1,1.5]$ ($\beta\in\{0.5,0.9,0.99\}$), which gives lower bounds on the maximum. ``Construction'': the explicit inputs of Theorem~\ref{thm:classes}(c)(i), which are not confined to $[-1,1.5]$ when the reset has a drop. Last three rows: the bounds of Theorem~\ref{thm:classes}(a), (b) and (c).}
\label{tab:resets}
\end{table}

% ---------------------------------------------------------------------------
\section{Typical size and reachable-domain pruning}
\label{sec:domain}

How large are segment maps for typical, rather than worst-case, inputs? By Theorem~\ref{thm:structure}, partitioning $\mathbb R$ by first-spike time gives $1+R_L$ unmerged pieces, where $R_L$ is the number of records of $a_k=(\theta-b_k)/\beta^k$ (the exact size stored by the unmerged chunk builder of Sec.~\ref{sec:algo}, and an upper bound on the merged piece count when adjacent intervals share $G_k=G_{k'}$, as in the $\beta=\theta=1, u_r=0, I=(2,2)$ example of Sec.~\ref{sec:structure}). For random inputs, $R_L$ has an exact description in terms of fluctuations of random walks.

\begin{theorem}[typical unmerged size]
\label{thm:typical}
Let $I_1,\dots,I_L$ be i.i.d.\ with a continuous distribution and $0<\beta\le1$, and let $R_L$ be the number of records of $a_k=(\theta-b_k)/\beta^k$ (so the map has $1+R_L$ first-spike-time intervals, and at most $1+R_L$ merged pieces).
\begin{enumerate}[label=(\alph*),leftmargin=*]
\item $\mathbb E R_L=\sum_{n=0}^{L-1}\pi_n$, where $\pi_n=\Pr[W_m>\theta(1-\beta^m)\text{ for }m=1,\dots,n]$ and $W_m=\sum_{i=1}^m\beta^{i-1}I_i$. The $\pi_n$ decrease to a limit $\pi_\infty$, and $\mathbb E R_L/L\to\pi_\infty$. If $\beta<1$ and $\mathbb E|I_1|<\infty$, then $\pi_\infty>0$ if and only if $\Pr[I_1>(1-\beta)\theta]>0$; otherwise $R_L=1$ almost surely.
\item For $\beta=1$, $\sum_{n\ge0}\pi_ns^n=\exp\big(\sum_{k\ge1}\tfrac{s^k}{k}\Pr[S_k>0]\big)$ with $S_k=I_1+\dots+I_k$. If the inputs are symmetric, then for every such input distribution
\[\mathbb E[1+R_L]=1+(2L-1)\binom{2L-2}{L-1}4^{-(L-1)}=1+2\sqrt{L/\pi}+O(L^{-1/2}).\]
If $\sum_k\Pr[S_k>0]/k<\infty$ (drift to $-\infty$), $\mathbb E R_L$ stays bounded; if $\sum_k\Pr[S_k\le0]/k<\infty$ (drift to $+\infty$), $\mathbb E R_L\sim\pi_\infty L$ with $\pi_\infty=\exp\big(-\sum_k\Pr[S_k\le0]/k\big)>0$.
\end{enumerate}
\end{theorem}

The proof (App.~\ref{app:typical}) reverses time: $k$ is a record iff the input sum over every suffix of $[1,k]$ clears a barrier, and for i.i.d.\ inputs the reversed sums are a random walk, discounted if $\beta<1$. For $\beta=1$ the records with $a_k<\theta$ are exactly the strict ascending ladder epochs of the walk $S_k$, and part~(b) is classical fluctuation theory: the Sparre Andersen theorem and the duality lemma~\citep{sparreandersen1954,feller1971}. What is specific to spiking neurons is the moving barrier $\theta(1-\beta^m)$ of the leaky case and, below, the restriction to reachable states. Two consequences explain what we measure. First, a leaky neuron whose input exceeds $(1-\beta)\theta$ with positive probability has records at a positive rate $\pi_\infty$, so its unpruned maps grow linearly with $L$ (Fig.~\ref{fig:pieces}b, dotted), however small the typical state space is; if the input never exceeds $(1-\beta)\theta$, then $a_k$ is non-decreasing by \eqref{eq:arec} and the map has at most two pieces. Second, a perfect integrator with zero drift sits exactly at the critical point between bounded and linear growth, and its unmerged maps grow like $2\sqrt{L/\pi}$ for \emph{every} symmetric input law, including heavy-tailed ones. We checked the theorem by simulation: for \TypLaws\ symmetric laws (Gaussian, uniform, Laplace, Cauchy, Student-$t$ with 1.5 degrees of freedom) and $L$ up to \TypLmax, the deviations of the mean of $1+R_L$ from the closed form, in standard errors, had mean $\TypZMean$ and standard deviation $\TypZSd$ over the \TypZN\ (law, $L$) pairs, as expected if the formula holds; for skewed inputs ($\mathrm{Exp}(1)-1$) it matched the generating function of (b), computed exactly, within $\TypSkewMaxDiff$; and $1+R_L$ equalled the unmerged piece count (merging disabled) of exact rational segment maps in \TypExactCases\ random cases.

Most of these breakpoints lie at potentials that are never reached: by \eqref{eq:arec}, $a_k$ is rescaled by $\beta^{-k}$ and drifts to $\pm\infty$. A map only needs to be correct on the states that can actually enter its segment.

\begin{lemma}[pruning]
Let every state entering a segment lie in $[\ell,h]$. Dropping a new breakpoint $z>h$, and dropping new breakpoints once some breakpoint $\le\ell$ exists, leaves the map unchanged on $[\ell,h]$.
\end{lemma}

The upper end is easy: $h=\max(u_0,\theta,u_r)$. A global lower bound such as\[\ell=\min(u_0,u_r,0)+\min(0,\min\nolimits_tI_t)/(1-\beta)\]is valid but very loose for $\beta\to1$. A tight bound comes from the same algebra as the scan itself:

\begin{lemma}[lower envelope]
\label{lem:env}
Let $l_0=u_0$ and $l_t=\min(u_r,\ \beta l_{t-1}+I_t)$. Then $l_t\le u_t$ for all $t$. The maps $u\mapsto\min(c,au+b)$ with $a>0$ are closed under composition, since $\min(c_2,a_2\min(c_1,a_1u+b_1)+b_2)=\min(c',a'u+b')$, so $l$ at every chunk boundary can be computed by a scan over three-parameter maps (a discounted Lindley / min-affine scan~\citep{lindley1952,greenberg1991,baccelli1992}).
\end{lemma}
\begin{proof}
By induction: $u_t$ is either $u_r$ or $v_t=\beta u_{t-1}+I_t\ge\beta l_{t-1}+I_t$, and both are $\ge l_t$.
\end{proof}

How many breakpoints fall into the reachable window? With $h=\theta$ (states that enter a segment after a step are below $\theta$ or equal to $u_r<\theta$), the answer is again a fluctuation quantity.

\begin{theorem}[in-domain unmerged size]
\label{thm:indomain}
Let the inputs be as in Theorem~\ref{thm:typical}, let $\ell<\theta$ be independent of them (as is the envelope bound when inputs are independent across time), and let $w=\theta-\ell$. The expected number of first-spike-time record breakpoints of the $L$-step map in $[\ell,\theta]$ (equivalently, unmerged pieces minus one, and an upper bound on merged breakpoints in $[\ell,\theta]$) is
\[D_L=\sum_{k=1}^{L}\Pr\big[W_m>\theta(1-\beta^m)\text{ for }m=1,\dots,k,\ \ W_k<\theta-\ell\beta^k\big].\]
$D_L$ is non-decreasing in $L$ and, for every $L$,
\[D_L\le\mathbb E\,U_\beta(w),\qquad U_\beta(x)=\sum_{n\ge1}\Pr\Big[\sum_{j=1}^n\beta^{1-j}H_j\le x\Big],\]
where $H_1,H_2,\ldots$ are i.i.d.\ copies of the first strict ladder height below $0$ of the walk $\sum_{i\le k}\big((1-\beta)\theta-I_i\big)\beta^{-i}$ ($H=\infty$ if it never goes below $0$). For $\beta=1$, $D_L\uparrow\mathbb E\,U_1(w)$ as $L\to\infty$, where $U_1$ is the renewal function of the strict ascending ladder heights of $S_k$; $U_1(x)\sim\sqrt2\,x/\sigma$ as $x\to\infty$ for symmetric inputs with variance $\sigma^2$, and $U_1(x)\sim\pi_\infty x/\mu$ for inputs with mean $\mu>0$ and $\sum_k\Pr[S_k\le0]/k<\infty$.
\end{theorem}

The proof (App.~\ref{app:typical}) uses that after each ladder epoch $k_j$ of $a$ the walk restarts with increments scaled by $\beta^{-k_j}\ge\beta^{-j}$, so the window is used up at least geometrically fast; for $\beta=1$ the scaling is absent and the bound is attained as $L\to\infty$. If the $b_k$ have densities bounded by $\rho$, a cruder bound is $D_L\le\rho\,w\,\beta/(1-\beta)$, since $a_k\in[\ell,\theta]$ confines $b_k$ to an interval of length $w\beta^k$. Either way, the in-domain size is governed by the memory time and the width of the reachable window, not by the segment length.

The bound is close to what we measure (Fig.~\ref{fig:pieces}b, Table~\ref{tab:indomain} in App.~\ref{app:extra}). With the envelope of Lemma~\ref{lem:env} the window is narrow, and chunk maps have 2--5 pieces on average, with a 99th percentile of at most 10, for $\beta\in\{0.9,0.99,0.999,1\}$ under positive drift, independently of the chunk length from 16 to 4096; there, $1+\mathbb EU_\beta(w)$, evaluated by Monte Carlo on the measured windows, exceeds the measured mean by at most \InDomGapPos\ pieces, and for $\beta=1$, where it is the limit, it is within \InDomGapOne\ of the measured mean for every $L\ge64$. With the loose global bound, $\beta=0.99$ needs about 110 pieces; without pruning, the count grows linearly. Theorem~\ref{thm:indomain} also explains the one exception, $\beta\to1$ with zero drift. There the envelope gap $\theta-l_t$ is a reflected random walk that grows like $\sqrt t$, and the in-domain size grows with the window, like $\sqrt2\,w/\sigma$, until the segment length limits it to the unpruned count $2\sqrt{L/\pi}$ (40 pieces at $L=4096$ for $\beta=1$, against a bound of \InDomZeroBound). Across all \InDomCells\ settings of Table~\ref{tab:indomain}, the measured means stayed below the bound up to Monte Carlo error (largest excess \InDomMaxZ\ standard errors), and the time-reversal formula for $D_L$ matched them with z-scores of mean $\InDomRevZMean$ and standard deviation $\InDomRevZSd$.

% ---------------------------------------------------------------------------
\section{Algorithms}
\label{sec:algo}

\paragraph{Tree scan.}
With the monoid of Sec.~\ref{sec:structure} and the linear-time composition of Theorem~\ref{thm:linearcompose}, a Blelloch-style scan builds segment maps bottom-up on a balanced tree and then pushes \emph{scalar} states top-down (a node passes $u_{\rm in}$ to its left child and $M_{\rm left}(u_{\rm in})$ to its right child), so prefix maps are never materialized. Level $\ell$ holds $T/2^\ell$ maps of at most $2^\ell+1$ pieces, so the total size at every level is at most $2T$; by Theorem~\ref{thm:linearcompose}, each level takes $O(T)$ work and $O(\ell)$ depth, giving $O(T\log T)$ total up-sweep work and $O(\log^2T)$ depth in the worst case (down from $O(T\log^2T)$ with binary-search composition). The scalar down-sweep performs one $O(\ell)$ binary search per internal node at level $\ell$, for $\sum_{\ell=1}^{\log_2T}(T/2^\ell)O(\ell)=O(T)$ total work. With pruning, Theorem~\ref{thm:indomain} keeps expected map sizes bounded. Once each step's incoming state is known, $s_t$ and $u_t$ follow pointwise from \eqref{eq:lif}. Exact rational implementations of both tree scans match the serial recurrence on all 3000 randomized test cases, including inputs that land exactly on breakpoints (and on worst-case Proposition~\ref{prop:tight} inputs, E34 confirms constant $\LinTreeUp\,T\log_2T$ up-sweep and $\LinTreeDown\,T$ down-sweep operation counts up to $T=16{,}384$).

\paragraph{Two-level GPU scan.}
For GPUs we use a two-level variant (Alg.~\ref{alg:twolevel}). Chunks of $C$ steps are folded into maps by right-multiplying one step at a time: appending step $t$ to a map $(A,B,\ldots)$ adds at most one breakpoint, $z=(\theta-I_t-\beta B)/(\beta A)$, at the low end (if $z<x_{\min}$), and pushes every stored constant through $f_t$ using exactly the serial arithmetic. Maps are stored with a fixed capacity of $K$ breakpoints after pruning to $[l_{mC},h]$, where $l_{mC}$ comes from a preceding two-level scan of the envelope (Lemma~\ref{lem:env}; one extra pass over the inputs with $O(1)$ work per step); a chunk whose map would exceed $K$ is flagged, and during the carry its end state is computed serially instead. The output is therefore exact for any $K\ge1$, and $K$ only trades work against fallback frequency. Note the architectural distinction from the full tree scan: the two-level GPU algorithm relies on Theorem~\ref{thm:structure} and Lemma~\ref{lem:env} to summarize each chunk into a tiny register-resident table without knowing its entry state, and then executes a sequential scalar carry over the $M=T/C$ chunks rather than invoking general map--map composition $g\circ F$. When no chunk overflows capacity $K$, its critical-path depth is $O(C+M)$ (hence $O(\sqrt T)$ for $C=\sqrt T$), \emph{independently of the number of spikes}; its work is $O(TK)$. If $F\in\{0,\dots,M\}$ chunks on a recurrence overflow capacity $K$ and trigger the serial fallback inside the carry kernel, the carry performs $O(M+FC)$ sequential work, raising the critical-path depth to $O((1+F)C+M)$ (up to $O(T)$ in the worst case when $F=M$, whereas the unbounded-capacity tree scan of Theorem~\ref{thm:linearcompose} retains worst-case $O(\log^2 T)$ depth without overflow fallback). Map--map composition is exercised in the three-level GPU variant (App.~\ref{app:moreexp}), which lowers overflow-free depth to $O(C+G+M/G)$ at the cost of extra composition work.

\begin{figure}[t]
\refstepcounter{algo}\label{alg:twolevel}
\hrule\smallskip
\noindent\textbf{Algorithm~\thealgo}\quad Two-level exact scan for a hard-reset LIF layer (all neurons in parallel)
\smallskip\hrule
\begin{enumerate}[leftmargin=2em,label=\arabic*:]
\item \textbf{Envelope} (two-level scan of $\min(c,au+b)$ maps): lower bounds $l_{mC}$ on every chunk-entry state.
\item \textbf{Build} (parallel over chunks $m$): fold $f_{mC+1},\ldots,f_{mC+C}$ into a map $M_m$ pruned to $[l_{mC},h]$ with $\le K$ breakpoints; flag overflow.
\item \textbf{Carry} (sequential over $m$): $\sigma_0=u_0$; $\sigma_{m+1}=M_m(\sigma_m)$, or the serial end state if $M_m$ overflowed.
\item \textbf{Replay} (parallel over chunks): run \eqref{eq:lif} for $C$ steps from $\sigma_m$, writing $u_t,s_t$.
\item \textbf{Repair} (optional): while $\sigma_{m+1}\neq$ replayed end state of chunk $m$ for some $m$, set $\sigma_{m+1}$ to it and replay.
\end{enumerate}
\hrule
\end{figure}

\paragraph{Soft-reset scan.}
Theorem~\ref{thm:classes}(b) makes the same strategy available for subtractive reset. A soft-reset segment map has a common slope $\beta^L$ and piecewise-constant offsets. We store its pieces with explicit endpoints $[x_l,x_r)$ and offsets. At each step, a piece is either unchanged, shifted down by $\theta$, or split at the preimage of the threshold. The list is then pruned to the reachable entry interval and compacted, with the source of every output slot found by binary search over prefix sums ($O(K\log K)$ work per step). The reachable interval now needs an upper end as well; $h_t=\max(\theta,\beta h_{t-1}+I_t-\theta)$ is again a scan, over max-affine maps. With a detached reset the adjoint has the constant coefficient $\beta$, so the backward pass is a single FFT convolution.

\paragraph{Affine-reset scan.}
The same representation covers the whole order-preserving class of Theorem~\ref{thm:classes}(b) with affine resets $r(v)=\gamma v+\delta$, $0\le\gamma\le1$, which contains hard ($\gamma=0$) and soft ($\gamma=1$, $\delta=-\theta$) reset. Each piece now carries its own slope ($\beta^L\gamma^k$ after $k$ spikes), and a spike maps a piece $(a,b)$ to $(\gamma\beta a,\gamma(\beta b+I_t)+\delta)$; otherwise build, carry, replay and repair are unchanged. Its gradients with respect to $I$, $u_0$, $\beta$, $\gamma$ and $\delta$ come from a reverse affine scan. In tests over six $(\gamma,\delta)$ pairs and two leaks, the repaired scan was bit-identical to the serial loop, and its gradients matched a float64 BPTT reference to $\sim10^{-6}$. Fitting this model to the recordings of Sec.~\ref{sec:fit} with the scan took a median $\AffSpeed\times$ ($\AffSpeedMin$--$\AffSpeedMax\times$) less time per iteration than with the serial kernel (App.~\ref{app:affine}).

\paragraph{Adaptive thresholds.}
For ALIF neurons the state is $(u,w)$, with threshold $\theta_0+w$ and $w\leftarrow\rho w+qs$. By Proposition~\ref{prop:alif} (App.~\ref{app:alif}), a chunk map is affine where no spike occurs, and after a first spike at step $k$ it is a one-dimensional map $\Psi_k$ of the adaptation $x=\rho^kw_0+q$, because the reset erases $u$. We build it on a box $[l_u,h_u)\times[l_w,h_w]$ of entry states. An unspiked state fires at step $j$ iff $u_0\ge g_j(w_0)$ for a line $g_j$ that depends only on the inputs, so the first-spike regions are delimited by those lines that are not dominated by an earlier one on the box; each $\Psi_k$ is tracked as explicit $x$-intervals on which the final $u$ is constant and the final $w$ affine, split and compacted as in the soft scan. Unlike for LIF, we have no tight bound on the reachable $w$: in exact computations (App.~\ref{app:alif}), maps built on the $w$-range reachable by any spike history had up to $\AlifKillRigMax$ pieces on average per chunk, whereas boxes of half-width $0.1q$ around the true entry adaptation had $\AlifKillOracleMin$--$\AlifKillOracleMax$. We therefore centre the box on a \emph{prediction} --- in a fitting loop, the trajectory of the previous iterate; otherwise, a simulation of the four preceding chunks from $(u_r,0)$ --- and let the carry verify it: a state outside its box is advanced serially through that chunk. The output is exact for any prediction, which only affects speed; unlike for LIF, the depth of the scan now depends on how many chunks are mispredicted. The backward pass needs no maps: with a detached reset, the adaptation adjoint obeys the scalar affine recurrence $\lambda^w_{t-1}=(\rho-q\sigma'_t)\lambda^w_t-\sigma'_tg_t$, and the membrane adjoint is affine given $\lambda^w$, so two affine scans suffice.

\paragraph{Exactness in floating point.}
In exact arithmetic, every carried state equals the serial one. In floating point, the scan and the serial loop differ in how the affine part $A=\beta^C$ and the breakpoints are evaluated, so a state within rounding distance of a breakpoint could select a different piece. Since the replay executes the serial instruction sequence, the repair step of Alg.~\ref{alg:twolevel} is a fixed-point iteration whose unique fixed point is the serial trajectory, and it reaches it in at most $M$ rounds (by induction over chunks). In practice it terminates after 0--2 rounds, longer only during long silent stretches when the forgetting property does not apply (Sec.~\ref{sec:exp}).

\paragraph{Automatic dispatch.}
Serial and scan evaluation produce the same spikes and BPTT-equivalent gradients, so either can be used in each pass. Our layer therefore picks the forward and the backward implementation separately from $(N,T)$: the scan forward when $N\le1{,}024$ and $T\ge16{,}384$, the scan backward when $N\le1{,}024$ and $T\ge1{,}024$, and the serial kernels otherwise. The thresholds are read off the RTX~5090 measurements below and should be recalibrated for other hardware.

\paragraph{Backward pass.}
With surrogate derivative $\sigma'$ and $J_t=\partial u_t/\partial v_t$ ($1-s_t$ with detached reset, plus $(u_r-v_t)\sigma'(v_t-\theta)$ otherwise), the adjoint $\lambda_t=\mathrm dL/\mathrm dv_t$ obeys
$\lambda_t=\beta J_t\lambda_{t+1}+g^s_t\sigma'(v_t-\theta)+J_tg^u_t$,
a linear time-varying recurrence that is solved by an affine scan. This is standard~\citep{he2026fidlif,tachyon2026}, and we use the same two-level layout (chunk composition, carry, replay). Because the forward states are bit-identical to the serial ones, the gradients equal those of serial BPTT with surrogate gradients up to the rounding of the reassociated sum.

% ---------------------------------------------------------------------------
\section{Experiments}
\label{sec:exp}

Implementations: a rational-arithmetic reference, a PyTorch prototype, and Triton kernels (App.~\ref{app:impl}). GPU results are on one RTX~5090 (torch 2.8, CUDA 12.8, Triton 3.4), float32.

\paragraph{Correctness.}
(i) Exact arithmetic: the tree scan, step-by-step composition and the closed form of Theorem~\ref{thm:structure} agree with the serial recurrence on 3000 random cases ($L\le40$, $\beta\in\{0.1,\ldots,1\}$, $u_r\neq0$, negative inputs, ties at breakpoints). (ii) Floating point: across 36 GPU configurations ($\beta\in\{0.5,0.9,0.99,1\}$, three input regimes, $K\in\{4,16,64\}$), the scan's float32 spikes differ from the serial kernel's in a fraction $0$ of entries before repair, and its outputs are bit-identical after repair (0--2 repair rounds in most configurations; with negative drift, where neurons stay silent for long stretches, up to 19 rounds for $\beta=0.99$ and 63 for $\beta=1$). The final kernel with envelope pruning (Sec.~\ref{sec:domain}) passes the same test on 24 further configurations ($K\in\{4,16\}$), with 2--6 pieces per chunk map on average. (iii) A near-threshold stress test (PyTorch prototype, Table~\ref{tab:stress}) forces 30\% of the steps to within $\varepsilon$ of the threshold. At $\varepsilon=10^{-7}$, float32 and float64 serial runs disagree on 15\% of spikes, while the float32 scan and the float32 serial loop still agree on every spike without repair. (iv) Gradients of the scan backward match serial BPTT to $7\times10^{-11}$ relative error (float32 kernels; $2\times10^{-16}$ in float64), with both detached and non-detached reset.

\begin{figure}[t]
\centering
\includegraphics[width=\linewidth]{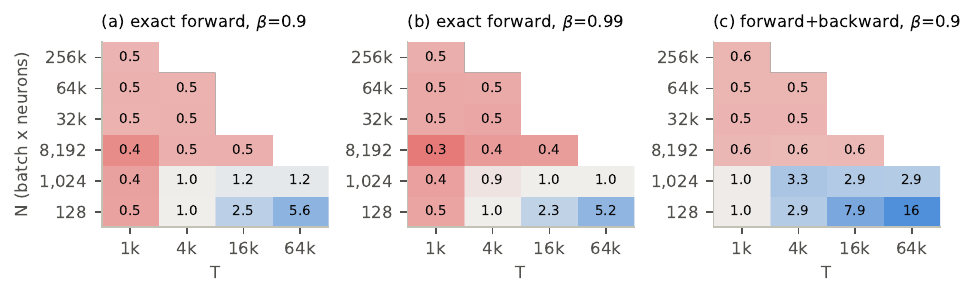}
\caption{RTX~5090: speedup of the exact scan over the tuned fused serial kernel (both float32, both tuned per cell; ratios of median times; red means the scan is slower). $N$ is the number of independent recurrences (batch$\times$neurons). Inputs $\mathcal N(0.15,0.4^2)$, $u_r=0$, $\theta=1$; cells with $N\cdot T>2^{28}$ are omitted.}
\label{fig:gpu}
\end{figure}

\paragraph{Speed: best vs.\ best.}
We compare three float32 implementations, each tuned \emph{per $(N,T)$ cell} over comparable grids: (a) our fused serial Triton kernels --- one thread per recurrence, time-tiled, with the next tile of inputs loaded while the current one is processed; the forward is tuned over 60 tilings (block width, tile depth 2--32, warps) and the backward over 96 (48 tilings, each with and without prefetching), plus the untiled loops (App.~\ref{app:impl}); (b) SpikingJelly 2.0's fused multi-step LIF (forward+backward via autograd); and (c) our scan (Alg.~\ref{alg:twolevel}, without repair), tuned over $C$, $K\in\{8,16,32\}$, build and replay tilings, and the affine-scan backward over chunk length and tilings. Fig.~\ref{fig:gpu} reports speedups of (c) over (a) for $N\ge128$; fewer recurrences are the subject of Sec.~\ref{sec:fit}. The exact forward is faster than the tuned serial kernel for $N\le\FwdWinMaxNNine$ at long $T$, by up to $\FwdMaxNine\times$ for $\beta=0.9$ and $\FwdMaxNineNine\times$ for $\beta=0.99$ (both at $N=\FwdMaxNineN$, $T=\FwdMaxNineT$); at $N=1{,}024$ the gain is small. Forward+backward is up to $\FbMaxNine\times$ faster, because the serial adjoint, which evaluates a sigmoid and reads five arrays per step, is more strongly latency-bound than the forward. Once $N\gtrsim 8$k, the serial kernels saturate the GPU, and the scan's extra work --- $O(K)$ per step in the build phase and additional passes over the inputs --- leaves it at \BigNFbNine\ of the serial speed for $N\ge32$k. With envelope pruning, the measured maps are small for both leak values (at most \MaxPiecesNine\ and \MaxPiecesNineNine\ pieces on average per cell; capacity overflow in at most a fraction \MaxOvfNineNine\ of chunks). Even before repair, the scan's spikes equalled the serial kernel's in every cell. SpikingJelly is \SJvsSerialSmall$\times$ slower than our tuned serial kernels for $N\le8$k; relative to it, the scan is up to $\SJMaxSpeedup\times$ faster forward+backward.

The tuning of the baseline matters. With serial kernels tuned over only four tilings and a backward without prefetching, the baselines are up to $\OldBaselineFwdMax\times$ (forward) and $\OldBaselineBwdMax\times$ (backward) slower, and the speedups would appear as large as $\OldFwdMax\times$ (forward) and $\OldFbMax\times$ (forward+backward). All speed results here use the full grids above on one RTX~5090.

\paragraph{Automatic dispatch.}
Table~\ref{tab:auto} times one layer (forward+backward, library defaults, no per-cell tuning). The serial defaults are the tuned prefetching kernels; the dispatching layer uses the scan forward for $N\le1{,}024$ and $T\ge16{,}384$ and the scan backward for $N\le1{,}024$ and $T\ge1{,}024$, thresholds read off Fig.~\ref{fig:gpu}. On its own, the scan ranges from $\AutoScanMin\times$ to $\AutoMax\times$ the serial speed. The dispatching layer is never slower than the serial kernel ($\AutoMin\times$ to $\AutoMax\times$ over \AutoCells\ cells); since its thresholds were read off measurements of the same cells, this is an in-sample check. In several cells it beats both pure strategies by combining a serial forward with a scan backward. Spikes were bit-identical across the three strategies in \AutoSpikesEq\ cells (largest relative gradient difference: $\AutoGradRel$). In an out-of-sample check on \OosCells\ unseen $(N,T)$ cells ($N\in\{16,64,256,2048,4096,16384\}$, $T\in\{2048,8192,32768,131072\}$, E11b), spikes again matched in all \OosCells\ cells (max relative gradient error $\OosGradRelMax$). For $T\ge 8{,}192$ the dispatcher ran at $\OosLongMin$--$\OosLongMax\times$ the serial speed (reaching $\OosLongMax\times$ at $N=64, T=131{,}072$); at $T=2{,}048$ with $N\le 256$, however, the in-sample $T\ge 1{,}024$ backward threshold was too aggressive against the prefetching serial backward ($\OosShortMin$--$\OosShortMax\times$), showing that the backward crossover should be raised to $T\ge 4{,}096$ on this GPU. Recalibrating the backward threshold to $T\ge 4{,}096$ on the same \OosRecalCells\ unseen cells (E11c) eliminated the $T=2{,}048$ regression ($\OosRecalLongMin$--$\OosRecalMax\times$ for $T\ge 8{,}192$; $\OosRecalMin$--$\OosRecalMax\times$ overall with all \OosRecalCells\ spike trains bit-identical and max relative gradient error $\OosRecalGradMax$).

\begin{table}[t]
\centering\small
\input{tab_auto.tex}
\caption{One LIF layer, forward+backward, library defaults ($\beta=0.9$, RTX~5090, median of 25 runs). The last two columns give speedups over the serial kernels.}
\label{tab:auto}
\end{table}

\paragraph{Long sequences and hours-long single recordings.}
At $N=128$, the two-level forward speedup plateaus once the chunk length reaches its best value ($\LongFwdMaxNine\times$ at $T=65{,}536$ and $\LongFwdLastNine\times$ at $T=262{,}144$ for $\beta=0.9$, Table~\ref{tab:long}, App.~\ref{app:moreexp}). In the extreme single- or few-recording regime where nothing can be batched ($N\in\{1,4,16\}$, $T\in\{2^{20},2^{22},2^{24},2^{26}\}$ --- up to 3.7\,h at 0.2\,ms bins; E31), Table~\ref{tab:longsingle} compares our exact scans against both tuned GPU serial kernels and a single-threaded \texttt{-O3 -march=native} C implementation on the CPU (which is up to $5\times$ faster than GPU serial at $N=1$). Across all \LongSingleCells\ cells ($\beta\in\{0.9,0.99\}$), every scan produced zero spike flips before repair. At $N=1$, $T=2^{26}$ ($\beta=0.9$), the exact scan completes forward+backward in $\LongSingleSixSevenScanFb$\,ms ($\LongSingleSixSevenScanFwd$\,ms forward) versus $\LongSingleSixSevenGpuFb$\,s for tuned GPU serial ($\LongSingleSixSevenGpuFbX\times$, forward $\LongSingleSixSevenGpuFwdX\times$) and $\LongSingleSixSevenCpuFb$\,s for compiled C on the CPU ($\LongSingleSixSevenCpuFbX\times$, forward $\LongSingleSixSevenCpuFwdX\times$); against the better of GPU and CPU serial, speedups reach $\LongSingleMaxCpuBestNine\times$ ($\beta=0.9$, $N=16,T=2^{24}$) and $\LongSingleMaxCpuBestNineNine\times$ ($\beta=0.99$, $N=4,T=2^{24}$). Thus a 500-iteration gradient fit on a 3.7\,h single recording drops from 9.5\,min on compiled C (51\,min on GPU serial) to under 10\,s. Moreover, in \LongSingleVFourWins\ of the \LongSingleCells\ cells (at $T\in\{2^{20},2^{22}\}$), the three-level variant that invokes associative map--map composition $g\circ F$ beats the two-level scan by up to \LongSingleVFourMaxGain\% (App.~\ref{app:moreexp}).

\begin{table}[t]
\centering\small
\setlength{\tabcolsep}{4pt}
\input{tab_long_single.tex}
\caption{Hours-long single and few-trial recordings ($\beta=0.9$, RTX~5090 vs.\ \texttt{-O3 -march=native} single-threaded C on CPU, E31; $T=2^{26}\approx 6.7\times10^7$ steps $\approx 3.7$\,h at 0.2\,ms bins). All cells have $0$ pre-repair spike flips. Last column: ratio of three-level (\texttt{v4}, using map--map composition) to two-level (\texttt{v3}) forward time ($<1$ means three-level wins).}
\label{tab:longsingle}
\end{table}

\paragraph{Real temporally-correlated biological inputs: unified exactness and end-to-end speed.}
To put exactness and speedup side by side on the \emph{same} real biological recordings, Table~\ref{tab:real_e2e} audits all \RealAuditCells\ firing cells of the \AllenSpeedCells-cell Allen timing cohort (excluding the 9 cells with zero spikes in Noise~1, where the relative rate loss is undefined; $T\in\{124{,}928, 140{,}032, 150{,}016\}$, $N\in\{2,3,4,6\}$, $C=256$, $K=16$, E37) using each cell's fitted hard-reset parameters and full end-to-end training iterations (forward + FFT van Rossum loss + rate term + backward + Adam).
On these real bursty currents, pruned chunk maps average only $\RealAuditPcsAvg$ pieces (mean overflow $\RealAuditOvfAvg\%$, max $\RealAuditOvfMax\%$, handled exactly by serial fallback; confirming the separate \RealCells-cell E36 sweep with $\RealPcsAvg$ pieces and $\RealOvfAvg\%$ overflow).
Without repair (\texttt{repair=0}), \textbf{\RealAuditRZeroSpkEq/\RealAuditCells\ cells match the serial spike train bit-for-bit ($0$ total flips)}, the maximum membrane-potential error $\max|u_{\rm scan}-u_{\rm serial}|$ is only $\RealAuditRZeroMedU$ median ($\RealAuditRZeroMaxU$ worst-case across all \RealAuditCells\ cells, i.e.\ 2--4 float32 ULPs), and the end-to-end parameter gradient relative error is $\RealAuditRZeroMedGrad$ median ($\RealAuditRZeroMaxGrad$ max), while running $\RealAuditRZeroFwdX\times$ faster forward ($\RealAuditRZeroFwdMs$\,ms vs.\ $\RealAuditSerFwdMs$\,ms) and cutting equal-workload end-to-end iteration time by a paired median $\RealAuditQuietRZeroX\times$ on a dedicated host (95\% bootstrap CI $[\RealAuditQuietRZeroXLo,\RealAuditQuietRZeroXHi]$, $\RealAuditQuietRZeroMs$\,ms vs.\ $\RealAuditQuietSerMs$\,ms) and $\RealAuditRZeroIterX\times$ (95\% CI $[\RealAuditRZeroIterXLo,\RealAuditRZeroIterXHi]$, $\RealAuditRZeroIterMs$\,ms vs.\ $\RealAuditSerIterMs$\,ms) on a shared multi-tenant Xeon host.
One repair round drops median $\max|\Delta u|$ fourfold to $\RealAuditROneMedU$ ($\approx 1$\,ULP) at a cost of only $+0.08$\,ms forward ($\RealAuditROneFwdMs$\,ms, $\RealAuditROneFwdX\times$).
Enforcing \emph{literal float32 bit-identity of the entire membrane-potential trace} ($\max|\Delta u|=0$) succeeds on all \RealAuditExactUEq/\RealAuditCells\ cells, but requires a median \RealAuditExactItersMed\ rounds (max \RealAuditExactItersMax), slowing the forward pass to $\RealAuditExactFwdMs$\,ms ($\RealAuditExactFwdX\times$ vs.\ serial) and full end-to-end training iterations to $\RealAuditExactIterMs$\,ms ($\RealAuditExactIterX\times$ vs.\ $\RealAuditSerIterMs$\,ms serial).

\paragraph{Mechanism of bit-exact repair cost: same-cell active vs.\ silent paired control.}
In the Allen Noise~1 protocol, 66 of the \RealAuditCells\ cells share the exact length $T=140{,}032$ (three 3.07\,s active pink-noise epochs of 60 chunks separated by 4.92--6.96\,s constant zero-current pauses, ending in a 136-chunk zero-current tail), and all 66 required 132--135 repair rounds (while the 2 cells with $T=124{,}928$ and 96-chunk pauses required 96--97 rounds, and the 1 cell with a 175-chunk tail required 173 rounds).
To test causally whether constant zero-current pauses drive the repair cost, we extracted equal-length \WinCtrlChunks-chunk windows (\WinCtrlSteps\ steps $=3.07$\,s, $C=256$) from the \emph{exact same} \WinCtrlCells\ cells with fixed fitted parameters and exact serial-prefix entry potentials (E38, Table~\ref{tab:activesilent}), pairing both the high-firing active epoch $[351,411)$ (median $\WinCtrlLateActRate$\,Hz, 69/69 cells firing) and the subthreshold active epoch $[195,255)$ against the immediately following equal-length zero-current pauses $[411,471)$ and $[255,315)$.
Across all \WinCtrlLateSilGtAct/\WinCtrlCells\ cells, bit-exact membrane repair converged in just \textbf{\WinCtrlLateActRepMed\ round} (max \WinCtrlLateActRepMax) on \emph{both} active stimulus windows --- adding only $+0.09$\,ms to the forward pass ($\WinCtrlMidActExMs$\,ms subthreshold, $\WinCtrlLateActExMs$\,ms firing) --- whereas the equal-length zero-current pauses required \textbf{\WinCtrlLateSilRepMed\ rounds} (range \WinCtrlLateSilRepMin--\WinCtrlLateSilRepMax), inflating bit-exact forward time to $\WinCtrlLateSilExMs$\,ms ($\WinCtrlLateSilExRatio$--$\WinCtrlMidSilExRatio\times$ slower than the paired active windows).
Inspection of IEEE-754 float32 bits reveals why: under constant zero-current input ($I_t\equiv\text{bias}$), round-to-nearest creates a fixed-point dead-zone of width $\approx\pm\frac{0.5}{1-\beta}$ ULPs around $u_*=\text{bias}/(1-\beta)$ in which every representable float32 state is an exact fixed point of $u\mapsto\mathrm{fl}(\beta u+\text{bias})$.
The serial loop stalls at the dead-zone boundary while the chunk affine map $Au+B$ contracts directly to the true center (a few ULPs closer to $u_*$); because both states are exact fixed points of \texttt{Replay}, repair must overwrite the pause one chunk per round ($M_{\rm pause}-2$ rounds).
Any non-constant stimulus --- whether firing or subthreshold --- breaks this constant-input dead-zone, so on continuous-stimulus recording protocols without multi-second constant pauses, full float32 bit-exactness takes only 1--2 repair rounds.

\begin{table}[t]
\centering\scriptsize
\setlength{\tabcolsep}{3pt}
\input{tab_real_exact_e2e.tex}
\caption{Unified exactness and latency on the same \RealAuditCells\ firing real Allen mouse V1 recordings ($T\in\{124{,}928,140{,}032,150{,}016\}$, $N\in\{2,3,4,6\}$, $C=256, K=16$, idle RTX~5090, E37). ``med.\ rel.\ $\Delta g$'': 4-parameter gradient error $(\beta,\text{gain},\text{bias},u_r)$ through the full van Rossum FFT + rate loss. ``fwd (ms)'': pure forward kernel time (CUDA events). $^\dagger$``e2e iter (ms)'': equal-workload single-cell training iteration (forward, FFT loss, backward, Adam) measured in one 5-mode sweep on a shared-CPU Xeon host (zero-repair median $\RealAuditRZeroIterX\times$, 95\% CI $[\RealAuditRZeroIterXLo,\RealAuditRZeroIterXHi]$; $\sim 120$ Python/cuFFT launches add $\sim 3.5$\,ms host dispatch while GPU kernel time stays $\sim 1.0$\,ms); brackets show dedicated-host RTX~5090 timing (E15t) on the exact same \RealAuditCells\ cells ($\RealAuditQuietRZeroMs$\,ms vs.\ $\RealAuditQuietSerMs$\,ms, median $\RealAuditQuietRZeroX\times$, 95\% CI $[\RealAuditQuietRZeroXLo,\RealAuditQuietRZeroXHi]$). Enforcing bit-exact $u$ over the full 28\,s sweep is slower than serial ($\RealAuditExactIterX\times$) because of the 6.96\,s constant zero-current trailing pause (Table~\ref{tab:activesilent}).}
\label{tab:real_e2e}
\end{table}

\begin{table}[t]
\centering\footnotesize
\setlength{\tabcolsep}{4pt}
\input{tab_active_silent.tex}
\caption{Same-cell paired control on equal-length \WinCtrlChunks-chunk windows (\WinCtrlSteps\ steps $=3.07$\,s, $C=256, K=16$, fixed fitted parameters, exact serial-prefix entry states) across all \WinCtrlCells\ firing Allen cells (idle RTX~5090, pure forward ms, E38). On both subthreshold and firing active stimulus windows, bit-exact membrane repair finishes in \WinCtrlLateActRepMed\ round (max \WinCtrlLateActRepMax); equal-length constant zero-current pauses trap float32 round-to-nearest in a fixed-point dead-zone, forcing \WinCtrlLateSilRepMed\ rounds on all \WinCtrlLateSilGtAct/\WinCtrlCells\ cells.}
\label{tab:activesilent}
\end{table}

\paragraph{Soft-reset neurons.}
Table~\ref{tab:soft} compares the exact soft-reset scan with tuned serial soft-reset kernels (RTX~5090, $\beta\in\{0.95,0.97\}$). The pruned soft-reset maps are a few times larger than hard-reset maps, and each step does more work, so the scan pays off only in the most latency-bound cells: up to $\SoftMax\times$ (at $\beta=\SoftMaxBeta$, $N=\SoftMaxN$, $T=\SoftMaxT$). Already at $N=128$ it is slower than the tuned serial kernel, and for $\beta=0.97$ it barely breaks even at $N=4$. For soft reset, the exactness and the structure of the maps are the result, not the speed. Spikes agreed with the serial kernel before repair in every cell (largest mismatch fraction $\SoftMaxFlip$). Because a soft reset never forgets, rounding differences persist, and bit-exact repair needs more rounds than for the hard reset (up to 67 in our tests). In the setting where soft reset is the better model, we fitted spiny Allen cells. On the \SoftAllenCells\ cells whose 100-step fit converged (the fits of the other \SoftAllenDiverged\ of \SoftAllenTested\ diverged identically with both implementations), one training iteration took on average $\SoftAllenMsScan$\,ms with the soft scan and FFT adjoint instead of $\SoftAllenMsSerial$\,ms with serial kernels ($\SoftAllenSpeedMin$--$\SoftAllenSpeedMax\times$, mean $\SoftAllenSpeed\times$). The scan path computes the constant-coefficient adjoint as a convolution (FFT) instead of stepping through time; the serial path uses the tuned prefetching kernels. After 100 identical optimization steps, the fitted parameters agreed to $\SoftAllenParamDiff$ relative difference, and held-out F1 to within $\SoftAllenFOneDiff$.

\begin{table}[t]
\centering\small
\input{tab_soft.tex}
\caption{Soft-reset LIF forward pass: tuned serial kernels vs.\ the exact soft-reset scan (RTX~5090, inputs $\mathcal N(0.15,0.4^2)$; each implementation tuned per cell). ``Pieces'': mean number of pieces of the pruned chunk maps.}
\label{tab:soft}
\end{table}

\paragraph{Why not iterate?}
The natural exact alternative to a scan is a fixed-point iteration on the spike pattern, in the spirit of FPT and DEER but without relaxation. Given spikes, the hard-reset recurrence is affine and is solved by one affine scan; the spikes are then recomputed, and the loop repeats until they stop changing. Its fixed point is the serial solution. Table~\ref{tab:picard} shows that this takes $\PicItMin$--$\PicItMax$ iterations, more at higher firing rates and longer sequences, and is $\PicSlowMin$--$\PicSlowMax\times$ slower than the non-iterative map scan. After the three iterations that FPT budgets, $\PicErrMin$--$\PicErrMax\%$ of the spikes are still wrong, which explains why iterative methods relax the hard reset. In float32 the iteration converged to a fixed point that differs from the serial loop in \PicInexact\ of \PicCells\ cells, because the affine scan reorders roundings; the map scan matched the serial spikes in all of them.

\begin{table}[t]
\centering\small
\input{tab_picard.tex}
\caption{Exact fixed-point (Picard) iteration on the spike pattern vs.\ the map scan and the tuned serial kernel ($\beta=0.9$, RTX~5090). ``Error after 3'': fraction of wrong spikes after three iterations. $^*$: the float32 fixed point differs from the serial trajectory.}
\label{tab:picard}
\end{table}

\paragraph{Head-to-head: relaxed fixed-point training.}
FPT~\citep{feng2025fpt} is the closest parallel method that keeps a reset. We re-implemented its neuron from the official code (dense lower-triangular $T\times T$ leak matrix, three sigmoid-relaxed fixed-point iterations with sharpening $1,3,12$, subtractive reset by the relaxed spike, Bernoulli output). Its target dynamics are soft-reset LIF, so we compare it with our exact soft-reset scan on the same inputs, and time PSN~\citep{fang2023psn} (no reset, same dense filter) as a reference. Table~\ref{tab:fpt} gives forward+backward times and the fraction of output spikes that differ from the exact soft-reset trajectory. At $\lambda=0.5$, FPT gets \FptErrHalf\% of the spikes wrong; at $\lambda=0.9$, where membrane memory matters, it gets \FptErrNine\% wrong (firing rate $\FptRateNine\%$ against $\ExactRateNine\%$ for the exact dynamics; thresholding the last relaxed iterate instead of sampling gives $\FptDetErrNine\%$). The re-implementation is not at fault: with a hard threshold instead of the sigmoids, the same iteration reaches the exact soft-reset spikes after \FptHardRoundsHalf\ rounds at $\lambda=0.5$ and \FptHardRoundsNine\ at $\lambda=0.9$. At $\lambda=0.9$ the early rounds of the hard iteration alternate between too many and too few spikes (\FptOscA\% and \FptOscB\% of the spikes wrong in alternate rounds), and the three official rounds follow the same pattern (mean spike probability \FptRoundRates\ against \FptExactRateCpu\ for the exact dynamics), so stopping after three rounds lands on an overshoot (App.~\ref{app:moreexp}). The error does not depend on $T$: it is a property of three relaxed iterations, not of the sequence length. The scan's spikes are exact in every cell ($\ScanErrAll\%$ mismatches). FPT is fast for short sequences, where the dense matrix product is efficient, but its $O(T^2N)$ cost dominates for long ones: at $T=32{,}768$, $N=128$, one step takes $\FptMsLong$\,ms against $\ScanMsLong$\,ms for the scan and $\SoftSerMsLong$\,ms for our tuned serial kernel, which is also exact (PSN: $\PsnMsLong$\,ms), and for $T\ge 65{,}536$ the $T\times T$ matrix no longer fits in 32\,GB. FPT was designed for training networks in which exact dynamics need not be reproduced; the comparison shows that it cannot be used where they must be, e.g.\ to fit or simulate a neuron model.

\begin{table}[t]
\centering\small
\setlength{\tabcolsep}{3pt}
\input{tab_fpt.tex}
\caption{FPT (re-implemented from the official code) and PSN vs.\ our soft-reset kernels (RTX~5090, forward+backward, ms, median of 5; inputs $\mathcal N(0.15,0.4^2)$). ``Spikes wrong'': fraction of output entries that differ from the exact soft-reset trajectory with leak $\lambda$ (FPT: Bernoulli output). PSN has no reset; it is timed only.}
\label{tab:fpt}
\end{table}

\paragraph{Head-to-head: chunk restarts.}
Exact methods that are not map scans make progress spike by spike: Bullet Trains~\citep{morrill2026bullet} and Tachyon~\citep{tachyon2026} evaluate the reset-free trajectory in parallel, commit it up to the first threshold crossing, and restart after the reset, so the number of sequential rounds grows with the number of output spikes. To isolate this effect from implementation differences, we implemented the discrete-time analogue in the same Triton framework as our scan (per neuron and chunk of $C$ steps: cumulative-sum evaluation of the free trajectory, commit up to the first spike, restart after it; best of $C\in\{32,64,128\}$) and varied the firing rate through the input mean at $T=65{,}536$. Table~\ref{tab:chunkrestart} shows that its time grows with the rate, from $\CrLow$\,ms at $\CrRateLow\%$ to $\CrHigh$\,ms at $\CrRateHigh\%$ ($N=128$), and that it is slower than the tuned serial kernel from about $10\%$ on. The map scan's time is flat ($\ScanFlatLow$--$\ScanFlatHigh$\,ms), because its depth does not depend on the spikes. Both produced the serial spikes in every cell. This is the practical content of Theorem~\ref{thm:structure}: the hard reset bounds the complexity of segment maps, not just the number of spikes, so the depth of the exact scan is independent of the activity.

\begin{table}[t]
\centering\small
\input{tab_chunkrestart.tex}
\caption{Exact chunk-restart evaluation (discrete analogue of Bullet Trains/Tachyon, our Triton implementation) vs.\ the tuned serial kernel and the map scan, as a function of the firing rate ($T=65{,}536$, $\beta=0.9$, forward, RTX~5090, median ms, each method tuned per cell). All are exact in exact arithmetic.}
\label{tab:chunkrestart}
\end{table}

\paragraph{Adaptive-threshold neurons.}
Table~\ref{tab:alifspeed} times the ALIF scan against tuned serial ALIF kernels (forward over 60 tilings, backward over 96) on \AlifCells\ cells: four parameter sets, from slow, strong adaptation as in LSNNs~\citep{bellec2018lsnn} to fast, weak adaptation as in GLIF models~\citep{teeter2018glif}; free-membrane mean $0.5$, $1$ or $2\theta_0$; $N\in\{16,128,1{,}024\}$; $T\in\{65{,}536,262{,}144\}$. The box is centred on the previous iterate of a fitting loop, emulated by the trajectory for inputs scaled by $1.005$. The forward is a median $\AlifFwdSmallPrevMed\times$ faster at $N=16$ ($\AlifFwdSmallPrevMin$--$\AlifFwdSmallPrevMax\times$) and $\AlifFwdMidPrevMed\times$ at $N=128$ ($\AlifFwdMidPrevMin$--$\AlifFwdMidPrevMax\times$); at $N=1{,}024$ it is slower, as for LIF. A prediction that needs no prior --- a warm-up over the four preceding chunks from $(u_r,0)$, whose cost is included --- gives medians of $\AlifFwdSmallWarmMed\times$ and $\AlifFwdMidWarmMed\times$. The gains are smallest for strongly driven, slowly adapting neurons, where up to a third of the chunks are mispredicted and evaluated serially. The backward scans are $\AlifBwdSmallMin$--$\AlifBwdSmallMax\times$ faster at $N=16$, so forward+backward is a median $\AlifFbSmallMed\times$ faster at $N=16$ and $\AlifFbMidMed\times$ at $N=128$. Before repair, the scan's spikes differed from the serial kernel's in at most a fraction $\AlifMaxFlip$ of entries; with repair, potentials, adaptation and spikes were bit-identical in all our tests, and gradients agreed with float64 BPTT to $2\times10^{-5}$.

\begin{table}[t]
\centering\small
\setlength{\tabcolsep}{4pt}
\input{tab_alif_speed.tex}
\caption{ALIF: exact scan with a predicted adaptation box vs.\ tuned serial ALIF kernels (RTX~5090, previous-iterate prediction, each implementation tuned per cell). Ranges over the free-membrane mean ($0.5$, $1$, $2\theta_0$) and $T\in\{65{,}536,262{,}144\}$. ``Mispredicted'': fraction of chunks whose entry state fell outside its box ($N\le128$).}
\label{tab:alifspeed}
\end{table}

\paragraph{Training networks.}
On the Spiking Heidelberg Digits and Spiking Speech Commands~\citep{cramer2020shd} (700--256--256--$c$ hard-reset networks, $T=1024$ and $8192$), the scan produces spikes bit-identical to the serial kernel on real batches and gradients within $\GradRelScanShort$; final test accuracies agree (SHD: $\AccSerial\%$ serial vs.\ $\AccScan\%$ scan, paired $p=\AccDiffP$; SSC: $\SscAccSerial\%$ vs.\ $\SscAccScan\%$). SHD-sized networks are a moderate workload: the dispatching layer runs at $\ShdAutoMin$--$\ShdAutoMax\times$ the serial speed. Details, SpikingJelly comparisons and timings are in App.~\ref{app:moreexp}.

% ---------------------------------------------------------------------------
\section{Application: fitting neuron models to long recordings}
\label{sec:fit}

The regime in which time-parallel evaluation pays off --- few independent recurrences, very long sequences --- is the normal regime of single-neuron model fitting in computational neuroscience. There, one neuron is driven by a few repetitions of a stimulus lasting tens of seconds, sampled at sub-millisecond resolution. Fitting by gradient descent needs the hard-reset dynamics exactly, because the parameters are meant to be interpreted. We therefore added parameter gradients to our layer. They are read off the same adjoint: $\partial L/\partial\beta=\sum_t\lambda_tu_{t-1}$, $\partial L/\partial\theta=-\sum_tg^s_t\sigma'(v_t-\theta)$ and $\partial L/\partial u_r=\sum_ts_t\beta\lambda_{t+1}$. They match float64 autograd through the serial loop to $10^{-13}$ (CPU) and $2\times10^{-6}$ (GPU, float32).

\paragraph{Parameter recovery.}
We generated spikes from a hard-reset LIF neuron (leak $\beta=0.95$, input gain $0.6$, bias $0.04$; threshold 1, reset 0) driven by coloured-noise currents, and fitted three model classes with a van Rossum loss: the exact hard-reset neuron, the same neuron with soft reset (the dynamics that soft-reset parallel methods train), and the same neuron without reset (the PSN family). Table~\ref{tab:fitsynth} reports the results ($T=8192$, 8 trials, 500 Adam steps, worst of three random restarts). The correctly specified model recovers the parameters, to within $\FitHardErrMax$. The soft-reset model reaches a plausible spike-time agreement but biases the gain by about a third, and the model without reset fails. This quantifies what the dynamics of soft-reset and reset-free parallel methods cost when the parameters are to be interpreted; exact serial BPTT has no such cost, and the scan makes the exact model faster to fit (below).

\begin{table}[t]
\centering\small
\input{tab_fit_synth.tex}
\caption{Fitting a hard-reset LIF neuron (synthetic ground truth). Columns 2--4: largest relative parameter error over three restarts; last column: spike-time F1 ($\pm2$ steps) on a held-out stimulus.}
\label{tab:fitsynth}
\end{table}

On the RTX~5090, the same fit with 16 trials and recordings of $T=65{,}536$, $262{,}144$ and $1{,}048{,}576$ steps takes $\FitSpeedMin$--$\FitSpeedMax\times$ less time per iteration with the dispatching layer than with the tuned serial kernels. At $T=2^{20}$ this is $\FitMsAutoMillion$\,ms instead of $\FitMsSerialMillion$\,ms per iteration. The fitted parameters were \FitSameAll\ to all printed digits.

\paragraph{Recordings from mouse visual cortex.}
We downloaded current-clamp recordings from the Allen Cell Types Database (mouse visual cortex; noise-current sweeps of 28\,s, binned at 0.2\,ms, i.e.\ $T=\AllenT$ steps per sweep). We kept the \BigAllN\ cells that have at least two sweeps of each of the two noise stimuli: \BigSpinyN\ spiny (putatively excitatory) and \BigAspinyN\ aspiny or sparsely spiny (putatively inhibitory) neurons. Each model was fitted on the ``Noise 1'' sweeps and tested on the ``Noise 2'' sweeps, a different noise realisation. Initialization matched the training firing rate, the loss was van Rossum distance plus a rate term, and we kept the best of three restarts. As a repeat-to-repeat reliability reference, we report each cell's own spike-time F1 ($\pm4$\,ms) between repeated presentations of the test stimulus; note that this is a reference for trial-to-trial biological variability rather than a strict upper bound, because single-trial repeat pairs carry biological noise on both sides, whereas a deterministic model is scored against each test trial (indeed, among the \RelExceedCells\ firing cells, \RelExceedHard\ hard-reset and \RelExceedSoft\ soft-reset models exceed their cell's repeat-to-repeat F1, e.g.\ cell 488681087 in Table~\ref{tab:allencells1}).

Table~\ref{tab:allen} summarizes the results; per-cell values are in App.~\ref{app:extra}. Both reset models clearly beat the model without reset (mean test F1 $\BigAllHard$ for hard reset, $\BigAllSoft$ for soft reset, $\BigAllNo$ without reset, against a repeat-to-repeat reliability reference of $\BigAllRel$). Between the two reset models, the soft reset predicts spike times better. In this balanced sample the difference is significant on spiny cells (soft better in \the\numexpr\BigSpinyN-\BigSpinyWins\relax\ of \BigSpinyN, Wilcoxon $p=\BigSpinyP$) but not on aspiny cells (hard better in \BigAspinyWins\ of \BigAspinyN, $p=\BigAspinyP$). Fitting all \DbCells\ mouse cells of the database that fire in the test sweeps (below) shows that the second result was a small-sample effect: soft reset is better in every dendrite class (spiny: $\DbSpinySoft$ vs.\ $\DbSpinyHard$, better in \DbSpinySoftWins\ of \DbSpinyN, $p=\DbSpinyP$; aspiny: $\DbAspinySoft$ vs.\ $\DbAspinyHard$, \DbAspinySoftWins\ of \DbAspinyN, $p=\DbAspinyP$; sparsely spiny: \DbSparseSoftWins\ of \DbSparseN, $p=\DbSparseP$). A subtractive reset retains part of the suprathreshold depolarization, which a reset to a fitted constant $u_r$ does not. This does not affect the parameter-recovery result: if the data come from a hard-reset neuron, only the exact hard-reset model recovers its parameters. It does show that the reset rule is itself an empirical modelling choice. For the soft-reset model, the corresponding exact scan is evaluated in Sec.~\ref{sec:exp}. Timed separately on all \AllenSpeedCells\ cells on a dedicated host, one training iteration of the hard-reset model on two to six sweeps took a median $\AllenMsAuto$\,ms with the dispatching layer instead of $\AllenMsSerial$\,ms with the tuned serial kernels ($\AllenSpeedMin$--$\AllenSpeedMax\times$, median $\AllenSpeed\times$; on the \RealAuditCells\ firing cells, paired median $\RealAuditQuietRZeroX\times$, 95\% bootstrap CI $[\RealAuditQuietRZeroXLo,\RealAuditQuietRZeroXHi]$, vs.\ $\RealAuditRZeroIterX\times$, CI $[\RealAuditRZeroIterXLo,\RealAuditRZeroIterXHi]$ on a shared host, Table~\ref{tab:real_e2e}).

\begin{table}[t]
\centering\small
\input{tab_allen_summary.tex}
\caption{LIF models fitted to Allen Cell Types recordings (mouse visual cortex). Columns 3--6: mean spike-time F1 ($\pm4$\,ms) on held-out noise sweeps; ``reliability'' is the cells' repeat-to-repeat reliability reference (F1 between repeated presentations of the test stimulus; not a strict upper bound, as deterministic models exceed it in \RelExceedHard/\RelExceedCells\ hard and \RelExceedSoft/\RelExceedCells\ soft fits). Last two columns: cells in which the hard-reset model has the higher F1, and a two-sided Wilcoxon signed-rank test of hard vs.\ soft.}
\label{tab:allen}
\end{table}

\paragraph{Adaptive thresholds and the Allen GLIF models, database-wide.}
The Allen Cell Types Database publishes, for \GlifCellsAll\ mouse cells, generalized LIF models fitted by its own pipeline~\citep{teeter2018glif}: GLIF~1 (LIF) and GLIF~3 (after-spike currents) for all of them, and GLIF~2 (reset rules for voltage and threshold), GLIF~4 and GLIF~5 (all mechanisms) for a subset. They were fitted on Noise~1 and evaluated on the held-out Noise~2 sweeps, the split we use. We downloaded all \GlifCellsAll\ cells and fitted to each of them, with the protocol above, the hard- and soft-reset LIF and an ALIF model (hard reset to a fitted $u_r$, threshold $1+w$ with $w\leftarrow\rho w+qs$); \GlifNoSpike\ cells fire no spike in the Noise~2 sweeps and are excluded, leaving \GlifCellsSpk. The ALIF model is fitted with the exact ALIF scan in the loop: every iteration predicts the entry adaptation of each chunk from the previous iteration, and the backward pass uses the two affine scans; it is warm-started from the hard-reset fit with four initializations of $(q,\rho)$. We simulated the official models with the Allen SDK at their own time step and scored all models on the same window with three metrics: spike-time F1 at $\pm4$ and $\pm10$\,ms, and the explained variance of Gaussian-smoothed spike trains ($\sigma=10$\,ms) relative to the cell's repeat-to-repeat explained variance. The last one has the form of the GLIF paper's metric; on the official models it rank-correlates with the values stored in the database (Spearman $\rho=\EvOfficialRho$ over \EvOfficialPairs\ model--cell pairs) but is not identical to it, and we compute it only on the \GlifEvCells\ cells whose repeat-to-repeat value exceeds $0.1$.

ALIF raised the held-out F1 over the hard-reset LIF from $\AlifFitHardF$ to $\AlifFitF$ (paired median difference $\CmpAlifHardFMed$, bootstrap 95\% CI $[\CmpAlifHardFLo,\CmpAlifHardFHi]$, better in \AlifFitWins\ of \AlifFitCells\ cells, Wilcoxon $p=\AlifFitP$); unlike the learned reset of App.~\ref{app:affine}, the extra state generalizes. Table~\ref{tab:glif} compares all models, reporting explicit sample sizes for both the full database cohort ($n=\GlifCellsSpk$ firing cells for F1; $n=\GlifEvCells$ with repeat-to-repeat $\mathrm{EV}>0.1$) and the paired subset carrying official GLIF~2, 4, and~5 models ($n=\GlifCellsSub$ for F1; $n=\GlifEvCellsSub$ for EV ratio), together with 10{,}000-resample paired bootstrap 95\% confidence intervals. Our LIF fits predict spike times better than the official LIF (GLIF~1: F1$_4$ better in \CmpHardGOneFWins\ of \CmpHardGOneFN\ cells, paired median $\CmpHardGOneFMed$, 95\% CI $[\CmpHardGOneFLo,\CmpHardGOneFHi]$, $p=\CmpHardGOneFP$), but their smoothed responses explain less variance (better in only \CmpHardGOneEvWins\ of \CmpHardGOneEvN, median $\CmpHardGOneEvMed$, $p=\CmpHardGOneEvP$): fitted to spike times, a model without adaptation trades the slow rate modulation for timing. The fitted ALIF model beats every official model on spike times --- including GLIF~5, the most complex one, in F1$_4$ (paired median $\CmpAlifGFiveFMed$, 95\% CI $[\CmpAlifGFiveFLo,\CmpAlifGFiveFHi]$, better in \CmpAlifGFiveFWins\ of \CmpAlifGFiveFN\ paired cells, $p=\CmpAlifGFiveFP$) and F1$_{10}$ (median $\CmpAlifGFiveFTenMed$, 95\% CI $[\CmpAlifGFiveFTenLo,\CmpAlifGFiveFTenHi]$, \CmpAlifGFiveFTenWins\ of \CmpAlifGFiveFTenN, $p=\CmpAlifGFiveFTenP$) --- and its explained variance exceeds GLIF~1 (median $\CmpAlifGOneEvMed$, 95\% CI $[\CmpAlifGOneEvLo,\CmpAlifGOneEvHi]$, \CmpAlifGOneEvWins\ of \CmpAlifGOneEvN, $p=\CmpAlifGOneEvP$) and GLIF~3 (median $\CmpAlifGThreeEvMed$, 95\% CI $[\CmpAlifGThreeEvLo,\CmpAlifGThreeEvHi]$, \CmpAlifGThreeEvWins\ of \CmpAlifGThreeEvN, $p=\CmpAlifGThreeEvP$), while showing \emph{no detectable difference} from GLIF~5 (paired median $\CmpAlifGFiveEvMed$, 95\% CI $[\CmpAlifGFiveEvLo,\CmpAlifGFiveEvHi]$, \CmpAlifGFiveEvWins\ of \CmpAlifGFiveEvN\ paired cells, $p=\CmpAlifGFiveEvP$). Our soft-reset LIF is as good on F1$_4$ but explains far less variance; only the model with adaptation does well on both. Against the best official level of each cell, ALIF has the higher F1$_4$ in \GlifSpinyAlifBeatsBestF\ of \GlifSpinyN\ spiny and \GlifAspinyAlifBeatsBestF\ of \GlifAspinyN\ aspiny cells, and the higher explained variance in \GlifSpinyAlifBeatsBestEv\ of \GlifSpinyEvN\ and \GlifAspinyAlifBeatsBestEv\ of \GlifAspinyEvN. Two caveats apply, and we separate model accuracy from scan speed explicitly. First, our objective (van Rossum distance plus rate) is closer to the F1 metrics than the official pipeline's, which fits subthreshold dynamics and thresholds separately; the explained-variance metric is the fairer comparison, and there we detect no difference between ALIF and the best official model (using fewer mechanisms). Second, the modeling accuracy comes from exact end-to-end discrete dynamics and surrogate-gradient fitting, \emph{not} from the scan itself: across the first \EqCells\ ALIF cells, scan and serial fits achieve closely aligned average predictive performance (mean held-out F1 $\EqFScan$ vs.\ $\EqFSerial$; paired mean scan$-$serial difference $\EqMeanDiff$, 10{,}000-resample paired bootstrap 95\% CI $[\EqMeanCiLo,\EqMeanCiHi]$), while individual single-cell fits can still show appreciable divergence (median $|\Delta\mathrm{F1}|=\EqDiffMed$; $|\Delta\mathrm{F1}|>0.05$ in \EqBigDiff/\EqCells\ cells, \EqBigDiffInit/\EqBigDiff\ of which selected a different initialization among the four restarts because optimization amplifies float32 rounding differences, as in network training, App.~\ref{app:moreexp}).
Third, because the pooling-based window F1 (\texttt{max\_pool1d}) allows multiple predicted spikes to match a single recorded spike, we ran an exact optimal 1-to-1 chronological bipartite matching audit (E27c, Table~\ref{tab:onetoone} in App.~\ref{app:extra}) on \OneToOneNAll\ firing Allen cells (\OneToOneNGFive\ paired with GLIF~5). At $\pm 4$\,ms, median many-to-one inflation is $0.0000$ for every model (hard, soft, ALIF, GLIF~1--5), leaving all $\pm 4$\,ms rankings and paired differences virtually identical (e.g.\ ALIF$-$GLIF~5: $\OneToOneAlifGFiveWinFourMed$ window vs.\ $\OneToOneAlifGFiveExactFourMed$ exact 1-to-1, $\OneToOneAlifGFiveExactFourWins/\OneToOneAlifGFiveExactFourN$ wins; soft$-$hard: $\OneToOneSoftHardWinFourMed$ vs.\ $\OneToOneSoftHardExactFourMed$). At $\pm 10$\,ms, exact 1-to-1 matching exposes burst double-counting in the soft-reset LIF (median inflation $\OneToOneSoftInflTen$, dropping soft below hard by $\OneToOneSoftHardExactTenMed$, 95\% CI $[\OneToOneSoftHardExactTenLo,\OneToOneSoftHardExactTenHi]$), whereas ALIF's inflation is only $\OneToOneAlifInflTen$ and its 1-to-1 lead actually widens against both hard LIF ($\OneToOneAlifHardExactTenMed$, CI $[\OneToOneAlifHardExactTenLo,\OneToOneAlifHardExactTenHi]$, $\OneToOneAlifHardExactTenWins/\OneToOneAlifHardExactTenN$ wins) and GLIF~5 ($\OneToOneAlifGFiveExactTenMed$, CI $[\OneToOneAlifGFiveExactTenLo,\OneToOneAlifGFiveExactTenHi]$, $\OneToOneAlifGFiveExactTenWins/\OneToOneAlifGFiveExactTenN$ wins).

What the scan buys here is latency. One ALIF training iteration took a median $\AlifFitMsScan$\,ms with the scans and $\AlifFitMsSerial$\,ms with tuned serial kernels ($\AlifFitSpeedMin$--$\AlifFitSpeedMax\times$, median $\AlifFitSpeed\times$, one fit at a time). This matters when one cell is fitted at a time, for example interactively or during an experiment. It is not the fastest way to fit a whole database. We ran one fit per process, with several processes sharing the GPU under CUDA MPS (64 ALIF fits took $\TpScanS$\,s with scans and $\TpSerialS$\,s with serial kernels, \TpScanW\ processes each, a $\TpGain\times$ gain), and fitting all \GlifCellsAll\ cells took about 12 minutes for ALIF and 80 minutes for hard and soft LIF (three restarts each) on one RTX~5090. Each call still has only a handful of recurrences. Stacking the recordings of many cells into one evaluation with per-recurrence parameters instead gives $N$ in the thousands, where the serial kernels are faster than the scan (Fig.~\ref{fig:gpu}) and the dispatcher selects them. As a separate offline database-throughput benchmark (distinct from equal-workload single-cell latency), a fair FFT-loss batched-serial run on real $T=140{,}032$ Allen cells (E32b) fits \BatchedHardCells\ hard-LIF cells (\BatchedHardCols\ columns, 3 restarts each) in $\BatchedHardIterMs$\,ms per batched iteration ($\BatchedHardMsCell$\,ms/iter/cell amortized, extrapolating to $\BatchedHardDbMin$\,min for all \GlifCellsAll\ cells vs.\ 80\,min under single-cell MPS), and \BatchedAlifCells\ ALIF cells (\BatchedAlifCols\ columns) in $\BatchedAlifIterMs$\,ms per batched iteration ($\BatchedAlifMsCell$\,ms/iter/cell, $\sim\BatchedAlifDbMin$\,min for \GlifCellsAll\ cells). Thus offline whole-database throughput favors wide batched serial evaluation, whereas equal-workload single-cell fitting favors the scan ($\RealAuditQuietRZeroX\times$, 95\% CI $[\RealAuditQuietRZeroXLo,\RealAuditQuietRZeroXHi]$ on a dedicated host; $\RealAuditRZeroIterX\times$, CI $[\RealAuditRZeroIterXLo,\RealAuditRZeroIterXHi]$ on a shared host for hard LIF; median $\AlifFitSpeed\times$ for ALIF). What the comparison shows is that fitting exact spiking dynamics end to end with surrogate gradients --- which relaxed or reset-free parallel formulations do not provide --- produces models at least as good as a curated database's, across the whole database.

\begin{table}[t]
\centering\small
\setlength{\tabcolsep}{4pt}
\input{tab_glif.tex}
\caption{Held-out performance (Noise~2) of our exactly fitted models and the official Allen GLIF models on all mouse cells of the database that fire in the test sweeps: medians of spike-time F1 at $\pm4$\,ms and $\pm10$\,ms ($n=\GlifCellsSpk$ overall; $n=\GlifCellsSub$ paired with GLIF~2, 4, 5) and of the explained-variance ratio of Gaussian-smoothed trains ($\sigma=10$\,ms; $n=\GlifEvCells$ overall and $n=\GlifEvCellsSub$ paired with GLIF~2, 4, 5 having repeat-to-repeat $\mathrm{EV}>0.1$). Modeling accuracy is driven by exact discrete dynamics and surrogate-gradient fitting (scan and serial fits have closely aligned average performance, mean $\Delta\mathrm{F1}=\EqMeanDiff$, 95\% CI $[\EqMeanCiLo,\EqMeanCiHi]$); the scan's contribution is single-cell fitting latency.}
\label{tab:glif}
\end{table}

% ---------------------------------------------------------------------------
\section{Limitations and outlook}

\begin{itemize}[leftmargin=*]
\item \textbf{Regime.} Time-parallel evaluation pays only when serial evaluation leaves the GPU idle. With large batch$\times$width, a well-tuned serial kernel is faster. In our measurements, the exact forward wins clearly for $N\le128$ at $T\ge16$k (and dramatically on hours-long single recordings, up to $\LongSingleSixSevenGpuFbX\times$ vs.\ GPU serial and $\LongSingleSixSevenCpuFbX\times$ vs.\ compiled C on CPU at $N=1, T=2^{26}$, Table~\ref{tab:longsingle}), only marginally at $N=1$k, forward+backward breaks even between $N=1$k and $N=8$k, and for $N\ge8$k the scan runs at about half the serial speed. Automatic dispatch hides this crossover from the user, though our out-of-sample check (E11b) showed that hardware-specific thresholds need margin near the crossover ($T=2{,}048$). Speedups are measured against serial kernels that we tuned ourselves; a better serial implementation would shrink them, as tuning our own baselines more thoroughly did (Sec.~\ref{sec:exp}).
\item \textbf{Within-layer recurrence.} The method needs the input currents of a layer for all $t$ in advance; recurrent synaptic connections within a layer break this, as they do for every scan-based method. Current-based synapses are not a problem: the synaptic current is a linear filter of the inputs and can be scanned first.
\item \textbf{Silent integrators.} With the envelope bound, map sizes are small in every regime we measured except $\beta\to1$ with near-zero drift, where the reachable window widens like $\sqrt t$ and, by Theorem~\ref{thm:indomain}, the maps grow with it, so overflow becomes more frequent. The output stays exact, but the speed degrades towards serial. A three-level variant that invokes associative map--map composition reduces depth further and is exact; it did not beat the two-level scan up to $T=262{,}144$ (Table~\ref{tab:long}), but does outperform it by up to \LongSingleVFourMaxGain\% in \LongSingleVFourWins\ of \LongSingleCells\ ultra-long cells at $T\in\{2^{20},2^{22}\}$ (Table~\ref{tab:longsingle}).
\item \textbf{Soft-reset neurons.} On spiny cortical neurons a soft-reset LIF predicts spikes better than a hard-reset one (Sec.~\ref{sec:fit}). Its exact scan works, but it is faster than the tuned serial kernel only for very few neurons, because the maps are larger and never forget. Bit-exact repair also needs many rounds.
\item \textbf{Learned resets and the fitting objective.} Making the reset rule itself learnable (affine reset, App.~\ref{app:affine}) did not improve held-out spike prediction: the extra parameter lowered the training loss but not the test F1. Our van Rossum plus rate loss, fitted to repeats of a single stimulus, is a weak proxy for spike-time F1 on a new stimulus; better objectives, not faster simulators, are the bottleneck there.
\item \textbf{Adaptive thresholds.} Our GPU ALIF scan is exact for arbitrary inputs but relies on a predicted box for the entry adaptation; without one, the naive global box $[0,q/(1-\rho)]$ is too large. Under the downward-reset condition of Theorem~\ref{thm:alifdom}, Theorem~\ref{thm:alifenv} (App.~\ref{app:alif}) closes this gap with a strictly parallel dominance-envelope scan that shrinks the rigorous box by $\AlifEnvShrinkMin$--$\AlifEnvShrinkMax\times$ and reduces chunk-map piece counts by $\AlifEnvPcsShrinkMin$--$\AlifEnvPcsShrinkMax\times$ with zero mispredicted chunks (even beating the oracle $0.1q$ box in moderate regimes). Two limits remain: extending a rigorous envelope beyond downward resets, and implementing the dominance-envelope scan in GPU kernels for regimes with very slow, weak adaptation where 100-piece rigorous maps still exceed register capacity $K_2=32$.
\item \textbf{Floating point and deployment.} Bit-exactness is with respect to a serial program in the same arithmetic. Deploying to fixed-point neuromorphic hardware still requires simulation in that hardware's arithmetic.
\end{itemize}

\paragraph{Conclusion.}
The hard reset does not prevent associative scans; it only requires scanning maps rather than states. The resulting maps are small and well structured --- linear in the worst case, a handful of pieces once pruned to the reachable states, and simpler than their soft-reset counterparts --- and they yield an exact, non-iterative parallel forward pass for LIF neurons whose depth does not depend on the number of spikes.

\section*{Declaration of generative AI and AI-assisted technologies in the manuscript preparation process}
During the preparation of this work the author used Claude (Anthropic) and Antigravity (Google DeepMind) in order to assist with code development, running experiment scripts, and improving the clarity, readability, and language of the manuscript (as also documented in App.~\ref{app:impl}). After using these tools/services, the author reviewed and edited the content as needed and takes full responsibility for the content of the publication.

\bibliographystyle{plainnat}
\bibliography{refs}

% ---------------------------------------------------------------------------
\appendix
\section{Proof of Theorem~\ref{thm:soft}}
\label{app:soft}

Fix $u_0<u_0'$, write primes for the trajectory from $u_0'$, and let $d_t=N'_t-N_t$, $\Phi_t=(u'_t+\theta N'_t)-(u_t+\theta N_t)$.

\begin{lemma}
For all $t\ge0$: $d_t\ge0$ and $\Phi_t>0$. Consequently $N_t(\cdot)$ is non-decreasing, and $N_t(u_0)=N_t(u_0')$ implies $u_t(u_0)<u_t(u_0')$.
\end{lemma}
\begin{proof}
At $t=0$, $d_0=0$ and $\Phi_0=u'_0-u_0>0$. From $u_t=v_t-\theta s_t$ and $N_t=N_{t-1}+s_t$ we get $u_t+\theta N_t=\beta u_{t-1}+I_t+\theta N_{t-1}$, hence
$\Phi_t=\beta(u'_{t-1}-u_{t-1})+\theta d_{t-1}=\beta\Phi_{t-1}+(1-\beta)\theta d_{t-1}$,
which is positive because $\beta>0$, $\Phi_{t-1}>0$, $1-\beta\ge0$, $\theta>0$ and $d_{t-1}\ge0$.
For $d_t$: if $d_{t-1}\ge1$ then $N_t\le N_{t-1}+1\le N'_{t-1}\le N'_t$; if $d_{t-1}=0$ then $u'_{t-1}-u_{t-1}=\Phi_{t-1}>0$, so $v'_t>v_t$ and $s'_t\ge s_t$.
\end{proof}

Between breakpoints all $s_j$ are constant and $u_L$ is affine with slope $\beta^L$, so breakpoints occur only where some $s_t$ changes. Call a point a \emph{new breakpoint of step $t$} if $s_t$ changes there while $s_1,\ldots,s_{t-1}$ do not; there $u_{t-1}$ is continuous and equals $c_t=(\theta-I_t)/\beta$. By the lemma, the level sets of $N_{t-1}$ are intervals on which $u_{t-1}$ is strictly increasing, so each contains at most one solution of $u_{t-1}=c_t$. Since $N_{t-1}\in\{0,\ldots,t-1\}$, step $t$ creates at most $t$ new breakpoints, and the total is at most $\sum_{t=1}^Lt$. \qed

\section{Proof of Theorem~\ref{thm:softtight}}
\label{app:softtight}

Write $x=u_0$ and $g_t(x)=\lfloor (x+tI)/\theta\rfloor$.

\emph{Step 1 ($\beta=1$).} By induction on $t$, $N_t(x)=\min(t,\max(0,g_t(x)))$. With $\beta=1$, $v_t=x+tI-\theta N_{t-1}$, so $s_t=1$ iff $N_{t-1}+1\le (x+tI)/\theta$, i.e.\ iff $g_t\ge N_{t-1}+1$. Since $0<I<\theta$, $g_t\in\{g_{t-1},g_{t-1}+1\}$. If $N_{t-1}=0\ge g_{t-1}$, the neuron fires iff $g_t=1$. If $N_{t-1}=t-1\le g_{t-1}$, it fires iff $g_t\ge t$. Otherwise $N_{t-1}=g_{t-1}$, and it fires iff $g_t=g_{t-1}+1$. In each case $N_t=\min(t,\max(0,g_t))$.

Hence each $N_t(\cdot)$ is a non-decreasing step function whose jumps are exactly at $x_{t,k}=k\theta-tI$, $1\le k\le t$. By the assumption on $I/\theta$ these $L(L+1)/2$ points are distinct, since $x_{t,k}=x_{t',k'}$ with $t\ne t'$ would give $I/\theta=(k-k')/(t-t')$. They split $\mathbb R$ into $M=1+L(L+1)/2$ open intervals. On each interval the spike pattern $P=(s_1,\ldots,s_L)$ is constant, and the patterns of different intervals are distinct, because $(N_1,\ldots,N_L)$ increases componentwise across every switch point. Moreover $v_t(x)=\theta$ only at the switch point $x_{t,N_{t-1}+1}$, so inside each interval every threshold comparison is strict.

\emph{Step 2 (perturbation).} For a pattern $P$, let $v^{P,\beta}_t(x)=\beta^tx+b_t(\beta)-\theta\sum_{j<t}s_j\beta^{t-j}$ be the pre-reset potential when the spikes of $P$ are imposed. The set of $x$ whose actual pattern is $P$ is $R_P(\beta)=\{x:\ [v^{P,\beta}_t(x)\ge\theta]=s_t\ \forall t\}$. It is an interval, since each constraint is a half-line in $x$. Pick $x_P$ inside the interval of $P$ at $\beta=1$. All constraints hold strictly at $(x_P,1)$ and are continuous in $\beta$, so for $\beta\in(1-\delta,1]$ they hold strictly in a neighbourhood of $x_P$. Thus all $M$ patterns are realized on intervals of positive length.

\emph{Step 3 (distinct pieces).} On $R_P(\beta)$, $u_L(x)=\beta^Lx+b_L(\beta)-\theta\rho_P(\beta)$ with $\rho_P(\beta)=\sum_js_j\beta^{L-j}$. For $P\ne P'$, $\rho_P-\rho_{P'}$ is a non-zero polynomial with coefficients in $\{-1,0,1\}$, so it vanishes for finitely many $\beta$ only. Away from these values, the $M$ disjoint intervals carry affine functions with equal slopes and pairwise distinct intercepts. Hence the map has at least $M$ pieces, and by Theorem~\ref{thm:soft} exactly $M$. \qed

\section{Proof of Theorem~\ref{thm:classes}(b)}
\label{app:classes}

Let $\Delta=\theta-r(\theta)>0$. Because $r$ is non-expanding, $v-r(v)$ is non-decreasing, so $v-r(v)\ge\Delta$ for all $v\ge\theta$. Fix $u_0<u'_0$, let $N_t,N'_t$ be the spike counts, $d_t=N'_t-N_t$ and $e_t=u'_t-u_t$.

\emph{Claim: $d_t\ge0$ and $e_t>-d_t\Delta$ for all $t$.} In particular $d_t=0$ implies $u'_t>u_t$. At $t=0$, $d_0=0$ and $e_0>0$. Suppose the claim holds at $t-1$ with $d=d_{t-1}$, $e=e_{t-1}$, and let $v_t=f_t(u_{t-1})$, $v'_t=f_t(u'_{t-1})$. Since $f_t$ is increasing and non-expanding, $v'_t-v_t>-d\Delta$, and $v'_t>v_t$ if $d=0$. There are four cases.
\begin{itemize}[leftmargin=*]
\item No spike in either: $d_t=d$ and $e_t=v'_t-v_t>-d\Delta$.
\item Spike in both: $d_t=d$ and $e_t=r(v'_t)-r(v_t)$. This is positive if $v'_t>v_t$, and otherwise at least $v'_t-v_t>-d\Delta$, because $r$ is non-expanding.
\item Spike only in the primed trajectory: $d_t=d+1$, $v'_t\ge\theta>v_t$, so $e_t=r(v'_t)-v_t>r(\theta)-\theta=-\Delta\ge-(d+1)\Delta$.
\item Spike only in the unprimed trajectory: $d=0$ is impossible, since it gives $v'_t>v_t\ge\theta$. So $d\ge1$, $d_t=d-1$, and since $v_t\ge\theta$, $e_t=v'_t-r(v_t)\ge v'_t-v_t+\Delta>-(d-1)\Delta$.
\end{itemize}
Hence $N_t$ is non-decreasing in $u_0$, and on each level set $\{N_t=n\}$, which is an interval, $u_t$ is strictly increasing. The counting argument of App.~\ref{app:soft} applies verbatim, because between breakpoints $u_{t-1}$ is a composition of continuous increasing maps. \qed

\section{Proof of Theorem~\ref{thm:classes}(c)}
\label{app:lower}

\emph{Upper bound.} With an affine reset, the $t$-step map $F_t$ is affine on every piece. A step cuts a piece at most once, because on a piece the set $\{\beta F_t(u_0)+I_{t+1}\ge\theta\}$ is empty, the whole piece, or a subinterval at one of its ends. Hence there are at most $2^L$ pieces.

\emph{(i).} Let $\delta^+=\max(\delta,0)$ and $\delta^-=\max(-\delta,0)$. Call a closed interval $K$ \emph{covered at time $t$} if there are $2^t$ pieces, $F_t$ is affine with non-zero slope on each of them, and $K$ lies in the closure of the image of each piece. Suppose $K=[a,a+p+q]$ with $p,q>0$ is covered at time $t$, and let $I_{t+1}=\theta-\beta z$ with $z=a+p$, so that step $t+1$ spikes exactly when $u_t\ge z$. Since $z$ is an interior point of the image of every piece, every piece is cut into two non-degenerate pieces, on which $F_{t+1}$ is again affine with non-zero slope. On the lower one, the closure of the image contains $\theta+\beta([a,z]-z)=[\theta-\beta p,\theta]$. On the upper one, $v_{t+1}$ covers $[\theta,\theta+\beta q]$, so the closure of the image contains $r([\theta,\theta+\beta q])=[\theta-\delta-\gamma\beta q,\,\theta-\delta]$. If $p=(\lambda+\delta^+)/\beta$ and $q=(\lambda+\delta^-)/(\gamma\beta)$ for some $\lambda>0$, both intervals contain $K'=[\theta-\delta^+-\lambda,\,\theta-\delta^+]$, so $K'$, of length $\lambda$, is covered at time $t+1$.

At time $0$ there is one piece, $F_0$ is the identity on $\mathbb R$, and every interval is covered. Let $\lambda_L=1$ and $\lambda_t=(\lambda_{t+1}+\delta^+)/\beta+(\lambda_{t+1}+\delta^-)/(\gamma\beta)$ for $t=L-1,\ldots,0$. Starting from any interval of length $\lambda_0$ and applying the step above with $\lambda=\lambda_{t+1}$ at time $t$ gives $2^L$ intervals after $L$ steps. Two adjacent ones descend from the two halves of a piece that was cut at some step $s$, so their spike patterns differ at step $s$, and they are distinct pieces. For $\delta=0$ the recursion is $\lambda_t=\lambda_{t+1}(1+\gamma)/(\gamma\beta)$; if also $\beta,\gamma\le1$, rescaling the $\lambda_t$ so that $\lambda_0=1$ and starting from $K=[\theta-1,\theta]$ keeps every covered interval, every threshold $z$ and hence every state that matters in $[\theta-1,\theta]$, so the inputs are bounded uniformly in $L$. For $\delta\neq0$, $\lambda_0$ and the inputs grow geometrically with $L$.

\begin{lemma}[expansion forces pieces]
\label{lem:expand}
Let $J$ and $J'$ be bounded intervals with $F_L(J)\subseteq J'$, and suppose that $F_L$ is affine with a slope of modulus at least $\Lambda$ on every piece that meets $J$. Then $J$ meets at least $\Lambda|J|/|J'|$ pieces.
\end{lemma}
\begin{proof}
A piece meets $J$ in an interval of some length $\ell$. Its image has length at least $\Lambda\ell$ and lies in $J'$, so $\ell\le|J'|/\Lambda$. The pieces cover $J$.
\end{proof}

\emph{(ii).} For soft reset with zero input and $1<\beta\le2$, a state $u\in J=[0,\theta)$ is mapped to $\beta u$ if $\beta u<\theta$ and to $\beta u-\theta$ otherwise, which is again in $J$. Every piece of $F_L$ has slope $\beta^L$, so Lemma~\ref{lem:expand} with $J'=J$ gives at least $\beta^L$ pieces. This map is the $\beta$-transformation $x\mapsto\beta x\bmod1$ of~\citet{renyi1957}; for $\beta=2$ it is the doubling map, whose $2^L$ pieces are the dyadic intervals.

\emph{(iii).} Let $\beta=1$, $r(v)=\gamma(v-\theta)$ with $\gamma>1$, and $I_t=\theta/\gamma$. A state $u\in J=[0,\theta)$ with $u<\theta(1-1/\gamma)$ moves to $u+\theta/\gamma\in J$ without a spike; any other state in $J$ spikes and moves to $\gamma u-(\gamma-1)\theta\in J$. Without a spike the state grows by $\theta/\gamma$ per step, so among any $\lceil\gamma\rceil$ consecutive steps at least one spikes. A trajectory with $k$ spikes lies on a piece of slope $\gamma^k$, and $k\ge\lfloor L/\lceil\gamma\rceil\rfloor$, so Lemma~\ref{lem:expand} gives the bound. \qed

\section{Proofs of Theorems~\ref{thm:typical} and~\ref{thm:indomain}}
\label{app:typical}

\emph{(a).} Since $\beta^ka_k=\theta-b_k$ and $b_k-\beta^{k-j}b_j=\sum_{i=j+1}^k\beta^{k-i}I_i$, we have, for $j<k$,
\[a_k<a_j\iff\theta-b_k<\beta^{k-j}(\theta-b_j)\iff\sum_{i=j+1}^k\beta^{k-i}I_i>\theta\big(1-\beta^{k-j}\big).\]
So $k$ is a record iff this holds for all $j=1,\dots,k-1$. With $m=k-j$ and the reversed inputs $J_r=I_{k-r+1}$, the left-hand side is $\sum_{r=1}^m\beta^{r-1}J_r$. The vector $(J_1,\dots,J_k)$ has the same law as $(I_1,\dots,I_k)$, so $\Pr[k\text{ is a record}]=\pi_{k-1}$, and summing over $k$ gives $\mathbb E R_L$; ties have probability zero because the distribution is continuous. The events defining $\pi_n$ are nested, so $\pi_n$ decreases to a limit $\pi_\infty$, and $\frac1L\sum_{n<L}\pi_n\to\pi_\infty$.

\emph{Positivity of $\pi_\infty$ for $\beta<1$.} If $I_1\le(1-\beta)\theta$ almost surely, then $\pi_1=\Pr[I_1>(1-\beta)\theta]=0$, so $\pi_n=0$ for $n\ge1$ and $\mathbb ER_L=\pi_0=1$; since $R_L\ge1$ (the first step is always a record), $R_L=1$ almost surely. Conversely, suppose $p=\Pr[I_1\ge(1-\beta)\theta+2\eta]>0$ for some $\eta>0$, and let $E_M$ be the event that $I_1,\dots,I_M$ all satisfy this. On $E_M$, for $m\le M$, $W_m\ge\big((1-\beta)\theta+2\eta\big)\frac{1-\beta^m}{1-\beta}>\theta(1-\beta^m)$, and $W_M\ge\theta-\theta\beta^M+2\eta\frac{1-\beta^M}{1-\beta}$. For $m=M+j$, $W_m=W_M+\beta^MV_j$ with $V_j=\sum_{i=1}^j\beta^{i-1}I_{M+i}$, which is independent of $E_M$. Since $\theta(1-\beta^m)<\theta$, all barriers beyond $M$ are cleared if $\inf_jV_j\ge-c_M$ with $c_M=\big(2\eta\frac{1-\beta^M}{1-\beta}-\theta\beta^M\big)\beta^{-M}$. Because $\mathbb E|I_1|<\infty$, $\sum_i\beta^{i-1}|I_{M+i}|<\infty$ almost surely, so $\inf_jV_j>-\infty$ almost surely, and $c_M\to\infty$. Hence $\pi_\infty\ge p^M\Pr[\inf_jV_j\ge-c_M]>0$ for $M$ large enough.

\emph{(b).} For $\beta=1$ the barrier is $0$ and $\pi_n=\Pr[S_1>0,\dots,S_n>0]$, whose generating function is given by the Sparre Andersen theorem~\citep[][Ch.~XII.7]{sparreandersen1954,feller1971}. For a symmetric continuous law, $\Pr[S_k>0]=\tfrac12$, the generating function is $(1-s)^{-1/2}$, and $\pi_n=\binom{2n}{n}4^{-n}$. The identity $\sum_{n=0}^N\binom{2n}{n}4^{-n}=(2N+1)\binom{2N}{N}4^{-N}$ follows by induction, since $(2N+3)\binom{2N+2}{N+1}4^{-N-1}-(2N+1)\binom{2N}{N}4^{-N}=\binom{2N+2}{N+1}4^{-N-1}$; with $N=L-1$ it gives the closed form, and Stirling's formula, $\binom{2N}{N}4^{-N}=(\pi N)^{-1/2}(1+O(N^{-1}))$, the asymptotics. If $\sum_k\Pr[S_k>0]/k<\infty$, letting $s\uparrow1$ gives $\sum_n\pi_n=\exp\big(\sum_k\Pr[S_k>0]/k\big)<\infty$, so $\mathbb E R_L$ is bounded. If $\sum_k\Pr[S_k\le0]/k<\infty$, write the generating function as $(1-s)^{-1}\exp\big(-\sum_k\Pr[S_k\le0]s^k/k\big)$; since $\pi_n$ is monotone, Abel's theorem gives $\pi_\infty=\lim_{s\uparrow1}(1-s)\sum_n\pi_ns^n=\exp\big(-\sum_k\Pr[S_k\le0]/k\big)$, which is positive, and (a) gives $\mathbb E R_L\sim\pi_\infty L$. \qed

\emph{Theorem~\ref{thm:indomain}.} Put $a_0=\theta$ (since $b_0=0$). By Theorem~\ref{thm:structure} the breakpoints in $[\ell,\theta]$ are the records $k$ with $\ell\le a_k\le\theta$, i.e.\ the $k\ge1$ with $a_k<a_j$ for all $0\le j<k$ and $a_k\ge\ell$: the strict descending ladder epochs of the sequence $(a_k)_{k\ge0}$ whose value is at least $\ell$. As in (a), $a_k<a_j$ for all $1\le j<k$ iff $W_m>\theta(1-\beta^m)$ for $m=1,\dots,k-1$; $a_k<a_0$ iff $W_k>\theta(1-\beta^k)$; and $a_k\ge\ell$ iff $W_k\le\theta-\ell\beta^k$. Conditioning on $\ell$ and summing over $k$ gives $D_L$ (ties have probability zero). For the bound, extend the inputs to an i.i.d.\ sequence $I_1,I_2,\dots$, let $k_0=0<k_1<k_2<\cdots$ be the ladder epochs of $(a_k)$ and $\delta_j=a_{k_{j-1}}-a_{k_j}>0$ the ladder heights. The breakpoints in the window are the $j$ with $k_j\le L$ and $\delta_1+\dots+\delta_j\le w$. By \eqref{eq:arec}, $a_{k+i}-a_k=\beta^{-k}\sum_{r=1}^i\big((1-\beta)\theta-I_{k+r}\big)\beta^{-r}$. Since $k_{j-1}$ is a stopping time and the inputs are i.i.d., $\delta_j=\beta^{-k_{j-1}}H_j$, where $H_j$ is the first ladder height of the walk restarted at $k_{j-1}$; the $H_j$ are i.i.d.\ with the law of $H$, and $H_j$ is independent of $k_1,\dots,k_{j-1},H_1,\dots,H_{j-1}$. Since $k_{j-1}\ge j-1$ and $\beta\le1$, $\delta_j\ge\beta^{1-j}H_j$, so the number of breakpoints in the window is at most $\#\{n:\sum_{j\le n}\beta^{1-j}H_j\le w\}$, whose conditional expectation given $\ell$ is $U_\beta(w)$. For $\beta=1$, $\delta_j=H_j$ are the strict ascending ladder heights of $S$, and the number of $j$ with $k_j\le L$ and $H_1+\dots+H_j\le w$ increases to $\#\{n:H_1+\dots+H_n\le w\}$ as $L\to\infty$; monotone convergence gives $D_L\uparrow\mathbb EU_1(w)$. By the elementary renewal theorem, $U_1(x)/x\to1/\mathbb EH$~\citep{feller1971}. For symmetric continuous inputs with variance $\sigma^2$, $\mathbb EH=\sigma/\sqrt2$~\citep{feller1971}. For inputs with mean $\mu>0$, Wald's identity gives $\mathbb EH=\mu\,\mathbb E\tau_+$ for the first ladder epoch $\tau_+$, and $\mathbb E\tau_+=\sum_{n\ge0}\Pr[S_1\le0,\dots,S_n\le0]=\exp\big(\sum_k\Pr[S_k\le0]/k\big)=1/\pi_\infty$ by the Sparre Andersen theorem for weak descending ladders. The density bound follows from $a_k\in[\ell,\theta]\iff b_k\in[\theta(1-\beta^k),\theta-\ell\beta^k]$, an interval of length $w\beta^k$, summed over $k\ge1$. \qed

\section{Additional results}
\label{app:extra}

Table~\ref{tab:indomain} compares the in-domain size of chunk maps with Theorem~\ref{thm:indomain}, Table~\ref{tab:e1} lists piece counts of exact segment maps for hard and soft reset, Table~\ref{tab:stress} the near-threshold floating-point stress test, Table~\ref{tab:alif} the region counts for adaptive-threshold neurons, and Tables~\ref{tab:allencells1}--\ref{tab:allencells2} the per-cell results of the Allen experiment.

\begin{table}[!htbp]
\centering\small
\setlength{\tabcolsep}{4pt}
\input{tab_indomain.tex}
\caption{In-domain unmerged size of hard-reset chunk maps (float64; envelope window $[l_{mC},\theta]$ of Lemma~\ref{lem:env}; $T=16{,}384$, inputs $\mathcal N(\mu,\sigma^2)$ with $\sigma=0.3$, or $0.5$ for $\mu=-0.1$; at least \InDomChunksMin\ chunks per cell). ``meas.'': mean unmerged pieces $1+\#\{\text{record breakpoints in the window}\}$ (upper bound on merged pieces); ``bound'': $1+\mathbb E\,U_\beta(w)$ of Theorem~\ref{thm:indomain}, evaluated by Monte Carlo on the measured windows; $\bar w$: mean window width $\theta-l_{mC}$ ($L=256$). For $\beta=1$ the bound is the $L\to\infty$ limit. Counting records directly reproduced the unmerged piece counts of the map builder in all \InDomCells\ settings.}
\label{tab:indomain}
\end{table}

\begin{table}[!htbp]
\centering\small
\input{tab_e1.tex}
\caption{Pieces of exact segment maps on random inputs $I_t\sim\mathcal N(\mu,0.3^2)$ (quantized to $10^{-3}$, 20 draws per row, rational arithmetic).}
\label{tab:e1}
\end{table}

\begin{table}[!htbp]
\centering\small
\input{tab_stress.tex}
\caption{Near-threshold stress test (PyTorch prototype on CPU, $T=4096$, 512 neurons; 30\% of the steps are constructed so that the float64 pre-reset potential lies within $\pm\varepsilon$ of $\theta$). Columns 3--4 give the fraction of spike entries that differ. Float32 vs.\ float64 disagreement is the intrinsic rounding noise of the serial recurrence; the scan adds none.}
\label{tab:stress}
\end{table}

\begin{table}[!htbp]
\centering\small
\input{tab_alif.tex}
\caption{Number of distinct spike patterns (= affine pieces) of the $L$-step map on the window $u_0\in[-4,1]$, $w_0\in[0,2]$, estimated on a $700\times700$ grid, mean and max over 5 random inputs $\mathcal N(0.15,0.4^2)$. $\beta=0.9$, $\theta_0=1$, $u_r=0$; ALIF threshold $\theta_0+w_{t-1}$ with $w_t=0.95\,w_{t-1}+q\,s_t$. Sampling gives a lower bound.}
\label{tab:alif}
\end{table}

\begin{table}[!htbp]
\centering\small
\input{tab_1to1_f1.tex}
\caption{Exact 1-to-1 spike-matching F1 vs.\ many-to-one window F1 (\texttt{max\_pool1d}) on \OneToOneNGFive\ paired Allen cells with official GLIF~1--5 models (Noise~2, E27c). At $\pm 4$\,ms the two metrics agree to three decimals across all models; at $\pm 10$\,ms strict 1-to-1 matching eliminates soft-reset burst double-counting while widening ALIF's lead over both hard LIF and GLIF~5.}
\label{tab:onetoone}
\end{table}

\begin{table}[!htbp]
\centering\scriptsize
\input{tab_allen_cells1.tex}
\caption{Per-cell results of the Allen Cell Types experiment (part 1); columns as in Table~\ref{tab:allen}.}
\label{tab:allencells1}
\end{table}

\begin{table}[!htbp]
\centering\scriptsize
\input{tab_allen_cells2.tex}
\caption{Per-cell results of the Allen Cell Types experiment (part 2).}
\label{tab:allencells2}
\end{table}

\section{Additional experiments}
\label{app:moreexp}

\paragraph{Three-level variant.}
Because the maps form a monoid, chunk maps can themselves be composed. We group $G$ consecutive chunk maps into super-chunk maps (capacity $K_2$, pruned with the envelope bound at the super-chunk entry), carry scalars across the $M/G$ super-chunks, carry inside each super-chunk in parallel, and replay. Composition pushes the left map's constants through the right map and appends the right map's pulled-back breakpoints (Sec.~\ref{sec:structure}). The depth becomes $O(C+G+M/G)$, at the price of $O(KK_2)$ work per composition.

\paragraph{Long sequences and three-level composition.}
We extended the sequence length to $T=262{,}144$ and compared the two-level scan with the three-level variant, each tuned per cell on the full grids of Sec.~\ref{sec:exp} (Table~\ref{tab:long}). At $N=128$ the two-level forward speedup over the tuned serial kernel is $\LongFwdMaxNine\times$ at $T=65{,}536$ and $\LongFwdLastNine\times$ at $T=262{,}144$ ($\beta=0.9$); forward+backward reaches $\LongFbMaxNine\times$. The three-level variant was exact in every cell (spike flips before repair: \LongMaxFlipNine), and its super-chunk maps, each composed from $G$ chunk maps covering up to 4096 steps, still had only a few pieces on average. It was nevertheless faster than the two-level scan in \LongVFourBestNine\ of the \LongCellsNine\ cells for $\beta=0.9$ and in \LongVFourBestNineNine\ of the \LongCellsNineNine\ cells for $\beta=0.99$. Up to this length, the per-chunk carry is cheap enough that the extra $O(KK_2)$ composition work does not pay off.

\begin{table}[t]
\centering\small
\input{tab_long.tex}
\caption{Long sequences (RTX~5090). Columns 5--8 are speedups over the tuned serial kernel (forward: two-level and three-level exact scan; backward: affine scan; forward+backward: the better forward plus the scan backward). Each implementation is tuned per cell.}
\label{tab:long}
\end{table}

\paragraph{FPT sanity check.} FPT's iteration $s\leftarrow H_\alpha\big(\Lambda(x-s)+s-1\big)$ has the exact soft-reset spike trains as its fixed points when $H$ is a hard threshold. Running our re-implementation in float64 on the CPU ($T=1024$, 128 neurons, inputs $\mathcal N(0.15,0.4^2)$) with a hard threshold, the iteration reached the exact spikes after \FptHardRoundsHalf\ rounds for $\lambda=0.5$ and \FptHardRoundsNine\ rounds for $\lambda=0.9$. With the official schedule (sigmoid sharpness 1, 3, 12), the thresholded output had \FptHalfDetErrCpu\% wrong spikes at $\lambda=0.5$; at $\lambda=0.9$ the rounds overshoot and undershoot alternately, and extending the schedule to 10 or 50 rounds (sharpness 12) still left \FptExtTenErr\% and \FptExtFiftyErr\% of the spikes wrong. The large error at $\lambda=0.9$ is therefore a property of a few relaxed rounds with long membrane memory, not of the re-implementation.

\paragraph{Forgetting in the adjoint.}
With a detached reset, $J_t=0$ at every spike, so the backward recurrence also forgets: a chunk that contains a spike has a composed slope of exactly $0$, and the scan's adjoint inside it is computed by the same instructions as the serial adjoint. On a 1024-step, 4096-neuron test with $\beta=0.95$, the scan's and the serial kernel's float32 adjoints have identical errors relative to a float64 reference ($1.3\times10^{-7}$), at every position within a chunk. Differences arise only from chunks without spikes.

\begin{figure}[t]
\centering
\includegraphics[width=0.92\linewidth]{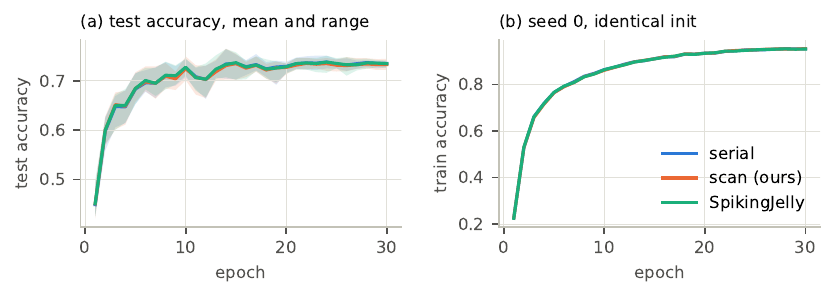}
\caption{SHD training with the three kernels. (a) Test accuracy: mean and min--max over seeds. (b) Training accuracy of the seed-0 runs, which start from identical weights and data order.}
\label{fig:shd}
\end{figure}

\paragraph{SHD.}
We train a feed-forward 700--256--256--20 hard-reset LIF network ($\beta=0.95$) on the Spiking Heidelberg Digits~\citep{cramer2020shd} with 1\,ms bins ($T=1024$), batch 64, Adam (lr $10^{-3}$, cosine schedule) and 30 epochs, using the serial kernel, the scan (with repair), or SpikingJelly. On real batches with identical weights, the scan produces bit-identical spikes in both layers (\SpikesEqScanShort\ of 5 batches at $T=1024$, \SpikesEqScanLong\ at $T=8192$) and parameter gradients within $\GradRelScanShort$ ($T=1024$) and $\GradRelScanLong$ ($T=8192$) relative error of the serial kernel. SpikingJelly's gradients differ by up to $\GradRelSJShort$ and $\GradRelSJLong$, and at $T=8192$ a fraction up to $\SpikeMisSJLong$ of its spikes differ from the serial kernel's; serial vs.\ serial gives 0. Final test accuracies are $\AccSerial\%$ (serial, \NSeedsSerial\ seeds), $\AccScan\%$ (scan) and $\AccSJ\%$ (SpikingJelly), and the paired scan$-$serial difference is $\AccDiffScanSerial$ points (paired $t$-test $p=\AccDiffP$; Fig.~\ref{fig:shd}). Same-seed runs drift apart because $10^{-7}$ gradient differences are amplified over thousands of Adam steps; there is no difference in the dynamics. Repair is needed only for bit-identical \emph{membrane potentials}: without it, the first layer's spikes on 10 SHD batches still match the serial kernel's exactly (mismatch fraction \NoRepairMismatch). Repair nevertheless takes \RepairRoundsShort\ rounds at $T=1024$ and \RepairRoundsLong\ at $T=8192$, because with firing rates of \FireRateShort\% and \FireRateLong\% most chunks are silent and their affine parts differ from the serial loop by a few ulps. A long-sequence variant (0.12\,ms bins, $T=8192$, batch 16, 20 epochs, one seed) reaches $\AccLongSerial\%$ / $\AccLongScan\%$ / $\AccLongSJ\%$. Table~\ref{tab:shdtime} gives the per-iteration time of the whole network. Without repair, the scan is faster than the tuned serial kernel only at $T=8192$ with batch 4 ($1{,}024$ neurons per layer); with repair, the extra replay rounds make it slower everywhere. The dispatching layer is $\ShdAutoMin\times$ to $\ShdAutoMax\times$ the serial speed. SHD with $N=B\times256$ neurons per layer is a moderate workload. The scan helps when sequences are long and batches small, which is the latency-bound regime of Fig.~\ref{fig:gpu}.

\begin{table}[t]
\centering
\small
\input{tab_shd_timing.tex}
\caption{SHD network (two LIF layers plus linear maps), forward+backward time per iteration in ms (median of 10, RTX~5090). ``scan'' includes the bit-exactness repair, ``no repair'' omits it, and ``auto'' uses the dispatching layer.}
\label{tab:shdtime}
\end{table}

\paragraph{SSC.}
To check that the equivalence does not depend on the dataset, we repeated the setup on the Spiking Speech Commands~\citep{cramer2020shd} (35 classes, 75{,}466 training samples), with the same network, $T=1024$, batch 64, 20 epochs and three seeds per kernel. On real batches with identical weights, the scan again produced \SscSpikesEqScan\ spikes bit-identical to the serial kernel, with gradient differences up to $\SscGradRelScan$ (SpikingJelly: $\SscGradRelSJ$). Final test accuracies are $\SscAccSerial\%$ (serial), $\SscAccScan\%$ (scan) and $\SscAccSJ\%$ (SpikingJelly), and the mean paired scan$-$serial difference is $\SscDiff$ points.

\section{Learned affine reset}
\label{app:affine}

We fitted the affine-reset LIF $u\leftarrow\gamma v+\delta$ (parameters $\beta$, gain, bias, $\gamma\in[0,1]$ via a sigmoid, $\delta$) to the same Allen cells, split and protocol as Sec.~\ref{sec:fit} (400 Adam steps, best of three restarts), with the exact affine scan in the forward pass. \emph{Cold start} (rate-matched initialization): $\AffColdFailed$ of the 78 cells did not reach a usable fit, and on the remaining ones the mean held-out F1 was $\AffColdFOne$, against $\AffHardF$ (hard) and $\AffSoftF$ (soft) on the same cells. \emph{Warm start} (from the better of the hard and soft fits, so that $\gamma\approx0$ or $\gamma\approx1$ initially): on $\AffCells$ cells, the training loss ended below that of both the hard and the soft model in $\AffLossLower$, but the mean held-out F1 fell to $\AffFOne$, against $\AffBestOf$ for the per-cell better of hard and soft. Since the affine family reproduces both special cases exactly, this is not a failure of expressivity or of the simulator: the extra degree of freedom fits idiosyncrasies of the training stimulus (repeats of one noise realization) that do not transfer. We report it as a negative result. The time per iteration was $\AffSpeed\times$ lower with the scan than with the serial kernel (median over cells; range $\AffSpeedMin$--$\AffSpeedMax\times$; same GPU for both).

\section{Adaptive-threshold neurons}
\label{app:alif}

Consider $v_t=\beta u_{t-1}+I_t$, $s_t=\mathbb 1[v_t\ge\theta_0+w_{t-1}]$, $u_t=u_r$ if $s_t=1$ and $v_t$ otherwise, and $w_t=\rho w_{t-1}+qs_t$, with $\beta,\rho>0$ and $q\ge0$. Let $\Phi(u_0,w_0)=(u_L,w_L)$ be the segment map.

\begin{proposition}[structure]
\label{prop:alif}
Let $R_k$ be the set of initial states whose first spike occurs at step $k$, and $R_\infty$ the set that does not spike. Each $R_k$ is convex, being an intersection of at most $k$ half-planes, so there are at most $L+1$ regions. $\Phi$ is affine on $R_\infty$. On $R_k$, $\Phi(u_0,w_0)=\Psi_k(\rho^kw_0+q)$, where $\Psi_k$ is the map from the adaptation value right after a reset at step $k$ to the final state; it does not depend on $u_0$. The family of such maps is closed under composition, because the composition of two segment maps is the segment map of the concatenated segment.
\end{proposition}
\begin{proof}
Before the first spike, $u_t=\beta^tu_0+b_t$ and $w_t=\rho^tw_0$, so ``no spike at $j$'' reads $\beta^ju_0+b_j-\rho^{j-1}w_0<\theta_0$, a half-plane, and ``spike at $k$'' is the closed complementary half-plane. At a first spike at step $k$, $u_k=u_r$ and $w_k=\rho^kw_0+q$, and everything afterwards is determined by $w_k$ and $I_{k+1..L}$.
\end{proof}

Each $\Psi_k$ is a one-dimensional map whose pieces can be tracked exactly: on every interval of $w$ with a fixed spike pattern, $w_t$ is affine in $w$ and $u_t$ is constant. Table~\ref{tab:alifexact} reports the exact number of pieces of $\Psi_0$ on $w\in[0,4]$ for random inputs $\mathcal N(0.3,0.4^2)$, together with the resulting upper bound $1+\sum_k|\Psi_k|$ on the pieces of $\Phi$. That bound is loose: it counts every $k$, whether or not $R_k$ meets the reachable states. The sampled counts in Table~\ref{tab:alif} are much smaller. Under a mild condition the maps $\Psi_k$ have quadratic size. Call the reset \emph{downward} if no subthreshold trajectory started at $u_r$ falls below $u_r$ before its next spike; $I_t\ge(1-\beta)u_r$ for all $t$ suffices, since then $\beta u+I_t\ge u_r$ whenever $u\ge u_r$.

\begin{theorem}[ALIF spike-time dominance]
\label{thm:alifdom}
Let $\beta>0$, $0<\rho\le1$, $q\ge0$, let the thresholds $\theta_t$ be arbitrary, and let the reset be downward. Run two trajectories on the same inputs from $(u_0,w_0)$ and $(u_0',w_0')$ with $u_0\ge u_0'$ and $w_0<w_0'$, and let $a_1<a_2<\cdots$ and $b_1<b_2<\cdots$ be their spike times. Then $a_i$ exists and $a_i\le b_i$ for every $i$ for which $b_i$ exists. Consequently:
(i) $N_t\ge N_t'$ for all $t$, and $w_t<w_t'$ whenever $N_t=N_t'$;
(ii) on any interval of post-reset adaptation values, $\Psi_k$ has at most $1+(L-k)(L-k+1)/2$ pieces, and $\Phi$ has at most $1+L+(L^3-L)/6$.
\end{theorem}
\begin{proof}
Induction on $i$. Before either trajectory spikes, both potentials follow the same affine recursion with slope $\beta>0$, so $u_t\ge u_t'$, while $w_t=\rho^tw_0<\rho^tw_0'=w_t'$; when the second trajectory first fires, the first fires at the same step or has fired before, so $a_1\le b_1$. Suppose $a_j\le b_j$ for $j\le i$ and let $\tau=b_{i+1}$. If $a_{i+1}<\tau$ there is nothing to show; otherwise the first trajectory has exactly $i$ spikes in $[1,\tau-1]$. On $[b_i,\tau-1]$ the second trajectory evolves without spiking from $u_r$; the first does too, from its state at $b_i$, which is at least $u_r$ because it was reset at $a_i\le b_i$ and the reset is downward. Free evolution preserves order, so $v_\tau\ge v_\tau'$. Moreover $w_{\tau-1}=\rho^{\tau-1}w_0+q\sum_{j\le i}\rho^{\tau-1-a_j}<\rho^{\tau-1}w_0'+q\sum_{j\le i}\rho^{\tau-1-b_j}=w'_{\tau-1}$, because $a_j\le b_j$ and $\rho\le1$. Hence $v_\tau\ge v'_\tau\ge\theta_\tau+w'_{\tau-1}>\theta_\tau+w_{\tau-1}$, and $a_{i+1}=\tau$.
(i) $N_t\ge N_t'$ is immediate; if $N_t=N_t'=n$, the same formula for $w_t$ with $n$ terms gives $w_t<w_t'$.
(ii) Apply the theorem with $u_0=u_0'=u_r$: the vector of spike times after a reset at step $k$, with absent spikes set to $L+1$, is componentwise non-decreasing in the adaptation $x$. So each spike pattern occupies an interval of $x$, and along $x$ every change of pattern increases at least one coordinate. Coordinate $i$ lies in $\{k+i,\dots,L+1\}$, so there are at most $\sum_{i=1}^{L-k}(L-k+1-i)=(L-k)(L-k+1)/2$ changes, and $\Psi_k$ is affine on each pattern interval. By Proposition~\ref{prop:alif}, the pieces of $\Phi$ number at most $1+\sum_{k=1}^L|\Psi_k|$.
\end{proof}

The bound on $\Psi_0$, $1+L(L+1)/2$, coincides with the soft-reset bound of Theorem~\ref{thm:soft}, and is likewise tight for every $L$:

\begin{theorem}[tightness of the ALIF post-reset bound]
\label{thm:aliftight}
Let $L\ge1$, $\theta_0\in\mathbb R$, $q>0$, $u_r\le\theta_0$, and choose $\alpha\in(0,q)$ such that $\alpha/q$ is not a rational number of denominator less than $L$. Set the linearly ramping inputs $I_t=\theta_0+Lq+t\alpha$ ($t=1,\dots,L$), which satisfy the downward-reset condition strictly whenever $\beta\in(0,1]$. Then there exist $\delta_1,\delta_2>0$ such that for all $\beta\in(0,\delta_1)$ and all but finitely many $\rho\in(1-\delta_2,1)$, the post-reset map $\Psi_0$ has exactly $1+L(L+1)/2$ pieces on $[0,\infty)$.
\end{theorem}
\begin{proof}
At the limit $(\beta,\rho)=(0,1)$, $v_t=I_t=\theta_0+Lq+t\alpha$ does not depend on $u_{t-1}$ and $w_{t-1}=w_0+qN_{t-1}$, so the neuron fires at step $t$ iff $N_{t-1}\le (Lq+t\alpha-w_0)/q$, i.e.\ iff $N_{t-1}+1\le h_t(w_0):=\lfloor(Lq+t\alpha-w_0)/q\rfloor+1$. Because $0<\alpha<q$, $h_t(w_0)\in\{h_{t-1}(w_0),h_{t-1}(w_0)+1\}$ at every step. The same induction as Step~1 of App.~\ref{app:softtight} gives $N_t(w_0)=\min(t,\max(0,h_t(w_0)))$. Each $N_t$ is a non-increasing step function of $w_0$ whose jumps occur at $w_{t,k}=Lq+t\alpha-(k-1)q>0$ ($1\le k\le t\le L$). By the assumption on $\alpha/q$, these $L(L+1)/2$ switch points are pairwise distinct, partitioning $(0,\infty)$ into $M=1+L(L+1)/2$ open intervals with pairwise distinct spike patterns $P=(s_1,\dots,s_L)$ on which all threshold comparisons are strict. By continuity of the finite-horizon trajectories in $(\beta,\rho)$, picking one interior point $w_P$ per interval shows that all $M$ patterns survive on open intervals of $(0,\infty)$ for all $(\beta,\rho)\in(0,\delta_1)\times(1-\delta_2,1]$. On each interval $R_P$, $w_L(w_0)=\rho^Lw_0+q\sum_{j=1}^Ls_j\rho^{L-j}$; for $P\ne P'$, the intercept difference is a non-zero polynomial in $\rho$ and vanishes for finitely many $\rho$ only. Away from these values the $M$ intervals carry affine $w$-maps with pairwise distinct intercepts, giving at least $M$ pieces; Theorem~\ref{thm:alifdom}(ii) gives the matching upper bound.
\end{proof}

In exact rational arithmetic (E35), the construction with $\alpha/q=7/17$, $\beta=10^{-6}$, $\rho=0.99999$ attains exactly $1+L(L+1)/2$ pieces for every $L=1,\dots,\AlifTightLmax$ (up to $\AlifTightMaxPcs$ pieces at $L=\AlifTightLmax$), and with $\beta=10^{-3}$, $\rho=0.999$, $u_r=-1$ for $L\in\{6,7,8,10\}$. Both hypotheses of Theorem~\ref{thm:alifdom} are needed. With an upward reset ($\beta=3/4$, $\rho=1/20$, $q\in\{0,1/100\}$, $u_r=0.3$, $\theta=1$, $I=(1.9,-1.9,1.3,0.9)$), $w_0=0.9$ fires only at step~1, but $w_0'=1.35$ fires at steps~3 and~4 and overtakes it: the earlier spiker was reset to $u_r$, the strong negative input pushed it far below $u_r$, and the later reset lifted the other trajectory above it. With $\rho>1$ ($\beta=0.9$, $\rho=1.4$, $q=1.1$, $u_r=-2$, $I=(2.9,2)$), $w_0=0.1$ and $w_0'=0.2$ fire once each, at steps 1 and 2, and end with $w_2=1.736>w_2'=1.492$. Violations are rare: with upward resets allowed, \AlifDomUpViol\ of \AlifDomTests\ random exact instances violated part~(i), and with $\rho\le2$, \AlifDomRhoViol; under the hypotheses, none of another \AlifDomTests\ did (general entry states, time-varying thresholds, $\beta\le2$). This is why the monotonicity property in~(i) held in all \AlifMonoChecks\ exact comparisons of E12 (\AlifMonoViol\ violations), although those used inputs $\mathcal N(0.3,0.4^2)$ with $u_r=0$, for which the reset is not downward; the property is false in general. In our Allen ALIF fits, $u_r<0$ in all but \AlifDomAllenPosUr\ of \AlifDomAllenCells\ cells, and $I_t\ge(1-\beta)u_r$ holds whenever the injected current is at least a cell-specific level, which has median $\AlifDomAllenMedian$\,pA and is negative for all but \AlifDomAllenNeedPos\ cells. Checking the actual Noise~1 and Noise~2 current sweeps directly on \AlifDownCells\ cells (E33b) confirmed that the injected stimulus is everywhere non-negative ($\min X_t=0$\,pA) and that the downward-reset hypothesis of Theorems~\ref{thm:alifdom} and~\ref{thm:alifenv} holds strictly at every time step in \AlifDownHold/\AlifDownCells\ (\AlifDownPct\%) of cells.

\paragraph{Rigorous dominance-envelope scan under downward reset.}
Theorem~\ref{thm:alifdom} also yields a rigorous, prediction-free parallel envelope for the reachable adaptation $w$ whenever the reset is downward and $u_r\le\theta_0$:

\begin{theorem}[ALIF dominance envelope]
\label{thm:alifenv}
Assume the hypotheses of Theorem~\ref{thm:alifdom} together with $u_r\le\theta_0$ and $w_0\ge0$.
\begin{enumerate}[label=(\alph*),leftmargin=*]
\item \emph{Coupled upper membrane envelope.} If $w_{t-1}\le \bar w_{t-1}$ for all $t$, then the recursion $h_0^u=u_0$, $h_t^u=\min(\theta_0+\bar w_{t-1},\ \beta h_{t-1}^u+I_t)$ satisfies $u_t\le h_t^u$ for all $t$ and is a scan over three-parameter min-affine maps.
\item \emph{Chunk dominance transfer.} On any window $1..L$ whose true entry state lies in $[l_u,h_u]\times[l_w,h_w]$, run two local ALIF trajectories: the \emph{fast} trajectory from $(h_u,l_w)$ with spike times $a_1<\dots<a_{N^1}$ and the \emph{slow} trajectory from $(l_u,h_w)$ with spike times $c_1<\dots<c_{N^3}$. Let $F=\{j\in\{1,\dots,L\}:\beta h_{j-1}^u+I_j\ge\theta_0+\rho^{j-1}l_w\}$ be the feasible spike steps, and let $j_1<\dots<j_e$ be the $e=\min(N^1-N^3,|F|)$ largest elements of $F$. Then $N^3\le N\le N^1$ and the true end adaptation $w_L$ satisfies
\[\rho^Ll_w+q\sum_{i=1}^{N^3}\rho^{L-a_i}\ \le\ w_L\ \le\ \rho^Lh_w+q\sum_{i=1}^{N^3}\rho^{L-c_i}+q\sum_{r=1}^{e}\rho^{L-j_r}.\]
\end{enumerate}
\end{theorem}
\begin{proof}
(a) At step $t$, if $s_t=0$ then $u_t=v_t<\theta_0+w_{t-1}\le\theta_0+\bar w_{t-1}$; if $s_t=1$ then $u_t=u_r\le\theta_0\le\theta_0+w_{t-1}\le v_t$. Thus $u_t\le\min(\theta_0+\bar w_{t-1},\beta u_{t-1}+I_t)$, and induction gives $u_t\le h_t^u$. Since $u\mapsto\min(c_t,\beta u+I_t)$ is closed in $\{u\mapsto\min(c,au+b):a>0\}$, $h^u$ is computed by a three-parameter scan (within chunk $m$, $w_{mC+j}\le h_{m+1}^w/\rho^{C-j}$ gives an explicit valid $\bar w$ from chunk-end upper bounds).
(b) Theorem~\ref{thm:alifdom} (which holds verbatim for $w_0\le w'_0$) compares the fast, true ($b_1<\dots<b_N$), and slow trajectories to yield $a_i\le b_i$ for $i\le N$ and $b_i\le c_i$ for $i\le N^3$, hence $N^3\le N\le N^1$. Since $0<\rho\le1$ and $q\ge0$, $\sum_{i=1}^N\rho^{L-b_i}\ge\sum_{i=1}^{N^3}\rho^{L-b_i}\ge\sum_{i=1}^{N^3}\rho^{L-a_i}$, proving the lower bound. For the upper bound, split the sum at $N^3$: the first $N^3$ terms satisfy $\rho^{L-b_i}\le\rho^{L-c_i}$, while every remaining spike $b_i$ ($i>N^3$) must satisfy $v_{b_i}\le\beta h_{b_i-1}^u+I_{b_i}$ and $w_{b_i-1}\ge\rho^{b_i-1}l_w$, so $b_i\in F$; there are $N-N^3\le N^1-N^3$ such distinct steps, and $\rho^{L-j}$ increases with $j$, so their contribution is bounded by the $e$ largest elements of $F$.
\end{proof}

Because the chunk-level transfer of Theorem~\ref{thm:alifenv}(b) has the affine form $l_{m+1}^w\ge\rho^Cl_m^w+B_m^{\rm lo}$, $h_{m+1}^w\le\rho^Ch_m^w+B_m^{\rm hi}$, iterating $R$ strictly parallel (Jacobi) rounds --- computing $h^u$ via a min-affine scan, evaluating $(B_m^{\rm lo},B_m^{\rm hi})$ in parallel over all chunks, propagating globally via an affine scan, and intersecting with parallel $K_{\rm win}$-chunk overlapping windows --- monotonically contracts $[l_m^w,h_m^w]$ while guaranteeing $100\%$ containment at every round (depth independent of spike count). In exact rational arithmetic (E35), Theorem~\ref{thm:alifenv} held with zero violations in all \AlifEnvExactN\ randomized instances. Table~\ref{tab:alifenv} benchmarks 4 strictly parallel Jacobi rounds ($K_{\rm win}=4$, $C=128$, $T=4096$) across the four ALIF parameter families of E24 under downward reset (rectified drive, $u_r=0$): containment held on all \AlifEnvChunks\ chunks ($0$ violations), rigorous box widths shrank by $\AlifEnvShrinkMin$--$\AlifEnvShrinkMax\times$ (pinning up to \AlifEnvMaxPinned\ of 31 chunks to the exact adaptation value), and chunk-map piece counts dropped by $\AlifEnvPcsShrinkMin$--$\AlifEnvPcsShrinkMax\times$ (e.g.\ from 380--517 to 28--35 on \texttt{glif2}, and from 37--64 to 4.5--6.7 on \texttt{appD-a}, smaller than the oracle $0.1q$ box because $h^u$ also tightens the membrane range).

\begin{table}[!htbp]
\centering\small
\input{tab_alif_env.tex}
\caption{ALIF rigorous dominance-envelope scan (Theorem~\ref{thm:alifenv}, 4 strictly parallel Jacobi rounds, $K_{\rm win}=4$, $C=128$, $T=4096$, downward reset $u_r=0$, $I_t\ge0$; 0 containment violations across all 384 chunks). Widths in units of $q$; ``pieces'': mean chunk-map pieces over chunks $1..31$ compared against the naive global rigorous box $[0,q(1-\rho^t)/(1-\rho)]$ and the oracle $0.1q$ box.}
\label{tab:alifenv}
\end{table}

\paragraph{Pruned chunk maps.} To decide whether an ALIF scan is practical, we built exact chunk maps (float64, CPU) on boxes of entry states for chunks of real trajectories (four parameter sets as in Table~\ref{tab:alifspeed}, $C\in\{64,128,256\}$) and checked each map against the serial end state whenever the true entry state lay in its box ($\AlifKillChecks$ checks, no mismatch). The only box we can compute rigorously by a scan --- $w$ between ``no spike so far'' and ``a spike at every step'' --- gave up to $\AlifKillRigMax$ pieces per chunk on average. Boxes of half-width $0.1q$ in $w$ around the true entry state gave $\AlifKillOracleMin$--$\AlifKillOracleMax$ pieces on average (95th percentile at most $\AlifKillOracleQuant$). This is why the scan of Sec.~\ref{sec:algo} predicts the box.

\begin{table}[!htbp]
\centering\small
\input{tab_alif_exact.tex}
\caption{ALIF: exact number of pieces of the post-reset map $\Psi_0$ (mean and max over 20 random inputs, rational arithmetic) and the upper bound $1+\sum_k|\Psi_k|$ on the pieces of the full segment map $\Phi$ at $L=64$.}
\label{tab:alifexact}
\end{table}

\section{Implementation details}
\label{app:impl}

\paragraph{Kernels.} All kernels share one step function, so the serial kernel and the replay execute identical instructions (including FMA contraction). Envelope: one kernel composes the $\min(c,au+b)$ maps of each chunk, and a second carries $l$ across chunks; a relative margin of $10^{-5}$ is subtracted from $l$ to absorb rounding. Build: grid (chunks, neuron blocks); each program keeps $A,B$, the breakpoints (in descending order) and constants of its maps in registers as a $[\text{BN},K]$ tile. Carry: one program per neuron block evaluates $M$ maps by counting breakpoints above the state and gathering the constant. Replay and the serial baseline: time-tiled ($D$ steps per tile, next tile prefetched). Backward: chunk-composed affine maps, a carry over chunks, and a tiled reverse replay.

\paragraph{Tuning grids.} Configurations are written as (block size BN, tile depth $D$, warps); every implementation is tuned per $(N,T)$ cell.
\begin{itemize}[leftmargin=*]
\item Serial LIF forward (Fig.~\ref{fig:gpu}, Tables~\ref{tab:long} and~\ref{tab:chunkrestart}): the untiled loop, and the time-tiled loop with $\mathrm{BN}\in\{16,32,64,128\}$, $D\in\{2,4,8,16,32\}$ and $\{1,2,4\}$ warps (60 tilings), all with the next tile prefetched.
\item Serial LIF backward: the untiled loop, and $\mathrm{BN}\in\{16,32,64,128\}$, $D\in\{2,4,8,16\}$, $\{1,2,4\}$ warps (48 tilings), each with and without prefetching (96).
\item Two-level scan forward: $C\in\{32,64,128,256\}$, $K\in\{8,16,32\}$, build with (32,--,1) or (128,--,4), replay with (16,4,1), (32,8,1), (64,4,2), (64,16,1), (64,32,1) or (128,16,1). Three-level: $C\in\{32,64,128\}$, $G\in\{8,16,32\}$, $(K,K_2)\in\{(8,16),(16,32)\}$.
\item Affine-scan backward: $C\in\{32,64,128\}$ with replay tilings $\mathrm{BN}\in\{16,32,64,128\}$, $D\in\{2,4,8,16\}$, $\{1,2\}$ warps.
\item Soft reset (Table~\ref{tab:soft}): serial as for LIF; scan $C\in\{64,128,256\}$, $K\in\{16,32\}$.
\item ALIF (Table~\ref{tab:alifspeed}): serial forward as for LIF (60 tilings); serial backward, plain and prefetching, $\mathrm{BN}\in\{16,32,64,128\}$, $D\in\{2,4,8,16\}$, $\{1,2,4\}$ warps (96); scan forward $C\in\{128,256\}$, box half-width $\{0.1,0.3\}q$, $(K_1,K_2)\in\{(16,32),(32,32)\}$, $\mathrm{BN}\in\{4,8\}$, replay depth $\{4,16\}$; scan backward $C\in\{32,64,128\}$ with the LIF replay tilings.
\end{itemize}
All configurations of every implementation are timed in the same process, after a warm-up call, on CUDA events. A reported time is the median of 5 runs (Fig.~\ref{fig:gpu}, Tables~\ref{tab:long}, \ref{tab:fpt}, \ref{tab:chunkrestart}, and the ALIF scan forward), 7 (ALIF serial kernels and backward passes, Table~\ref{tab:alifspeed}), 9 (Table~\ref{tab:soft}), 25 (Table~\ref{tab:auto}), 10 (Table~\ref{tab:shdtime}) or 3 (Table~\ref{tab:picard}, where the Picard iteration itself is timed once); fitting iterations are medians over iterations 5--29 of a 30-iteration run. Every reported scan configuration was checked for spike flips against the serial kernel.

\paragraph{Reproducibility.} \CODEAVAIL\ AI coding assistants (Claude, Anthropic; Antigravity, Google DeepMind) were used under the author's direction to assist with code implementation, refactoring, and running reproducible experiment scripts. All algorithms, proofs, code, and reported numbers were reviewed and verified by the author via exact rational-arithmetic tests (\texttt{tests/test\_exact.py}), deterministic benchmark scripts, and archived raw JSON outputs.

\end{document}

%% file: numbers.tex
\newcommand{\AccDiffP}{0.40}
\newcommand{\AccDiffScanSerial}{-0.2\pm0.6}
\newcommand{\AccLongSJ}{78.6}
\newcommand{\AccLongScan}{77.7}
\newcommand{\AccLongSerial}{77.9}
\newcommand{\AccSJ}{73.5\pm0.6}
\newcommand{\AccScan}{73.3\pm0.7}
\newcommand{\AccSerial}{73.5\pm0.5}
\newcommand{\AffBestOf}{0.370}
\newcommand{\AffCells}{69}
\newcommand{\AffColdFOne}{0.302}
\newcommand{\AffColdFailed}{9}
\newcommand{\AffFOne}{0.296}

\newcommand{\AffHardF}{0.342}
\newcommand{\AffLossLower}{40}
\newcommand{\AffSoftF}{0.359}
\newcommand{\AffSpeed}{2.5}
\newcommand{\AffSpeedMax}{4.8}
\newcommand{\AffSpeedMin}{2.1}

\newcommand{\AlifBwdSmallMax}{45.9}
\newcommand{\AlifBwdSmallMin}{20.0}
\newcommand{\AlifCells}{72}
\newcommand{\AlifDomAllenCells}{925}
\newcommand{\AlifDomAllenMedian}{{-}159}
\newcommand{\AlifDomAllenNeedPos}{16}
\newcommand{\AlifDomAllenPosUr}{3}
\newcommand{\AlifDomRhoViol}{1{,}807}

\newcommand{\AlifDomTests}{200{,}000}
\newcommand{\AlifDomUpViol}{45}
\newcommand{\AlifDownCells}{39}
\newcommand{\AlifDownHold}{37}
\newcommand{\AlifDownPct}{94.9}
\newcommand{\AlifEnvChunks}{384}
\newcommand{\AlifEnvExactN}{2{,}000}
\newcommand{\AlifEnvMaxPinned}{22}
\newcommand{\AlifEnvPcsShrinkMax}{14.7}
\newcommand{\AlifEnvPcsShrinkMin}{3.9}
\newcommand{\AlifEnvShrinkMax}{144}
\newcommand{\AlifEnvShrinkMin}{17}

\newcommand{\AlifFbMidMed}{6.0}

\newcommand{\AlifFbSmallMed}{10.4}

\newcommand{\AlifFitCells}{925}
\newcommand{\AlifFitF}{0.408}
\newcommand{\AlifFitHardF}{0.369}

\newcommand{\AlifFitMsScan}{1.8}
\newcommand{\AlifFitMsSerial}{9.0}
\newcommand{\AlifFitP}{2.9\times10^{-38}}
\newcommand{\AlifFitSpeed}{5.1}
\newcommand{\AlifFitSpeedMax}{6.3}
\newcommand{\AlifFitSpeedMin}{3.4}
\newcommand{\AlifFitWins}{625}

\newcommand{\AlifFwdMidPrevMax}{2.6}
\newcommand{\AlifFwdMidPrevMed}{2.2}
\newcommand{\AlifFwdMidPrevMin}{1.4}

\newcommand{\AlifFwdMidWarmMed}{2.3}

\newcommand{\AlifFwdSmallPrevMax}{8.3}
\newcommand{\AlifFwdSmallPrevMed}{4.6}
\newcommand{\AlifFwdSmallPrevMin}{1.8}

\newcommand{\AlifFwdSmallWarmMed}{4.9}

\newcommand{\AlifKillChecks}{132{,}483}
\newcommand{\AlifKillOracleMax}{27}
\newcommand{\AlifKillOracleMin}{4}
\newcommand{\AlifKillOracleQuant}{40}
\newcommand{\AlifKillRigMax}{1{,}175}
\newcommand{\AlifMaxFlip}{1.1\times10^{-6}}
\newcommand{\AlifMonoChecks}{14{,}048}
\newcommand{\AlifMonoViol}{0}
\newcommand{\AlifTightLmax}{16}
\newcommand{\AlifTightMaxPcs}{137}

\newcommand{\AllenMsAuto}{1.2}
\newcommand{\AllenMsSerial}{7.5}

\newcommand{\AllenSpeed}{6.2}
\newcommand{\AllenSpeedCells}{78}
\newcommand{\AllenSpeedMax}{7.5}
\newcommand{\AllenSpeedMin}{3.9}
\newcommand{\AllenT}{140{,}032}
\newcommand{\AutoCells}{14}
\newcommand{\AutoGradRel}{1.3\times10^{-10}}
\newcommand{\AutoMax}{13}
\newcommand{\AutoMin}{1.00}
\newcommand{\AutoScanMin}{0.63}
\newcommand{\AutoSpikesEq}{all}
\newcommand{\BatchedAlifCells}{76}
\newcommand{\BatchedAlifCols}{988}
\newcommand{\BatchedAlifDbMin}{13.9}
\newcommand{\BatchedAlifIterMs}{151.6}
\newcommand{\BatchedAlifMsCell}{2.00}
\newcommand{\BatchedHardCells}{101}
\newcommand{\BatchedHardCols}{996}
\newcommand{\BatchedHardDbMin}{14.8}
\newcommand{\BatchedHardIterMs}{143.3}
\newcommand{\BatchedHardMsCell}{1.42}

\newcommand{\BigAllHard}{0.302}
\newcommand{\BigAllN}{78}
\newcommand{\BigAllNo}{0.033}

\newcommand{\BigAllRel}{0.450}
\newcommand{\BigAllSoft}{0.318}

\newcommand{\BigAspinyN}{47}

\newcommand{\BigAspinyP}{0.18}

\newcommand{\BigAspinyWins}{15}

\newcommand{\BigNFbNine}{0.54--0.55}

\newcommand{\BigSpinyN}{31}

\newcommand{\BigSpinyP}{0.0012}

\newcommand{\BigSpinyWins}{3}

\newcommand{\CmpAlifGFiveEvHi}{+0.017}
\newcommand{\CmpAlifGFiveEvLo}{{-}0.013}
\newcommand{\CmpAlifGFiveEvMed}{+0.005}
\newcommand{\CmpAlifGFiveEvN}{298}
\newcommand{\CmpAlifGFiveEvP}{0.8}
\newcommand{\CmpAlifGFiveEvWins}{154}
\newcommand{\CmpAlifGFiveFHi}{+0.051}
\newcommand{\CmpAlifGFiveFLo}{+0.026}
\newcommand{\CmpAlifGFiveFMed}{+0.038}
\newcommand{\CmpAlifGFiveFN}{346}
\newcommand{\CmpAlifGFiveFP}{8.4\times10^{-13}}
\newcommand{\CmpAlifGFiveFTenHi}{+0.034}
\newcommand{\CmpAlifGFiveFTenLo}{+0.013}
\newcommand{\CmpAlifGFiveFTenMed}{+0.021}
\newcommand{\CmpAlifGFiveFTenN}{346}
\newcommand{\CmpAlifGFiveFTenP}{2.5\times10^{-11}}
\newcommand{\CmpAlifGFiveFTenWins}{223}
\newcommand{\CmpAlifGFiveFWins}{231}
\newcommand{\CmpAlifGOneEvHi}{+0.151}
\newcommand{\CmpAlifGOneEvLo}{+0.124}
\newcommand{\CmpAlifGOneEvMed}{+0.138}
\newcommand{\CmpAlifGOneEvN}{792}
\newcommand{\CmpAlifGOneEvP}{1.9\times10^{-50}}
\newcommand{\CmpAlifGOneEvWins}{644}

\newcommand{\CmpAlifGThreeEvHi}{+0.110}
\newcommand{\CmpAlifGThreeEvLo}{+0.086}
\newcommand{\CmpAlifGThreeEvMed}{+0.097}
\newcommand{\CmpAlifGThreeEvN}{792}
\newcommand{\CmpAlifGThreeEvP}{2.0\times10^{-41}}
\newcommand{\CmpAlifGThreeEvWins}{610}
\newcommand{\CmpAlifHardFHi}{+0.038}
\newcommand{\CmpAlifHardFLo}{+0.027}
\newcommand{\CmpAlifHardFMed}{+0.032}

\newcommand{\CmpHardGOneEvMed}{{-}0.185}
\newcommand{\CmpHardGOneEvN}{792}
\newcommand{\CmpHardGOneEvP}{3.5\times10^{-64}}
\newcommand{\CmpHardGOneEvWins}{226}
\newcommand{\CmpHardGOneFHi}{+0.061}
\newcommand{\CmpHardGOneFLo}{+0.045}
\newcommand{\CmpHardGOneFMed}{+0.053}
\newcommand{\CmpHardGOneFN}{925}
\newcommand{\CmpHardGOneFP}{2.3\times10^{-67}}
\newcommand{\CmpHardGOneFWins}{694}

\newcommand{\CrHigh}{7.37}
\newcommand{\CrLow}{0.63}
\newcommand{\CrRateHigh}{35}
\newcommand{\CrRateLow}{1}
\newcommand{\DbAspinyHard}{0.452}
\newcommand{\DbAspinyN}{412}
\newcommand{\DbAspinyP}{5.7\times10^{-17}}
\newcommand{\DbAspinySoft}{0.475}
\newcommand{\DbAspinySoftWins}{268}
\newcommand{\DbCells}{925}

\newcommand{\DbSparseN}{52}
\newcommand{\DbSparseP}{0.0076}

\newcommand{\DbSparseSoftWins}{36}
\newcommand{\DbSpinyHard}{0.296}
\newcommand{\DbSpinyN}{461}
\newcommand{\DbSpinyP}{2.5\times10^{-22}}
\newcommand{\DbSpinySoft}{0.323}
\newcommand{\DbSpinySoftWins}{312}

\newcommand{\EqBigDiff}{29}
\newcommand{\EqBigDiffInit}{19}
\newcommand{\EqCells}{160}
\newcommand{\EqDiffMed}{0.011}
\newcommand{\EqFScan}{0.387}
\newcommand{\EqFSerial}{0.387}
\newcommand{\EqMeanCiHi}{+0.0068}
\newcommand{\EqMeanCiLo}{{-}0.0069}
\newcommand{\EqMeanDiff}{{-}0.00004}

\newcommand{\EvOfficialPairs}{2478}
\newcommand{\EvOfficialRho}{0.80}
\newcommand{\ExactRateNine}{13}
\newcommand{\ExpThreeHalvesFirst}{8}
\newcommand{\ExpThreeHalvesL}{20}
\newcommand{\ExpThreeHalvesPieces}{5{,}157}
\newcommand{\ExpThreeHalvesQuad}{211}
\newcommand{\ExpTwoFirst}{3}
\newcommand{\FbMaxNine}{16}

\newcommand{\FireRateLong}{0.02}
\newcommand{\FireRateShort}{0.38}
\newcommand{\FitHardErrMax}{4.4\times10^{-4}}
\newcommand{\FitMsAutoMillion}{13}

\newcommand{\FitMsSerialMillion}{296}

\newcommand{\FitSameAll}{identical}
\newcommand{\FitSpeedMax}{22.3}
\newcommand{\FitSpeedMin}{12.7}
\newcommand{\FptDetErrNine}{58}
\newcommand{\FptErrHalf}{2.9--3.0}
\newcommand{\FptErrNine}{56--58}
\newcommand{\FptExactRateCpu}{13\%}
\newcommand{\FptExtFiftyErr}{18}
\newcommand{\FptExtTenErr}{13}
\newcommand{\FptHalfDetErrCpu}{1.8}
\newcommand{\FptHardRoundsHalf}{7}
\newcommand{\FptHardRoundsNine}{265}
\newcommand{\FptMsLong}{20.9}
\newcommand{\FptOscA}{57}
\newcommand{\FptOscB}{12}
\newcommand{\FptRateNine}{71}
\newcommand{\FptRoundRates}{60\%, 0.04\% and 69\%}
\newcommand{\FwdMaxNine}{5.6}
\newcommand{\FwdMaxNineN}{128}
\newcommand{\FwdMaxNineNine}{5.2}

\newcommand{\FwdMaxNineT}{65{,}536}

\newcommand{\FwdWinMaxNNine}{1{,}024}

\newcommand{\GamLeakyFirst}{3}
\newcommand{\GamLeakyPieces}{8}

\newcommand{\GamTwoFirst}{7}
\newcommand{\GlifAspinyAlifBeatsBestEv}{270}
\newcommand{\GlifAspinyAlifBeatsBestF}{300}
\newcommand{\GlifAspinyEvN}{386}
\newcommand{\GlifAspinyN}{412}
\newcommand{\GlifCellsAll}{1044}
\newcommand{\GlifCellsSpk}{925}
\newcommand{\GlifCellsSub}{346}

\newcommand{\GlifEvCells}{792}
\newcommand{\GlifEvCellsSub}{298}
\newcommand{\GlifNoSpike}{119}
\newcommand{\GlifSpinyAlifBeatsBestEv}{185}
\newcommand{\GlifSpinyAlifBeatsBestF}{290}
\newcommand{\GlifSpinyEvN}{360}
\newcommand{\GlifSpinyN}{461}
\newcommand{\GradRelSJLong}{9.5\times10^{-5}}
\newcommand{\GradRelSJShort}{7.5\times10^{-7}}
\newcommand{\GradRelScanLong}{5.8\times10^{-7}}
\newcommand{\GradRelScanShort}{1.2\times10^{-7}}
\newcommand{\InDomCells}{60}
\newcommand{\InDomChunksMin}{2{,}048}
\newcommand{\InDomGapOne}{0.02}
\newcommand{\InDomGapPos}{0.38}
\newcommand{\InDomMaxZ}{1.9}
\newcommand{\InDomRevZMean}{0.00}
\newcommand{\InDomRevZSd}{1.02}
\newcommand{\InDomZeroBound}{83}
\newcommand{\LinCompOldBig}{15.20}
\newcommand{\LinCompOldSmall}{7.62}
\newcommand{\LinCompOpRatio}{2.19}
\newcommand{\LinCompOpsPerN}{6.95}
\newcommand{\LinCompTrials}{3{,}000}
\newcommand{\LinTreeDown}{1.00}
\newcommand{\LinTreeUp}{3.50}
\newcommand{\LongCellsNine}{7}
\newcommand{\LongCellsNineNine}{7}
\newcommand{\LongFbMaxNine}{16}

\newcommand{\LongFwdLastNine}{5.5}

\newcommand{\LongFwdMaxNine}{5.7}

\newcommand{\LongMaxFlipNine}{0}

\newcommand{\LongSingleCells}{22}
\newcommand{\LongSingleMaxCpuBestNine}{75.4}
\newcommand{\LongSingleMaxCpuBestNineNine}{95.2}

\newcommand{\LongSingleSixSevenCpuFb}{1.15}
\newcommand{\LongSingleSixSevenCpuFbX}{62.7}
\newcommand{\LongSingleSixSevenCpuFwdX}{38}
\newcommand{\LongSingleSixSevenGpuFb}{6.12}
\newcommand{\LongSingleSixSevenGpuFbX}{335}
\newcommand{\LongSingleSixSevenGpuFwdX}{213}
\newcommand{\LongSingleSixSevenScanFb}{18.3}
\newcommand{\LongSingleSixSevenScanFwd}{12.0}
\newcommand{\LongSingleVFourMaxGain}{23}
\newcommand{\LongSingleVFourWins}{4}
\newcommand{\LongVFourBestNine}{0}
\newcommand{\LongVFourBestNineNine}{0}

\newcommand{\MaxOvfNineNine}{0.028}
\newcommand{\MaxPiecesNine}{4.1}
\newcommand{\MaxPiecesNineNine}{5.3}

\newcommand{\NSeedsSerial}{8}
\newcommand{\NoRepairMismatch}{0}
\newcommand{\OldBaselineBwdMax}{2.4}
\newcommand{\OldBaselineFwdMax}{2.5}
\newcommand{\OldFbMax}{31}
\newcommand{\OldFwdMax}{7.8}

\newcommand{\OneToOneAlifGFiveExactFourMed}{+0.018}
\newcommand{\OneToOneAlifGFiveExactFourN}{102}
\newcommand{\OneToOneAlifGFiveExactFourWins}{60}
\newcommand{\OneToOneAlifGFiveExactTenHi}{+0.044}
\newcommand{\OneToOneAlifGFiveExactTenLo}{+0.011}
\newcommand{\OneToOneAlifGFiveExactTenMed}{+0.019}
\newcommand{\OneToOneAlifGFiveExactTenN}{102}
\newcommand{\OneToOneAlifGFiveExactTenWins}{64}

\newcommand{\OneToOneAlifGFiveWinFourMed}{+0.018}

\newcommand{\OneToOneAlifHardExactTenHi}{+0.057}
\newcommand{\OneToOneAlifHardExactTenLo}{+0.033}
\newcommand{\OneToOneAlifHardExactTenMed}{+0.049}
\newcommand{\OneToOneAlifHardExactTenN}{137}
\newcommand{\OneToOneAlifHardExactTenWins}{117}

\newcommand{\OneToOneAlifInflTen}{0.005}

\newcommand{\OneToOneNAll}{137}
\newcommand{\OneToOneNGFive}{102}

\newcommand{\OneToOneSoftHardExactFourMed}{+0.032}

\newcommand{\OneToOneSoftHardExactTenHi}{{-}0.014}
\newcommand{\OneToOneSoftHardExactTenLo}{{-}0.035}
\newcommand{\OneToOneSoftHardExactTenMed}{{-}0.025}

\newcommand{\OneToOneSoftHardWinFourMed}{+0.032}

\newcommand{\OneToOneSoftInflTen}{0.051}
\newcommand{\OosCells}{21}
\newcommand{\OosGradRelMax}{1.8\times10^{-10}}
\newcommand{\OosLongMax}{30.7}
\newcommand{\OosLongMin}{0.99}
\newcommand{\OosRecalCells}{21}
\newcommand{\OosRecalGradMax}{0}
\newcommand{\OosRecalLongMin}{0.99}
\newcommand{\OosRecalMax}{34.1}
\newcommand{\OosRecalMin}{0.86}
\newcommand{\OosShortMax}{0.68}
\newcommand{\OosShortMin}{0.60}
\newcommand{\PicCells}{16}
\newcommand{\PicErrMax}{46}
\newcommand{\PicErrMin}{14}
\newcommand{\PicInexact}{3}
\newcommand{\PicItMax}{152}
\newcommand{\PicItMin}{48}
\newcommand{\PicSlowMax}{4121}
\newcommand{\PicSlowMin}{149}
\newcommand{\PsnMsLong}{7.4}
\newcommand{\RealAuditCells}{69}
\newcommand{\RealAuditExactFwdMs}{7.69}
\newcommand{\RealAuditExactFwdX}{0.22}
\newcommand{\RealAuditExactIterMs}{12.21}
\newcommand{\RealAuditExactIterX}{0.64}

\newcommand{\RealAuditExactItersMax}{173}
\newcommand{\RealAuditExactItersMed}{134}

\newcommand{\RealAuditExactUEq}{69}
\newcommand{\RealAuditOvfAvg}{5.6}
\newcommand{\RealAuditOvfMax}{19.0}
\newcommand{\RealAuditPcsAvg}{2.02}
\newcommand{\RealAuditQuietRZeroMs}{1.17}
\newcommand{\RealAuditQuietRZeroX}{6.17}
\newcommand{\RealAuditQuietRZeroXHi}{6.28}
\newcommand{\RealAuditQuietRZeroXLo}{5.98}
\newcommand{\RealAuditQuietSerMs}{7.47}
\newcommand{\RealAuditROneFwdMs}{0.63}
\newcommand{\RealAuditROneFwdX}{2.62}

\newcommand{\RealAuditROneMedU}{6.0\times10^{-8}}

\newcommand{\RealAuditRZeroFwdMs}{0.55}
\newcommand{\RealAuditRZeroFwdX}{3.00}
\newcommand{\RealAuditRZeroIterMs}{4.62}
\newcommand{\RealAuditRZeroIterX}{1.66}
\newcommand{\RealAuditRZeroIterXHi}{1.75}
\newcommand{\RealAuditRZeroIterXLo}{1.61}

\newcommand{\RealAuditRZeroMaxGrad}{3.1\times10^{-6}}
\newcommand{\RealAuditRZeroMaxU}{4.3\times10^{-7}}
\newcommand{\RealAuditRZeroMedGrad}{7.7\times10^{-8}}
\newcommand{\RealAuditRZeroMedU}{2.4\times10^{-7}}
\newcommand{\RealAuditRZeroSpkEq}{69}

\newcommand{\RealAuditSerFwdMs}{1.65}
\newcommand{\RealAuditSerIterMs}{7.52}

\newcommand{\RealCells}{39}
\newcommand{\RealOvfAvg}{6.7}

\newcommand{\RealPcsAvg}{2.21}

\newcommand{\RelExceedCells}{69}
\newcommand{\RelExceedHard}{11}
\newcommand{\RelExceedSoft}{18}
\newcommand{\RepairRoundsLong}{23--35}
\newcommand{\RepairRoundsShort}{4--6}
\newcommand{\RevConfigs}{9}
\newcommand{\RevLmax}{12}

\newcommand{\SJMaxSpeedup}{132}
\newcommand{\SJvsSerialSmall}{5.3--9.1}
\newcommand{\ScanErrAll}{0}
\newcommand{\ScanFlatHigh}{0.29}
\newcommand{\ScanFlatLow}{0.25}
\newcommand{\ScanMsLong}{2.8}
\newcommand{\ShdAutoMax}{1.8}
\newcommand{\ShdAutoMin}{1.00}
\newcommand{\SoftAllenCells}{9}
\newcommand{\SoftAllenDiverged}{3}
\newcommand{\SoftAllenFOneDiff}{0.000}
\newcommand{\SoftAllenMsScan}{3}
\newcommand{\SoftAllenMsSerial}{6}
\newcommand{\SoftAllenParamDiff}{5.1\times10^{-5}}
\newcommand{\SoftAllenSpeed}{2.4}
\newcommand{\SoftAllenSpeedMax}{2.8}
\newcommand{\SoftAllenSpeedMin}{2.1}
\newcommand{\SoftAllenTested}{12}
\newcommand{\SoftMax}{2.6}
\newcommand{\SoftMaxBeta}{0.95}
\newcommand{\SoftMaxFlip}{3.0\times10^{-7}}
\newcommand{\SoftMaxN}{4}
\newcommand{\SoftMaxT}{262{,}144}
\newcommand{\SoftSerMsLong}{3.2}
\newcommand{\SpikeMisSJLong}{3.0\times10^{-6}}

\newcommand{\SpikesEqScanLong}{all}
\newcommand{\SpikesEqScanShort}{all}
\newcommand{\SscAccSJ}{65.0\pm0.4}
\newcommand{\SscAccScan}{64.9\pm0.2}
\newcommand{\SscAccSerial}{64.9\pm0.3}
\newcommand{\SscDiff}{+0.0}
\newcommand{\SscGradRelSJ}{1.9\times10^{-4}}
\newcommand{\SscGradRelScan}{3.8\times10^{-8}}

\newcommand{\SscSpikesEqScan}{all}
\newcommand{\TpGain}{2.4}
\newcommand{\TpScanS}{29}
\newcommand{\TpScanW}{16}
\newcommand{\TpSerialS}{70}

\newcommand{\TypExactCases}{300}

\newcommand{\TypLaws}{5}
\newcommand{\TypLmax}{4{,}096}

\newcommand{\TypSkewMaxDiff}{0.57}
\newcommand{\TypZMean}{-0.03}
\newcommand{\TypZN}{45}
\newcommand{\TypZSd}{0.94}
\newcommand{\WinCtrlCells}{69}
\newcommand{\WinCtrlChunks}{60}
\newcommand{\WinCtrlLateActExMs}{0.50}

\newcommand{\WinCtrlLateActRate}{17.6}
\newcommand{\WinCtrlLateActRepMax}{2}
\newcommand{\WinCtrlLateActRepMed}{1}

\newcommand{\WinCtrlLateSilExMs}{3.22}
\newcommand{\WinCtrlLateSilExRatio}{6.4}
\newcommand{\WinCtrlLateSilGtAct}{69}
\newcommand{\WinCtrlLateSilRepMax}{59}
\newcommand{\WinCtrlLateSilRepMed}{58}
\newcommand{\WinCtrlLateSilRepMin}{56}
\newcommand{\WinCtrlMidActExMs}{0.27}

\newcommand{\WinCtrlMidSilExRatio}{11.9}

\newcommand{\WinCtrlSteps}{15{,}360}

%% file: authorinfo.tex
\newcommand{\AUTHORNAME}{Dekun Yang}
\newcommand{\AFFILIATION}{Zhejiang University, Hangzhou, China}
\newcommand{\AUTHOREMAIL}{pauliyangwork@gmail.com}
\newcommand{\CODEURL}{https://github.com/cheshireyang/hard-resets-compose}
\newcommand{\CODEAVAIL}{Code, raw results and the scripts that regenerate every number and figure in this paper are available at \url{\CODEURL}. The repository contains the exact rational-arithmetic reference, the PyTorch prototype, the Triton kernels, all experiment scripts and the raw JSON results.}

%% file: tab_resets.tex
\begin{tabular}{lrrrrrrr}
\toprule
reset rule & $L=2$ & $L=3$ & $L=4$ & $L=5$ & $L=6$ & $L=7$ & $L=8$\\
\midrule
constant, $r=0$ & 3 & 4 & 5 & 6 & 7 & 8 & 7\\
soft, $r(v)=v-1$ & 4 & 7 & 11 & 16 & 21 & 28 & 35\\
proportional, $r(v)=v/2$, $I_t\ge0$ & 4 & 7 & 11 & 16 & 21 & 29 & 29\\
proportional, $r(v)=v/2$, any $I_t$ & 4 & 7 & 11 & 14 & 19 & 22 & 23\\
affine, $r(v)=(v-1)/2$ & 4 & 7 & 11 & 16 & 21 & 25 & 31\\
decreasing, $r(v)=-v/2$ (hill-climbing) & 4 & 7 & 10 & 14 & 18 & 25 & 26\\
reflecting, $r(v)=2-v$ (construction) & 4 & 8 & 16 & 32 & 64 & 128 & 256\\
decreasing, $r(v)=-v/2$ (construction) & 4 & 8 & 16 & 32 & 64 & 128 & 256\\
\midrule
$L+1$ & 3 & 4 & 5 & 6 & 7 & 8 & 9\\
$1+L(L+1)/2$ & 4 & 7 & 11 & 16 & 22 & 29 & 37\\
$2^L$ & 4 & 8 & 16 & 32 & 64 & 128 & 256\\
\bottomrule
\end{tabular}

%% file: tab_auto.tex
\begin{tabular}{rrlrrr}
\toprule
$N$ & $T$ & auto choice (fwd/bwd) & serial (ms) & scan $\times$ & auto $\times$\\
\midrule
128 & 1{,}024 & serial/scan & 0.29 & 0.94 & 1.33\\
128 & 4{,}096 & serial/scan & 0.56 & 1.83 & 2.64\\
128 & 16{,}384 & scan/scan & 2.05 & 6.25 & 6.69\\
128 & 65{,}536 & scan/scan & 9.64 & 13.45 & 13.47\\
1{,}024 & 1{,}024 & serial/scan & 0.24 & 0.79 & 1.11\\
1{,}024 & 4{,}096 & serial/scan & 0.62 & 1.80 & 2.43\\
1{,}024 & 16{,}384 & scan/scan & 2.60 & 2.39 & 2.40\\
1{,}024 & 65{,}536 & scan/scan & 10.53 & 2.25 & 2.26\\
8{,}192 & 1{,}024 & serial/serial & 0.31 & 0.66 & 1.00\\
8{,}192 & 4{,}096 & serial/serial & 1.41 & 0.65 & 1.00\\
8{,}192 & 16{,}384 & serial/serial & 5.69 & 0.65 & 1.00\\
32{,}768 & 1{,}024 & serial/serial & 1.36 & 0.63 & 1.00\\
32{,}768 & 4{,}096 & serial/serial & 5.47 & 0.63 & 1.00\\
131{,}072 & 1{,}024 & serial/serial & 5.51 & 0.63 & 1.00\\
\bottomrule
\end{tabular}

%% file: tab_long_single.tex
\begin{tabular}{rrrrrrrrr}
\toprule
$N$ & $T$ & GPU ser. & CPU C & scan fwd & scan f+b & vs GPU & vs CPU & v4/v3\\
 & & (f+b ms) & (f+b ms) & (ms) & (ms) & (f+b $\times$) & (f+b $\times$) & (fwd)\\
\midrule
1 & $2^{20}$ & 57.4 & 13.4 & 0.57 & 0.78 & 74$\times$ & 17.2$\times$ & 1.25\\
1 & $2^{22}$ & 286.8 & 61.7 & 1.21 & 1.76 & 163$\times$ & 35.1$\times$ & 1.29\\
1 & $2^{24}$ & 1{,}531.2 & 287.3 & 3.12 & 5.01 & 306$\times$ & 57.4$\times$ & 1.73\\
1 & $2^{26}$ & 6{,}115.5 & 1{,}145.5 & 12.02 & 18.28 & 335$\times$ & 62.7$\times$ & 1.92\\
4 & $2^{20}$ & 55.4 & 24.2 & 0.70 & 0.97 & 57$\times$ & 24.9$\times$ & 0.78\\
4 & $2^{22}$ & 248.9 & 129.4 & 2.08 & 2.88 & 86$\times$ & 44.9$\times$ & 0.95\\
4 & $2^{24}$ & 1{,}001.1 & 544.1 & 6.68 & 9.92 & 101$\times$ & 54.8$\times$ & 1.47\\
4 & $2^{26}$ & 4{,}006.4 & 2{,}223.3 & 25.15 & 37.04 & 108$\times$ & 60.0$\times$ & 1.67\\
16 & $2^{20}$ & 237.8 & 103.6 & 1.05 & 1.76 & 135$\times$ & 58.7$\times$ & 0.77\\
16 & $2^{22}$ & 950.1 & 419.7 & 3.85 & 5.99 & 159$\times$ & 70.0$\times$ & 1.32\\
16 & $2^{24}$ & 3{,}812.8 & 1{,}654.7 & 12.39 & 21.96 & 174$\times$ & 75.4$\times$ & 1.66\\
\bottomrule
\end{tabular}

%% file: tab_real_exact_e2e.tex
\begin{tabular}{lrrrrrrr}
\toprule
mode & spikes exact & $u$ bit-exact & med.\ $\max|\Delta u|$ & med.\ rel.\ $\Delta g$ & repair rounds & fwd (ms) & e2e iter (ms)$^\dagger$\\
\midrule
serial (tuned) & 69/69 & 69/69 & 0 & 0 & -- & 1.65 (1.0$\times$) & 7.52 [7.47]\\
scan, no repair & 69/69 & 0/69 & $2.4\times10^{-7}$ & $7.7\times10^{-8}$ & 0 & 0.55 (3.0$\times$) & 4.62 (1.66$\times$) [1.17, 6.17$\times$]\\
scan, 1 repair & 69/69 & 0/69 & $6.0\times10^{-8}$ & $7.0\times10^{-8}$ & 1 & 0.63 (2.6$\times$) & 6.00 (1.28$\times$)\\
scan, 2 repairs & 69/69 & 0/69 & $6.0\times10^{-8}$ & $7.0\times10^{-8}$ & 2 & 0.67 (2.5$\times$) & 6.59 (1.20$\times$)\\
scan, bit-exact $u$ & 69/69 & 69/69 & 0 & $1.9\times10^{-9}$ & 134 (max 173) & 7.69 (0.22$\times$) & 12.21 (0.64$\times$)\\
\bottomrule
\end{tabular}

%% file: tab_active_silent.tex
\begin{tabular}{lrrrrrr}
\toprule
equal-length window (60 chunks, 3.07\,s) & med.\ rate & flips ($r=0$) & repair rounds & serial & scan ($r=0$) & scan (exact $u$)\\
\midrule
active, subthreshold $[195,255)$ & 0.0\,Hz & 0 (69/69) & 1 (1--2) & 0.21 & 0.18 & 0.27\\
active, firing $[351,411)$ & 17.6\,Hz & 0 (69/69) & 1 (1--2) & 0.21 & 0.41 & 0.50\\
silent pause $[255,315)$ & 0.0\,Hz & 0 (69/69) & 58 (56--59) & 0.21 & 0.17 & 3.22\\
silent tail $[411,471)$ & 0.0\,Hz & 0 (69/69) & 58 (56--59) & 0.21 & 0.17 & 3.22\\
\bottomrule
\end{tabular}

%% file: tab_soft.tex
\begin{tabular}{rrrrrrr}
\toprule
$\beta$ & $N$ & $T$ & serial (ms) & soft scan (ms) & speedup & pieces\\
\midrule
0.95 & 4 & 16{,}384 & 0.22 & 0.32 & 0.70$\times$ & 10.8\\
0.95 & 4 & 65{,}536 & 0.83 & 0.61 & 1.36$\times$ & 11.0\\
0.95 & 4 & 262{,}144 & 3.24 & 1.24 & 2.60$\times$ & 11.2\\
0.95 & 128 & 16{,}384 & 0.34 & 0.63 & 0.54$\times$ & 11.1\\
0.95 & 128 & 65{,}536 & 1.34 & 2.20 & 0.61$\times$ & 11.1\\
0.95 & 128 & 262{,}144 & 8.42 & 9.10 & 0.93$\times$ & 11.1\\
0.95 & 1{,}024 & 16{,}384 & 0.57 & 3.57 & 0.16$\times$ & 11.0\\
0.95 & 1{,}024 & 65{,}536 & 2.22 & 13.84 & 0.16$\times$ & 11.1\\
0.95 & 1{,}024 & 262{,}144 & 8.82 & 52.79 & 0.17$\times$ & 11.1\\
0.95 & 8{,}192 & 16{,}384 & 1.14 & 17.67 & 0.06$\times$ & 10.3\\
0.97 & 4 & 16{,}384 & 0.22 & 0.38 & 0.58$\times$ & 16.0\\
0.97 & 4 & 65{,}536 & 0.82 & 1.01 & 0.82$\times$ & 17.8\\
0.97 & 4 & 262{,}144 & 3.24 & 2.98 & 1.09$\times$ & 18.2\\
0.97 & 128 & 16{,}384 & 0.34 & 1.07 & 0.31$\times$ & 15.9\\
0.97 & 128 & 65{,}536 & 1.34 & 3.80 & 0.35$\times$ & 15.9\\
0.97 & 128 & 262{,}144 & 8.54 & 21.67 & 0.39$\times$ & 15.9\\
0.97 & 1{,}024 & 16{,}384 & 0.57 & 4.16 & 0.14$\times$ & 15.8\\
0.97 & 1{,}024 & 65{,}536 & 2.22 & 16.72 & 0.13$\times$ & 15.9\\
0.97 & 1{,}024 & 262{,}144 & 8.89 & 66.63 & 0.13$\times$ & 15.9\\
0.97 & 8{,}192 & 16{,}384 & 1.14 & 18.32 & 0.06$\times$ & 14.3\\
\bottomrule
\end{tabular}

%% file: tab_picard.tex
\begin{tabular}{rrrrrrrr}
\toprule
$N$ & $T$ & rate & iterations & error after 3 & Picard (ms) & serial (ms) & scan (ms)\\
\midrule
128 & 1{,}024 & 0.049 & 48 & 14\% & 17 & 0.05 & 0.11\\
128 & 1{,}024 & 0.107 & 77 & 44\% & 27 & 0.04 & 0.11\\
128 & 4{,}096 & 0.050 & 48 & 14\% & 20 & 0.10 & 0.11\\
128 & 4{,}096 & 0.108 & 88 & 45\% & 37 & 0.10 & 0.11\\
128 & 16{,}384 & 0.050 & 51 & 15\% & 25 & 0.34 & 0.17\\
128 & 16{,}384 & 0.108 & 136 & 46\% & 66 & 0.34 & 0.16\\
128 & 65{,}536 & 0.050 & 62 & 15\% & 227 & 1.52 & 0.30\\
128 & 65{,}536 & 0.108 & 150 & 46\% & 552 & 1.52 & 0.30\\
1{,}024 & 1{,}024 & 0.050 & 50 & 14\% & 18 & 0.04 & 0.10\\
1{,}024 & 1{,}024 & 0.108 & 103 & 45\% & 37 & 0.04 & 0.10\\
1{,}024 & 4{,}096 & 0.050 & 61 & 15\% & 46 & 0.11 & 0.13\\
1{,}024 & 4{,}096 & 0.108 & 131 & 46\% & 100 & 0.11 & 0.13\\
1{,}024 & 16{,}384 & 0.050 & 61$^*$ & 15\% & 556 & 0.41 & 0.42\\
1{,}024 & 16{,}384 & 0.108 & 139 & 46\% & 1264 & 0.41 & 0.40\\
1{,}024 & 65{,}536 & 0.050 & 74$^*$ & 15\% & 3364 & 1.61 & 1.68\\
1{,}024 & 65{,}536 & 0.108 & 152$^*$ & 46\% & 6909 & 1.60 & 1.68\\
\bottomrule
\end{tabular}

%% file: tab_fpt.tex
\begin{tabular}{rrrrrrrrr}
\toprule
$\lambda$ & $N$ & $T$ & soft scan & soft serial & FPT & PSN & FPT spikes wrong & scan spikes wrong\\
\midrule
0.5 & 128 & 1{,}024 & 0.54 & 0.29 & 0.46 & 0.18 & 2.9\% & 0.0\%\\
0.5 & 128 & 4{,}096 & 0.86 & 0.50 & 0.54 & 0.23 & 3.0\% & 0.0\%\\
0.5 & 128 & 16{,}384 & 1.86 & 1.48 & 5.55 & 1.86 & 3.0\% & 0.0\%\\
0.5 & 128 & 32{,}768 & 2.78 & 3.22 & 20.77 & 7.25 & 3.0\% & 0.0\%\\
0.5 & 1{,}024 & 1{,}024 & 0.75 & 0.35 & 0.43 & 0.19 & 3.0\% & 0.0\%\\
0.5 & 1{,}024 & 4{,}096 & 2.48 & 0.56 & 2.98 & 0.98 & 3.0\% & 0.0\%\\
0.5 & 1{,}024 & 16{,}384 & 11.48 & 2.50 & 43.21 & 14.28 & 3.0\% & 0.0\%\\
0.5 & 1{,}024 & 32{,}768 & 23.48 & 5.16 & 166.61 & 55.08 & 3.0\% & 0.0\%\\
0.9 & 128 & 1{,}024 & 0.50 & 0.28 & 0.43 & 0.23 & 56.4\% & 0.0\%\\
0.9 & 128 & 4{,}096 & 0.85 & 0.48 & 0.53 & 0.26 & 57.5\% & 0.0\%\\
0.9 & 128 & 16{,}384 & 1.87 & 1.48 & 5.60 & 1.87 & 57.8\% & 0.0\%\\
0.9 & 128 & 32{,}768 & 2.79 & 3.18 & 20.94 & 7.37 & 57.9\% & 0.0\%\\
0.9 & 1{,}024 & 1{,}024 & 0.77 & 0.27 & 0.45 & 0.19 & 57.1\% & 0.0\%\\
0.9 & 1{,}024 & 4{,}096 & 2.49 & 0.56 & 3.03 & 1.00 & 57.7\% & 0.0\%\\
0.9 & 1{,}024 & 16{,}384 & 11.54 & 2.50 & 43.64 & 14.41 & 57.8\% & 0.0\%\\
0.9 & 1{,}024 & 32{,}768 & 23.53 & 5.17 & 167.32 & 55.33 & 57.8\% & 0.0\%\\
\bottomrule
\end{tabular}

%% file: tab_chunkrestart.tex
\begin{tabular}{rrrrr}
\toprule
$N$ & rate & chunk restart (ms) & serial (ms) & map scan (ms)\\
\midrule
128 & 1.3\% & 0.63 & 1.53 & 0.29\\
128 & 5.0\% & 1.20 & 1.40 & 0.29\\
128 & 10.8\% & 2.37 & 1.51 & 0.28\\
128 & 21.0\% & 4.50 & 1.52 & 0.26\\
128 & 34.5\% & 7.37 & 1.52 & 0.25\\
1{,}024 & 1.3\% & 1.89 & 1.60 & 1.59\\
1{,}024 & 5.0\% & 1.99 & 1.62 & 1.49\\
1{,}024 & 10.8\% & 2.82 & 1.61 & 1.49\\
1{,}024 & 21.0\% & 5.10 & 1.61 & 1.44\\
1{,}024 & 34.5\% & 8.42 & 1.60 & 1.42\\
\bottomrule
\end{tabular}

%% file: tab_alif_speed.tex
\begin{tabular}{lrrrrrr}
\toprule
$(\beta,\rho,q)$ & \multicolumn{3}{c}{forward $\times$} & mispredicted & \multicolumn{2}{c}{fwd+bwd $\times$}\\
 & $N=16$ & $N=128$ & $N=1{,}024$ & chunks & $N=16$ & $N=128$\\
\midrule
0.95, 0.995, 0.9 & 2.1--6.1 & 1.4--2.3 & 0.3 & 4--23\% & 5.4--19.6 & 4.4--6.2\\
0.99, 0.96, 0.2 & 3.4--8.3 & 2.0--2.6 & 0.3--0.4 & 0--8\% & 7.9--23.8 & 5.7--6.7\\
0.9, 0.95, 0.5 & 3.8--7.9 & 2.1--2.6 & 0.3--0.4 & 1--7\% & 8.6--23.2 & 5.9--6.7\\
0.99, 0.99, 0.25 & 1.8--7.2 & 1.4--2.4 & 0.3 & 2--35\% & 4.8--21.8 & 4.3--6.5\\
\bottomrule
\end{tabular}

%% file: tab_fit_synth.tex
\begin{tabular}{lrrrr}
\toprule
fitted model & $\beta$ err. & gain err. & bias err. & held-out F1\\
\midrule
hard reset (exact) & 0.002\% & 0.021\% & 0.044\% & 1.000\\
soft reset & 0.62\% & 31\% & 62\% & 0.983\\
no reset & 44\% & 100\% & 1059\% & 0.804--0.903\\
\bottomrule
\end{tabular}

%% file: tab_allen_summary.tex
\begin{tabular}{lrrrrrrr}
\toprule
cells & $n$ & reliability & hard & soft & no reset & hard $>$ soft & Wilcoxon $p$\\
\midrule
all & 78 & 0.450 & 0.302 & 0.318 & 0.033 & 18/78 & 0.0027\\
spiny & 31 & 0.284 & 0.201 & 0.227 & 0.023 & 3/31 & 0.0012\\
aspiny / sparsely spiny & 47 & 0.560 & 0.369 & 0.378 & 0.041 & 15/47 & 0.18\\
\bottomrule
\end{tabular}

%% file: tab_glif.tex
\begin{tabular}{lrrrrrr}
\toprule
 & \multicolumn{3}{c}{all cells with GLIF 1, 3 ($n=925$; EV: 792)} & \multicolumn{3}{c}{paired with GLIF 2, 4, 5 ($n=346$; EV: 298)}\\
model & F1$_{4}$ & F1$_{10}$ & EV ratio & F1$_{4}$ & F1$_{10}$ & EV ratio\\
\midrule
LIF, hard reset (ours) & 0.33 & 0.57 & 0.39 & 0.33 & 0.57 & 0.40\\
LIF, soft reset (ours) & 0.36 & 0.57 & 0.04 & 0.37 & 0.58 & 0.11\\
ALIF (ours) & 0.36 & 0.61 & 0.81 & 0.36 & 0.61 & 0.79\\
\midrule
GLIF 1 (Allen) & 0.27 & 0.52 & 0.61 & 0.27 & 0.53 & 0.60\\
GLIF 2 (Allen) & -- & -- & -- & 0.32 & 0.55 & 0.55\\
GLIF 3 (Allen) & 0.26 & 0.50 & 0.68 & 0.26 & 0.50 & 0.67\\
GLIF 4 (Allen) & -- & -- & -- & 0.30 & 0.56 & 0.74\\
GLIF 5 (Allen) & -- & -- & -- & 0.32 & 0.58 & 0.80\\
\bottomrule
\end{tabular}

%% file: tab_indomain.tex
\begin{tabular}{llrrrrrrr}
\toprule
 & & & \multicolumn{2}{c}{$L=16$} & \multicolumn{2}{c}{$L=256$} & \multicolumn{2}{c}{$L=4096$}\\
\cmidrule(lr){4-5}\cmidrule(lr){6-7}\cmidrule(lr){8-9}
$\beta$ & $\mu$ & $\bar w$ & meas. & bound & meas. & bound & meas. & bound\\
\midrule
0.9 & 0.15 & 1.1 & 3.44 & 3.82 & 3.48 & 3.82 & 3.44 & 3.75\\
0.9 & 0 & 1.4 & 2.45 & 2.83 & 2.58 & 2.82 & 2.53 & 2.76\\
0.9 & -0.1 & 2.3 & 2.19 & 2.45 & 2.28 & 2.44 & 2.21 & 2.33\\
0.99 & 0.15 & 1.2 & 4.54 & 4.76 & 4.68 & 4.75 & 4.59 & 4.62\\
0.99 & 0 & 2.6 & 4.14 & 9.78 & 7.48 & 9.70 & 6.77 & 8.44\\
0.99 & -0.1 & 10.9 & 3.01 & 4.15 & 3.98 & 4.11 & 3.51 & 3.74\\
0.999 & 0.15 & 1.2 & 4.66 & 4.83 & 4.83 & 4.83 & 4.74 & 4.68\\
0.999 & 0 & 6.0 & 4.50 & 26.87 & 13.56 & 26.59 & 16.25 & 21.80\\
0.999 & -0.1 & 94.1 & 3.08 & 3.97 & 3.95 & 3.96 & 3.75 & 3.61\\
1 & 0.15 & 1.2 & 4.67 & 4.85 & 4.84 & 4.84 & 4.73 & 4.76\\
1 & 0 & 21.7 & 4.58 & 104.11 & 16.40 & 102.91 & 38.52 & 83.07\\
1 & -0.1 & 810.1 & 3.09 & 3.96 & 3.95 & 3.96 & 3.55 & 3.62\\
\bottomrule
\end{tabular}

%% file: tab_e1.tex
\begin{tabular}{rrrrrrr}
\toprule
$\beta$ & $\mu$ & $L$ & hard mean (max) & bound & soft mean (max) & bound\\
\midrule
0.5 & 0.05 & 8 & 2.1 (3) & 9 & 9.3 (11) & 37\\
0.5 & 0.05 & 32 & 2.2 (4) & 33 & 36.7 (47) & 529\\
0.5 & 0.3 & 8 & 2.7 (5) & 9 & 12.5 (20) & 37\\
0.5 & 0.3 & 32 & 2.8 (5) & 33 & 48.5 (58) & 529\\
0.9 & 0.05 & 8 & 3.7 (6) & 9 & 16.5 (29) & 37\\
0.9 & 0.05 & 32 & 4.8 (11) & 33 & 85.2 (198) & 529\\
0.9 & 0.3 & 8 & 5.8 (7) & 9 & 25.8 (32) & 37\\
0.9 & 0.3 & 32 & 9.8 (18) & 33 & 196.6 (286) & 529\\
0.99 & 0.05 & 8 & 4.7 (9) & 9 & 22.4 (37) & 37\\
0.99 & 0.05 & 32 & 8.0 (11) & 33 & 165.5 (314) & 529\\
0.99 & 0.3 & 8 & 6.0 (8) & 9 & 28.4 (37) & 37\\
0.99 & 0.3 & 32 & 11.9 (19) & 33 & 377.1 (435) & 529\\
\bottomrule
\end{tabular}

%% file: tab_stress.tex
\begin{tabular}{rrrrr}
\toprule
$\beta$ & $\varepsilon$ & flips scan32 vs serial32 & flips serial32 vs serial64 & repair rounds\\
\midrule
0.9 & $10^{-5}$ & 0 & 0.23\% & 0\\
0.9 & $10^{-6}$ & 0 & 2.12\% & 0\\
0.9 & $10^{-7}$ & 0 & 14.56\% & 0\\
0.99 & $10^{-5}$ & 0 & 0.26\% & 0\\
0.99 & $10^{-6}$ & 0 & 2.49\% & 0\\
0.99 & $10^{-7}$ & 0 & 15.89\% & 0\\
\bottomrule
\end{tabular}

%% file: tab_alif.tex
\begin{tabular}{lrrrrr}
\toprule
model & $L=4$ & $L=8$ & $L=16$ & $L=32$ & $L=64$\\
\midrule
LIF & 2.6 (4) & 5.0 (6) & 5.0 (7) & 5.4 (8) & 7.0 (9)\\
ALIF $q=$0.5 & 3.6 (5) & 4.4 (6) & 7.0 (10) & 12.6 (18) & 15.4 (28)\\
ALIF $q=$1.0 & 2.4 (4) & 4.8 (8) & 11.8 (15) & 13.4 (21) & 22.0 (33)\\
\bottomrule
\end{tabular}

%% file: tab_1to1_f1.tex
\begin{tabular}{lrrrr}
\toprule
 & \multicolumn{2}{c}{$\pm 4$\,ms F1 ($n=102$ paired)} & \multicolumn{2}{c}{$\pm 10$\,ms F1 ($n=102$ paired)}\\
model & window & exact 1-to-1 & window & exact 1-to-1\\
\midrule
LIF, hard reset (ours) & 0.337 & 0.337 & 0.595 & 0.571\\
LIF, soft reset (ours) & 0.385 & 0.385 & 0.604 & 0.541\\
ALIF (ours) & 0.373 & 0.373 & 0.624 & 0.615\\
\midrule
GLIF 1 (Allen) & 0.302 & 0.302 & 0.567 & 0.550\\
GLIF 2 (Allen) & 0.326 & 0.326 & 0.596 & 0.555\\
GLIF 3 (Allen) & 0.288 & 0.288 & 0.534 & 0.532\\
GLIF 4 (Allen) & 0.349 & 0.348 & 0.590 & 0.590\\
GLIF 5 (Allen) & 0.353 & 0.353 & 0.632 & 0.623\\
\bottomrule
\end{tabular}

%% file: tab_allen_cells1.tex
\begin{tabular}{llrrrrr}
\toprule
cell & type & rate (Hz) & reliability & hard & soft & no reset\\
\midrule
323501938 & aspiny & 0.0 & 0.00 & 0.000 & 0.000 & 0.000\\
324266189 & sparsely spiny & 2.1 & 0.34 & 0.335 & 0.316 & 0.079\\
328549885 & aspiny & 0.9 & 0.20 & 0.167 & 0.190 & 0.000\\
476100382 & aspiny & 1.6 & 0.80 & 0.449 & 0.484 & 0.089\\
477490421 & aspiny & 20.6 & 0.98 & 0.927 & 0.928 & 0.177\\
478111731 & aspiny & 0.9 & 0.39 & 0.224 & 0.293 & 0.000\\
482764620 & aspiny & 0.8 & 0.34 & 0.316 & 0.297 & 0.000\\
484457747 & aspiny & 3.0 & 0.64 & 0.453 & 0.486 & 0.046\\
488681087 & aspiny & 1.7 & 0.23 & 0.451 & 0.461 & 0.059\\
491026389 & aspiny & 2.1 & 0.71 & 0.488 & 0.475 & 0.070\\
517345160 & sparsely spiny & 0.0 & 0.00 & 0.000 & 0.000 & 0.000\\
518750800 & aspiny & 6.9 & 0.89 & 0.604 & 0.667 & 0.000\\
519220630 & aspiny & 2.5 & 0.72 & 0.582 & 0.531 & 0.047\\
522723828 & sparsely spiny & 1.2 & 0.09 & 0.130 & 0.124 & 0.059\\
527464013 & aspiny & 6.6 & 0.78 & 0.407 & 0.542 & 0.000\\
553219924 & aspiny & 4.7 & 0.76 & 0.525 & 0.406 & 0.074\\
553561593 & aspiny & 2.8 & 0.43 & 0.311 & 0.330 & 0.069\\
555079011 & sparsely spiny & 1.2 & 0.57 & 0.283 & 0.290 & 0.000\\
555263276 & sparsely spiny & 0.6 & 0.44 & 0.473 & 0.500 & 0.000\\
556968207 & aspiny & 3.9 & 0.76 & 0.433 & 0.500 & 0.034\\
557261437 & sparsely spiny & 2.8 & 0.72 & 0.473 & 0.493 & 0.103\\
560686477 & aspiny & 7.6 & 0.87 & 0.538 & 0.553 & 0.000\\
560814288 & aspiny & 2.9 & 0.36 & 0.277 & 0.244 & 0.059\\
560889670 & aspiny & 1.6 & 0.72 & 0.440 & 0.368 & 0.045\\
561552455 & aspiny & 1.9 & 0.62 & 0.467 & 0.491 & 0.000\\
562003142 & aspiny & 4.2 & 0.83 & 0.429 & 0.502 & 0.038\\
562062132 & aspiny & 1.7 & 0.70 & 0.498 & 0.444 & 0.000\\
563535101 & aspiny & 2.6 & 0.77 & 0.350 & 0.281 & 0.004\\
564438523 & aspiny & 1.7 & 0.11 & 0.153 & 0.173 & 0.050\\
564692405 & aspiny & 1.8 & 0.29 & 0.276 & 0.306 & 0.041\\
565888394 & sparsely spiny & 2.4 & 0.76 & 0.494 & 0.510 & 0.081\\
566671538 & aspiny & 2.5 & 0.71 & 0.421 & 0.430 & 0.012\\
570010469 & aspiny & 0.8 & 0.22 & 0.270 & 0.305 & 0.000\\
570459682 & aspiny & 1.1 & 0.44 & 0.275 & 0.248 & 0.020\\
572416871 & aspiny & 1.1 & 0.53 & 0.172 & 0.186 & 0.098\\
574968354 & aspiny & 3.3 & 0.49 & 0.275 & 0.335 & 0.048\\
578517952 & aspiny & 0.6 & 0.65 & 0.086 & 0.269 & 0.000\\
580212997 & aspiny & 0.9 & 0.54 & 0.297 & 0.315 & 0.000\\
582613001 & sparsely spiny & 1.1 & 0.52 & 0.297 & 0.284 & 0.070\\
582644266 & aspiny & 2.5 & 0.65 & 0.445 & 0.380 & 0.034\\
\bottomrule
\end{tabular}

%% file: tab_allen_cells2.tex
\begin{tabular}{llrrrrr}
\toprule
cell & type & rate (Hz) & reliability & hard & soft & no reset\\
\midrule
582644380 & sparsely spiny & 2.8 & 0.69 & 0.370 & 0.345 & 0.060\\
582778095 & aspiny & 2.7 & 0.63 & 0.463 & 0.396 & 0.123\\
584231995 & sparsely spiny & 3.4 & 0.35 & 0.232 & 0.246 & 0.039\\
585944237 & aspiny & 2.6 & 0.77 & 0.487 & 0.490 & 0.000\\
593448793 & aspiny & 2.0 & 0.66 & 0.398 & 0.408 & 0.057\\
594047832 & sparsely spiny & 3.3 & 0.84 & 0.387 & 0.397 & 0.020\\
596619013 & aspiny & 1.5 & 0.78 & 0.520 & 0.532 & 0.107\\
476451456 & spiny & 0.7 & 0.27 & 0.267 & 0.280 & 0.000\\
479728896 & spiny & 1.3 & 0.29 & 0.225 & 0.237 & 0.083\\
480798873 & spiny & 0.0 & 0.00 & 0.000 & 0.000 & 0.000\\
482652174 & spiny & 1.0 & 0.22 & 0.204 & 0.244 & 0.000\\
485574721 & spiny & 2.4 & 0.14 & 0.221 & 0.268 & 0.050\\
485932822 & spiny & 0.0 & 0.00 & 0.000 & 0.000 & 0.000\\
486264574 & spiny & 0.0 & 0.00 & 0.000 & 0.000 & 0.000\\
486472847 & spiny & 1.2 & 0.45 & 0.317 & 0.381 & 0.000\\
487663469 & spiny & 4.3 & 0.40 & 0.287 & 0.337 & 0.137\\
488501165 & spiny & 2.4 & 0.36 & 0.350 & 0.357 & 0.059\\
490779678 & spiny & 2.2 & 0.25 & 0.279 & 0.279 & 0.000\\
500894271 & spiny & 2.6 & 0.58 & 0.330 & 0.362 & 0.044\\
501850666 & spiny & 0.6 & 0.06 & 0.079 & 0.079 & 0.000\\
501891177 & spiny & 2.1 & 0.17 & 0.195 & 0.196 & 0.016\\
502665074 & spiny & 1.3 & 0.26 & 0.332 & 0.408 & 0.000\\
505795846 & spiny & 0.0 & 0.00 & 0.000 & 0.000 & 0.000\\
506133241 & spiny & 0.0 & 0.00 & 0.000 & 0.000 & 0.000\\
507101551 & spiny & 0.0 & 0.00 & 0.000 & 0.000 & 0.000\\
510114363 & spiny & 3.9 & 0.79 & 0.366 & 0.384 & 0.056\\
513510227 & spiny & 2.6 & 0.74 & 0.348 & 0.450 & 0.060\\
513593674 & spiny & 1.8 & 0.73 & 0.514 & 0.479 & 0.000\\
515511110 & spiny & 0.0 & 0.00 & 0.000 & 0.000 & 0.000\\
554454458 & spiny & 1.7 & 0.67 & 0.366 & 0.324 & 0.042\\
555356054 & spiny & 2.3 & 0.59 & 0.398 & 0.387 & 0.000\\
558660968 & spiny & 0.9 & 0.19 & 0.070 & 0.097 & 0.000\\
560968319 & spiny & 0.6 & 0.12 & 0.095 & 0.187 & 0.051\\
578938153 & spiny & 0.9 & 0.17 & 0.123 & 0.230 & 0.000\\
579652000 & spiny & 1.0 & 0.26 & 0.184 & 0.273 & 0.100\\
579662784 & spiny & 4.1 & 0.78 & 0.356 & 0.376 & 0.000\\
580257315 & spiny & 1.1 & 0.15 & 0.183 & 0.213 & 0.000\\
589442285 & spiny & 0.7 & 0.15 & 0.153 & 0.221 & 0.000\\
\bottomrule
\end{tabular}

%% file: tab_long.tex
\begin{tabular}{rrrrrrrr}
\toprule
$\beta$ & $N$ & $T$ & serial fwd (ms) & two-level & three-level & bwd $\times$ & fwd+bwd $\times$\\
\midrule
0.9 & 128 & 16{,}384 & 0.34 & 2.5$\times$ & 1.9$\times$ & 18$\times$ & 7.9$\times$\\
0.9 & 128 & 65{,}536 & 1.52 & 5.7$\times$ & 4.5$\times$ & 25$\times$ & 16$\times$\\
0.9 & 128 & 262{,}144 & 6.07 & 5.5$\times$ & 5.0$\times$ & 25$\times$ & 16$\times$\\
0.9 & 1{,}024 & 16{,}384 & 0.41 & 1.2$\times$ & 0.9$\times$ & 4.0$\times$ & 2.9$\times$\\
0.9 & 1{,}024 & 65{,}536 & 1.61 & 1.2$\times$ & 0.9$\times$ & 4.0$\times$ & 2.9$\times$\\
0.9 & 1{,}024 & 262{,}144 & 6.46 & 1.2$\times$ & 0.9$\times$ & 3.8$\times$ & 2.8$\times$\\
0.9 & 8{,}192 & 16{,}384 & 1.13 & 0.5$\times$ & 0.4$\times$ & 0.6$\times$ & 0.6$\times$\\
0.99 & 128 & 16{,}384 & 0.35 & 2.3$\times$ & 2.0$\times$ & 18$\times$ & 7.5$\times$\\
0.99 & 128 & 65{,}536 & 1.52 & 5.2$\times$ & 4.5$\times$ & 25$\times$ & 15$\times$\\
0.99 & 128 & 262{,}144 & 6.02 & 4.7$\times$ & 3.8$\times$ & 25$\times$ & 15$\times$\\
0.99 & 1{,}024 & 16{,}384 & 0.41 & 1.0$\times$ & 0.8$\times$ & 4.0$\times$ & 2.7$\times$\\
0.99 & 1{,}024 & 65{,}536 & 1.60 & 1.0$\times$ & 0.7$\times$ & 4.0$\times$ & 2.6$\times$\\
0.99 & 1{,}024 & 262{,}144 & 6.46 & 1.0$\times$ & 0.8$\times$ & 3.8$\times$ & 2.6$\times$\\
0.99 & 8{,}192 & 16{,}384 & 1.13 & 0.4$\times$ & 0.3$\times$ & 0.6$\times$ & 0.5$\times$\\
\bottomrule
\end{tabular}

%% file: tab_shd_timing.tex
\begin{tabular}{rrrrrrrr}
\toprule
$T$ & batch & $N$/layer & serial & scan & scan, no repair & auto & SpikingJelly\\
\midrule
1024 & 8 & 2{,}048 & 0.8 & 1.7 & 0.9 & 0.8 & 1.5\\
1024 & 64 & 16{,}384 & 2.6 & 6.4 & 3.4 & 2.6 & 4.2\\
4096 & 16 & 4{,}096 & 3.2 & 10.5 & 3.5 & 3.2 & 10.9\\
8192 & 4 & 1{,}024 & 3.4 & 5.9 & 2.2 & 1.9 & 14.2\\
8192 & 16 & 4{,}096 & 6.0 & 32.5 & 7.2 & 6.0 & 21.4\\
\bottomrule
\end{tabular}

%% file: tab_alif_env.tex
\begin{tabular}{llrrrrrrr}
\toprule
family & $m_{\rm free}$ & rate & naive $w/q$ & env.\ $w/q$ & pinned & naive pcs & env.\ pcs & oracle $0.1q$\\
\midrule
\texttt{lsnn} & 0.5 & 0.7\% & 192.8 & 1.39 & 12/31 & 54.1 & 13.9 & 5.8\\
\texttt{lsnn} & 1 & 0.9\% & 192.8 & 1.34 & 17/31 & 86.2 & 19.5 & 8.4\\
\texttt{lsnn} & 2 & 1.2\% & 192.8 & 1.94 & 5/31 & 212.4 & 49.7 & 12.8\\
\texttt{glif2} & 0.5 & 2.3\% & 25.0 & 1.04 & 4/31 & 380.1 & 27.9 & 19.7\\
\texttt{glif2} & 1 & 2.6\% & 25.0 & 1.03 & 4/31 & 435.2 & 30.3 & 20.0\\
\texttt{glif2} & 2 & 3.0\% & 25.0 & 1.23 & 4/31 & 517.4 & 35.2 & 20.3\\
\texttt{appD-a} & 0.5 & 3.7\% & 20.0 & 0.27 & 19/31 & 37.4 & 4.5 & 6.0\\
\texttt{appD-a} & 1 & 5.0\% & 20.0 & 0.34 & 22/31 & 63.9 & 6.7 & 6.8\\
\texttt{appD-a} & 2 & 7.8\% & 20.0 & 1.15 & 5/31 & 145.0 & 21.3 & 9.1\\
\texttt{appD-b} & 0.5 & 1.7\% & 98.8 & 1.45 & 4/31 & 594.3 & 98.7 & 32.8\\
\texttt{appD-b} & 1 & 1.9\% & 98.8 & 1.47 & 4/31 & 762.5 & 113.7 & 36.1\\
\texttt{appD-b} & 2 & 2.2\% & 98.8 & 1.38 & 4/31 & 1174.6 & 128.3 & 38.5\\
\bottomrule
\end{tabular}

%% file: tab_alif_exact.tex
\begin{tabular}{lrrrrrr}
\toprule
$(\beta,\rho,q)$ & $L=8$ & $L=16$ & $L=32$ & $L=64$ & $L=128$ & bound, $L=64$\\
\midrule
(0.9, 0.95, 0.5) & 4.3 (8) & 7.5 (13) & 13.8 (22) & 16.6 (28) & 18.4 (26) & 798\\
(0.9, 0.95, 1) & 3.5 (8) & 7.8 (12) & 11.8 (15) & 17.9 (25) & 17.4 (23) & 684\\
(0.99, 0.99, 0.25) & 4.7 (10) & 13.2 (19) & 21.4 (35) & 40.2 (50) & 57.6 (71) & 1301\\
\bottomrule
\end{tabular}